\pdfoutput=1
\documentclass[10pt]{article}

\usepackage[T1]{fontenc}
\usepackage[utf8]{inputenc}
\usepackage{lmodern}
\usepackage[margin=1in]{geometry}
\usepackage{amsmath,amssymb}
\usepackage{graphicx}
\usepackage{booktabs}
\usepackage{multirow}
\usepackage{arydshln}
\usepackage{adjustbox}
\usepackage{xcolor}
\usepackage{microtype}
\usepackage[section]{placeins}

\usepackage[hidelinks]{hyperref}

\title{Which Layers of Multimodal LLMs Are Effective for Anomaly Detection? A Layer-wise Analysis across Images and Videos}

\author{
  Satoshi Hashimoto \\[4pt]
  KDDI Research, Inc.
}

\date{}

\makeatletter\@clubpenalty=\clubpenalty\makeatother
\makeatletter\let\paper@makecaption\@makecaption
\renewcommand{\@makecaption}[2]{\parfillskip=0pt plus 0.72\hsize\paper@makecaption{#1}{#2}}\makeatother

\begin{document}

\maketitle

\begin{abstract}
In this paper, we comprehensively evaluate layer-wise features of multimodal large language models (MLLMs), from the vision encoder through the LLM, and clarify which layers are effective for anomaly detection. An MLLM connects vision-encoder features to the LLM through a projector, and downstream tasks commonly use final-layer features. However, while deep features carry high-level semantics and alignment with text, shallow and intermediate layers retain information relevant to vision-centric tasks, such as local appearance and fine-grained shape. We therefore extract features from each layer of the vision encoder, the projector, and the LLM of up to six MLLMs, and compare layer-wise performance. On three image anomaly detection datasets, we consider only the one-class setting and evaluate image-level~kNN and PatchCore, which uses patch-level distances. On six video anomaly detection datasets, we use the WVAD, UVAD, and FSVAD (weakly supervised, unsupervised, and fully supervised video anomaly detection) settings, depending on the dataset. We find that intermediate layers of the vision encoder are effective for appearance anomalies, whereas LLM layers are effective for video anomalies. On MVTec~AD and VisA, when PatchCore is used, the best layer of the vision encoder is an intermediate layer for every model. In contrast, in video anomaly detection, an LLM layer is the best in 37 of the 40 combinations of dataset, supervision setting, and model, and a layer in the latter half of the LLM is the best in 33. For the logical anomalies of MVTec~LOCO~AD, with image-level~kNN, the best layer of the vision encoder lies in the latter half for all six models.
\end{abstract}
\space

\section{Introduction}
In recent years, multimodal large language models (MLLMs) have been applied to anomaly detection in both video~\cite{zanella2024lavad,yang2024anomalyruler,ye2025vera,zhang2025holmesvau} and images~\cite{gu2024anomalygpt,jiang2025mmad}. Moreover, several studies use the internal representations of an MLLM rather than its responses for anomaly detection~\cite{cai2025hiprobevad,huang2026spherevad,cai2026steervad}. For example, HiProbe-VAD selects LLM layers with a small number of samples and trains a classifier on the features of those layers to detect video anomalies~\cite{cai2025hiprobevad}. A layer-wise comparison of MLLM features for anomaly detection has also been reported~\cite{hashimoto2026miru}. That analysis selects four layers each from the vision encoder and the LLM of Qwen2.5-VL and compares single-layer features and multi-layer fusion. It uses MVTec~AD and MVTec~LOCO~AD for image anomaly detection and UBnormal and UCSD~Ped2 for video anomaly detection. It reports that the representation effective for anomaly detection differs with the properties of the normal data distribution and with the supervision setting.

However, even when a layer is effective in one experiment, it is unclear whether the same layer is effective under other conditions. The dataset, the supervision setting, the classifier, and the model all differ between existing experiments, so one cannot tell which condition changed the ranking of layers.

In this paper, we analyze which layers of an MLLM provide useful features for anomaly detection, through layer-wise comparisons across datasets, supervision settings, classifiers, and models. Specifically, we extract features from all layers of the vision encoder, the projector, and the LLM of frozen MLLMs and evaluate anomaly-detection performance for each layer with the same procedure. We then compare supervision settings with the dataset and the model fixed, datasets with the supervision setting fixed, and models with the dataset and the classifier fixed. The study covers three image anomaly detection datasets (MVTec~AD, VisA, and MVTec~LOCO~AD)~\cite{bergmann2019mvtec_ad,zou2022visa,bergmann2022mvtec_loco_ad} and six video anomaly detection datasets (UCF-Crime, XD-Violence, TAD, UBnormal, UCSD~Ped2, and Nexar)~\cite{sultani2018ucfcrime,wu2020xdviolence,lv2021tad,acsintoae2022ubnormal,mahadevan2010anomaly,moura2025nexar}. We use six MLLMs (Qwen2.5-VL, Qwen3-VL, Qwen3.5, InternVL3, InternVL3.5, and LLaVA-OneVision)~\cite{qwen2025qwen25vl,bai2025qwen3vl,qwen2026qwen35,zhu2025internvl3,wang2025internvl35,li2025llavaonevision}. All six belong to model families that are widely used for image and video understanding and are also used in anomaly detection research~\cite{jiang2025mmad,cai2025hiprobevad,huang2025vadr1}. We evaluate all six for image anomaly detection, and three or four per dataset for video anomaly detection.

\begin{table}[!tp]\centering
  \caption{Overview of the results. Each value is the best-layer performance (\%) of the best model at each feature position; bold marks the highest in the row. Marks show the best feature position and layer of Qwen2.5-VL, Qwen3.5, and InternVL3 (mark shape: model). The best model is the model whose mark has the highest performance. The rightmost column is the best--worst gap of the best model in~points (LLM image tokens for video, vision encoder for images).}\label{tab:overview}\vspace{6pt}\small
  \begin{adjustbox}{max width=\linewidth}\setlength{\fboxsep}{0pt}\setlength{\tabcolsep}{1.5pt}\renewcommand{\arraystretch}{0.7}\setlength{\unitlength}{1pt}%
\definecolor{ovHeat}{RGB}{0,121,140}\definecolor{ovGap}{RGB}{217,119,6}\definecolor{ovNA}{gray}{0.88}%
\definecolor{ovVid}{RGB}{70,90,180}\definecolor{ovImg}{RGB}{140,80,160}\definecolor{ovDark}{RGB}{0,62,78}%
\definecolor{ovLine}{gray}{0.72}\definecolor{ovTick}{gray}{0.45}%
\newlength{\ovw}\setlength{\ovw}{42pt}%
\newcommand{\ovc}[2]{\colorbox{#1}{\makebox[\ovw][c]{\rule[-3.0pt]{0pt}{11.6pt}#2}}}%
\newlength{\ovgw}\setlength{\ovgw}{42pt}%
\newcommand{\ovg}[2]{\colorbox{#1}{\makebox[\ovgw][c]{\rule[-3.0pt]{0pt}{11.6pt}#2}}}%
\newcommand{\ovl}[1]{\colorbox{#1}{\rule{9pt}{0pt}\rule[-1.2pt]{0pt}{6.4pt}}}%
\newcommand{\ovh}[1]{\footnotesize\shortstack{#1}}%
\newcommand{\ovs}{\rule[-4.0pt]{0pt}{13.6pt}}%
\newcommand{\ovmc}{\begin{picture}(0,0)\put(0,0){\color{ovDark}\circle*{5}}\put(0,0){\color{ovHeat!38}\circle*{4}}\end{picture}}%
\newcommand{\ovq}[2]{\makebox[0pt][c]{\raisebox{-#1}[0pt][0pt]{\rotatebox[origin=c]{45}{\textcolor{#2}{\rule{\dimexpr#1*2\relax}{\dimexpr#1*2\relax}}}}}}%
\newcommand{\ovmd}{\ovq{2.0pt}{ovDark}\ovq{1.45pt}{ovHeat!38}}%
\newcommand{\ovk}[1]{\makebox[6pt][c]{\begin{picture}(0,0)\put(0,2.4){#1}\end{picture}}}%
\definecolor{ovMa}{RGB}{37,125,224}\definecolor{ovMb}{RGB}{244,114,48}\definecolor{ovMc}{RGB}{0,184,148}%
\newcommand{\ovmcc}[1]{\begin{picture}(0,0)\put(0,0){\color{white}\circle*{6}}\put(0,0){\color{#1}\circle*{5}}\end{picture}}%
\newcommand{\ovmdd}[1]{\ovq{2.5pt}{white}\ovq{2.0pt}{#1}}%
\newcommand{\ovmcs}{\begin{picture}(0,0)\put(0,0){\color{white}\circle*{6}}\put(0,0){\color{ovDark}\circle*{5}}\end{picture}}%
\newcommand{\ovmch}{\begin{picture}(0,0)\put(0,0){\color{ovDark}\circle*{5}}\put(0,0){\color{white}\circle*{4}}\end{picture}}%
\newcommand{\ovmds}{\ovq{2.5pt}{white}\ovq{2.0pt}{ovDark}}%
\newcommand{\ovmdh}{\ovq{2.0pt}{ovDark}\ovq{1.45pt}{white}}%
\newcommand{\ovSah}{\scalebox{0.610}{\begin{picture}(0,0)\put(0,0){\color{white}\circle*{10}}\end{picture}}\scalebox{0.520}{\begin{picture}(0,0)\put(0,0){\color{ovDark}\circle*{10}}\end{picture}}\scalebox{0.390}{\begin{picture}(0,0)\put(0,0){\color{white}\circle*{10}}\end{picture}}}%
\newcommand{\ovSas}{\scalebox{0.610}{\begin{picture}(0,0)\put(0,0){\color{white}\circle*{10}}\end{picture}}\scalebox{0.520}{\begin{picture}(0,0)\put(0,0){\color{ovDark}\circle*{10}}\end{picture}}}%
\newcommand{\ovSbh}{\makebox[0pt][c]{\textcolor{white}{\rule[-2.850pt]{5.700pt}{5.700pt}}}\makebox[0pt][c]{\textcolor{ovDark}{\rule[-2.400pt]{4.800pt}{4.800pt}}}\makebox[0pt][c]{\textcolor{white}{\rule[-1.750pt]{3.500pt}{3.500pt}}}}%
\newcommand{\ovSbs}{\makebox[0pt][c]{\textcolor{white}{\rule[-2.850pt]{5.700pt}{5.700pt}}}\makebox[0pt][c]{\textcolor{ovDark}{\rule[-2.400pt]{4.800pt}{4.800pt}}}}%
\newcommand{\ovSch}{\makebox[0pt][l]{\hspace{-5.041pt}\raisebox{-2.621pt}[0pt][0pt]{\scalebox{1.3984}[1.1515]{\fontsize{10pt}{12pt}\selectfont\textcolor{white}{$\blacktriangle$}}}}\makebox[0pt][l]{\hspace{-4.038pt}\raisebox{-2.216pt}[0pt][0pt]{\scalebox{1.1201}[0.9224]{\fontsize{10pt}{12pt}\selectfont\textcolor{ovDark}{$\blacktriangle$}}}}\makebox[0pt][l]{\hspace{-2.589pt}\raisebox{-1.632pt}[0pt][0pt]{\scalebox{0.7182}[0.5913]{\fontsize{10pt}{12pt}\selectfont\textcolor{white}{$\blacktriangle$}}}}}%
\newcommand{\ovScs}{\makebox[0pt][l]{\hspace{-5.041pt}\raisebox{-2.621pt}[0pt][0pt]{\scalebox{1.3984}[1.1515]{\fontsize{10pt}{12pt}\selectfont\textcolor{white}{$\blacktriangle$}}}}\makebox[0pt][l]{\hspace{-4.038pt}\raisebox{-2.216pt}[0pt][0pt]{\scalebox{1.1201}[0.9224]{\fontsize{10pt}{12pt}\selectfont\textcolor{ovDark}{$\blacktriangle$}}}}}%
\newlength{\ovnw}\settowidth{\ovnw}{\footnotesize\shortstack[l]{InternVL3\\Qwen2.5-VL\\Qwen3.5}}%
\newcommand{\ovtk}[1]{\makebox[7.4pt][c]{\begin{picture}(0,0)\put(0,2.8){#1}\end{picture}}\hspace{1.5pt}}%
\newcommand{\ovtm}[2]{#1\hspace{2.5pt}\makebox[16.5pt][r]{#2}}%
\begin{tabular}{@{}c@{\hspace{2pt}}c@{\hspace{5pt}}c@{\hspace{5pt}}c@{\hspace{5pt}}ccc@{\hspace{6pt}}c@{\hspace{6pt}}l@{\hspace{6pt}}c@{}}
\toprule
 & & & & \multicolumn{3}{c}{\footnotesize \shortstack{Best-layer performance\\(\%, best model)}} & \footnotesize\shortstack{Best-layer position\\(shallow $\rightarrow$ deep)} & & \\
\cmidrule(lr){5-7}\cmidrule(lr){8-8}
 & \ovh{Supervision\\setting / method} & \ovh{Dataset} & \ovh{Metric} & \ovh{Vision\\encoder} & \ovh{LLM image\\tokens} & \ovh{LLM last\\token} & \makebox[52.5pt][c]{\footnotesize Vision encoder}\hspace{8.0pt}\makebox[52.5pt][c]{\footnotesize LLM} & \ovh{Best model} & \ovh{Best--worst\\gap (pt)} \\
\midrule
\smash{\raisebox{-145.0pt}[0pt][0pt]{\colorbox{ovVid!30}{\parbox[b][153.6pt][c]{17pt}{\centering\footnotesize \rotatebox{90}{\scriptsize\shortstack{Video anomaly\\detection}}}}}} & \smash{\raisebox{-43.8pt}[0pt][0pt]{\colorbox{ovVid!14}{\parbox[b][52.4pt][c]{66pt}{\centering\footnotesize WVAD setting}}}} & \ovs UCF-Crime & {\footnotesize frame AUROC} & \ovc{ovHeat!8}{84.6} & \ovc{ovHeat!65}{\textbf{87.4}} & \ovc{ovHeat!65}{87.2} & \begin{picture}(113.0,0)\put(0,2.55){\textcolor{ovLine}{\rule{113.0pt}{0.5pt}}}\put(56.25,-0.70){\textcolor{ovTick}{\rule{0.5pt}{7.0pt}}}\put(99.9,2.80){\ovSbh}\put(105.5,5.70){\ovSah}\put(107.4,-0.10){\ovSch}\end{picture} & {\footnotesize InternVL3} & \ovg{ovGap!13}{3.6} \\
 &  & \ovs XD-Violence & {\footnotesize frame AP} & \ovc{ovHeat!18}{77.1} & \ovc{ovHeat!65}{\textbf{83.7}} & \ovc{ovHeat!8}{75.8} & \begin{picture}(113.0,0)\put(0,2.55){\textcolor{ovLine}{\rule{113.0pt}{0.5pt}}}\put(56.25,-0.70){\textcolor{ovTick}{\rule{0.5pt}{7.0pt}}}\put(101.5,2.80){\ovSbh}\put(107.4,5.70){\ovSah}\put(107.4,-0.10){\ovSch}\end{picture} & {\footnotesize Qwen2.5-VL} & \ovg{ovGap!23}{8.7} \\
 &  & \ovs TAD & {\footnotesize frame AUROC} & \ovc{ovHeat!8}{93.7} & \ovc{ovHeat!65}{94.7} & \ovc{ovHeat!65}{\textbf{94.8}} & \begin{picture}(113.0,0)\put(0,2.55){\textcolor{ovLine}{\rule{113.0pt}{0.5pt}}}\put(56.25,-0.70){\textcolor{ovTick}{\rule{0.5pt}{7.0pt}}}\put(92.4,2.80){\ovSch}\put(103.6,2.80){\ovSah}\put(109.7,2.80){\ovSbh}\end{picture} & {\footnotesize Qwen3.5} & \ovg{ovGap!9}{1.5} \\
 &  & \ovs UBnormal & {\footnotesize frame AUROC} & \ovc{ovHeat!8}{78.0} & \ovc{ovHeat!65}{\textbf{83.4}} & \ovc{ovHeat!17}{78.9} & \begin{picture}(113.0,0)\put(0,2.55){\textcolor{ovLine}{\rule{113.0pt}{0.5pt}}}\put(56.25,-0.70){\textcolor{ovTick}{\rule{0.5pt}{7.0pt}}}\put(92.4,2.80){\ovSah}\put(99.9,5.70){\ovSbh}\put(99.9,-0.10){\ovSch}\end{picture} & {\footnotesize Qwen3.5} & \ovg{ovGap!15}{4.7} \\
\addlinespace[3.0pt]
 & \smash{\raisebox{-57.4pt}[0pt][0pt]{\colorbox{ovVid!14}{\parbox[b][66.0pt][c]{66pt}{\centering\footnotesize UVAD setting}}}} & \ovs UCF-Crime & {\footnotesize frame AUROC} & \ovc{ovHeat!8}{74.6} & \ovc{ovHeat!65}{79.2} & \ovc{ovHeat!65}{\textbf{80.1}} & \begin{picture}(113.0,0)\put(0,2.55){\textcolor{ovLine}{\rule{113.0pt}{0.5pt}}}\put(56.25,-0.70){\textcolor{ovTick}{\rule{0.5pt}{7.0pt}}}\put(103.2,2.80){\ovSbh}\put(109.2,5.70){\ovSah}\put(109.2,-0.10){\ovSch}\end{picture} & {\footnotesize InternVL3} & \ovg{ovGap!20}{7.4} \\
 &  & \ovs XD-Violence & {\footnotesize frame AP} & \ovc{ovHeat!8}{38.8} & \ovc{ovHeat!39}{49.4} & \ovc{ovHeat!65}{\textbf{58.4}} & \begin{picture}(113.0,0)\put(0,2.55){\textcolor{ovLine}{\rule{113.0pt}{0.5pt}}}\put(56.25,-0.70){\textcolor{ovTick}{\rule{0.5pt}{7.0pt}}}\put(78.5,2.80){\ovSbh}\put(103.6,2.80){\ovSah}\put(109.2,2.80){\ovSch}\end{picture} & {\footnotesize InternVL3} & \ovg{ovGap!32}{13.3} \\
 &  & \ovs TAD & {\footnotesize frame AUROC} & \ovc{ovHeat!33}{90.8} & \ovc{ovHeat!8}{88.5} & \ovc{ovHeat!65}{\textbf{93.8}} & \begin{picture}(113.0,0)\put(0,2.55){\textcolor{ovLine}{\rule{113.0pt}{0.5pt}}}\put(56.25,-0.70){\textcolor{ovTick}{\rule{0.5pt}{7.0pt}}}\put(85.1,2.80){\ovSbh}\put(105.5,5.70){\ovSch}\put(109.2,-0.10){\ovSah}\end{picture} & {\footnotesize InternVL3} & \ovg{ovGap!16}{5.2} \\
 &  & \ovs UBnormal & {\footnotesize frame AUROC} & \ovc{ovHeat!8}{60.2} & \ovc{ovHeat!30}{64.2} & \ovc{ovHeat!65}{\textbf{70.6}} & \begin{picture}(113.0,0)\put(0,2.55){\textcolor{ovLine}{\rule{113.0pt}{0.5pt}}}\put(56.25,-0.70){\textcolor{ovTick}{\rule{0.5pt}{7.0pt}}}\put(99.9,5.70){\ovSah}\put(99.9,-0.10){\ovSbh}\put(107.4,2.80){\ovSch}\end{picture} & {\footnotesize InternVL3} & \ovg{ovGap!14}{4.4} \\
 &  & \ovs UCSD Ped2 & {\footnotesize frame AUROC} & \ovc{ovHeat!25}{91.2} & \ovc{ovHeat!65}{\textbf{96.5}} & \ovc{ovHeat!8}{89.0} & \begin{picture}(113.0,0)\put(0,2.55){\textcolor{ovLine}{\rule{113.0pt}{0.5pt}}}\put(56.25,-0.70){\textcolor{ovTick}{\rule{0.5pt}{7.0pt}}}\put(42.7,2.80){\ovSah}\put(50.6,2.80){\ovSbh}\put(81.1,2.80){\ovSch}\end{picture} & {\footnotesize InternVL3} & \ovg{ovGap!17}{5.7} \\
\addlinespace[3.0pt]
 & \smash{\raisebox{-16.6pt}[0pt][0pt]{\colorbox{ovVid!14}{\parbox[b][25.2pt][c]{66pt}{\centering\footnotesize FSVAD setting}}}} & \ovs UBnormal & {\footnotesize frame AUROC} & \ovc{ovHeat!8}{75.6} & \ovc{ovHeat!65}{\textbf{81.5}} & \ovc{ovHeat!38}{78.7} & \begin{picture}(113.0,0)\put(0,2.55){\textcolor{ovLine}{\rule{113.0pt}{0.5pt}}}\put(56.25,-0.70){\textcolor{ovTick}{\rule{0.5pt}{7.0pt}}}\put(98.0,5.70){\ovSch}\put(101.8,-0.10){\ovSah}\put(103.2,5.70){\ovSbh}\end{picture} & {\footnotesize Qwen3.5} & \ovg{ovGap!16}{5.5} \\
 &  & \ovs Nexar & {\footnotesize clip AP} & \ovc{ovHeat!8}{65.3} & \ovc{ovHeat!49}{68.3} & \ovc{ovHeat!65}{\textbf{69.5}} & \begin{picture}(113.0,0)\put(0,2.55){\textcolor{ovLine}{\rule{113.0pt}{0.5pt}}}\put(56.25,-0.70){\textcolor{ovTick}{\rule{0.5pt}{7.0pt}}}\put(26.2,2.80){\ovSah}\put(81.8,2.80){\ovSbh}\put(109.2,2.80){\ovSch}\end{picture} & {\footnotesize Qwen3.5} & \ovg{ovGap!24}{9.5} \\
\midrule
\smash{\raisebox{-74.0pt}[0pt][0pt]{\colorbox{ovImg!30}{\parbox[b][82.6pt][c]{17pt}{\centering\footnotesize \rotatebox{90}{\scriptsize\shortstack{Image anomaly\\detection}}}}}} & \smash{\raisebox{-43.8pt}[0pt][0pt]{\colorbox{ovImg!14}{\parbox[b][52.4pt][c]{66pt}{\centering\footnotesize One-class setting\\PatchCore}}}} & \ovs MVTec AD & {\footnotesize image AUROC} & \ovc{ovHeat!65}{98.8} & \ovc{ovHeat!65}{\textbf{98.9}} & \ovc{ovNA}{--} & \begin{picture}(113.0,0)\put(0,2.55){\textcolor{ovLine}{\rule{113.0pt}{0.5pt}}}\put(56.25,-0.70){\textcolor{ovTick}{\rule{0.5pt}{7.0pt}}}\put(15.3,2.80){\ovSch}\put(26.2,2.80){\ovSah}\put(56.5,2.80){\ovSbh}\end{picture} & {\footnotesize Qwen3.5} & \ovg{ovGap!58}{27.0} \\
 &  & \ovs VisA & {\footnotesize image AUROC} & \ovc{ovHeat!65}{\textbf{98.0}} & \ovc{ovHeat!8}{94.7} & \ovc{ovNA}{--} & \begin{picture}(113.0,0)\put(0,2.55){\textcolor{ovLine}{\rule{113.0pt}{0.5pt}}}\put(56.25,-0.70){\textcolor{ovTick}{\rule{0.5pt}{7.0pt}}}\put(18.0,5.70){\ovSah}\put(21.9,-0.10){\ovSch}\put(35.0,2.80){\ovSbh}\end{picture} & {\footnotesize Qwen3.5} & \ovg{ovGap!59}{27.6} \\
 &  & \ovs MVTec LOCO (structural) & {\footnotesize image AUROC} & \ovc{ovHeat!65}{95.8} & \ovc{ovHeat!65}{\textbf{96.4}} & \ovc{ovNA}{--} & \begin{picture}(113.0,0)\put(0,2.55){\textcolor{ovLine}{\rule{113.0pt}{0.5pt}}}\put(56.25,-0.70){\textcolor{ovTick}{\rule{0.5pt}{7.0pt}}}\put(30.6,2.80){\ovSch}\put(50.9,2.80){\ovSah}\put(56.5,2.80){\ovSbh}\end{picture} & {\footnotesize Qwen3.5} & \ovg{ovGap!60}{28.1} \\
 &  & \ovs MVTec LOCO (logical) & {\footnotesize image AUROC} & \ovc{ovHeat!8}{69.3} & \ovc{ovHeat!65}{\textbf{77.2}} & \ovc{ovNA}{--} & \begin{picture}(113.0,0)\put(0,2.55){\textcolor{ovLine}{\rule{113.0pt}{0.5pt}}}\put(56.25,-0.70){\textcolor{ovTick}{\rule{0.5pt}{7.0pt}}}\put(88.4,5.70){\ovSbh}\put(88.6,-0.10){\ovSch}\put(99.9,2.80){\ovSah}\end{picture} & {\footnotesize Qwen3.5} & \ovg{ovGap!38}{16.4} \\
\addlinespace[3.0pt]
 & \smash{\raisebox{-16.6pt}[0pt][0pt]{\colorbox{ovImg!14}{\parbox[b][25.2pt][c]{66pt}{\centering\footnotesize One-class setting\\Image-level kNN}}}} & \ovs MVTec LOCO (structural) & {\footnotesize image AUROC} & \ovc{ovHeat!65}{85.5} & \ovc{ovHeat!65}{85.4} & \ovc{ovHeat!65}{\textbf{85.8}} & \begin{picture}(113.0,0)\put(0,2.55){\textcolor{ovLine}{\rule{113.0pt}{0.5pt}}}\put(56.25,-0.70){\textcolor{ovTick}{\rule{0.5pt}{7.0pt}}}\put(44.3,2.80){\ovSah}\put(50.3,2.80){\ovSch}\put(96.6,2.80){\ovSbh}\end{picture} & {\footnotesize Qwen3.5} & \ovg{ovGap!44}{19.6} \\
 &  & \ovs MVTec LOCO (logical) & {\footnotesize image AUROC} & \ovc{ovHeat!65}{\textbf{84.3}} & \ovc{ovHeat!65}{84.0} & \ovc{ovHeat!8}{78.4} & \begin{picture}(113.0,0)\put(0,2.55){\textcolor{ovLine}{\rule{113.0pt}{0.5pt}}}\put(56.25,-0.70){\textcolor{ovTick}{\rule{0.5pt}{7.0pt}}}\put(42.7,5.70){\ovSah}\put(46.7,-0.10){\ovSbh}\put(52.5,2.80){\ovSch}\end{picture} & {\footnotesize Qwen3.5} & \ovg{ovGap!36}{15.3} \\
\bottomrule
\addlinespace[3pt]
\multicolumn{10}{c}{\footnotesize Performance (row): low \ovl{ovHeat!8} \ovl{ovHeat!22} \ovl{ovHeat!36} \ovl{ovHeat!51} \ovl{ovHeat!65} high\quad Gap (column): small \ovl{ovGap!6} \ovl{ovGap!20} \ovl{ovGap!33} \ovl{ovGap!46} \ovl{ovGap!60} large\quad \ovl{ovNA} outside the scope} \\
\multicolumn{10}{c}{\footnotesize\rule{0pt}{9pt}Best layer per model:\quad \ovk{\ovSah}\hspace{3pt}Qwen2.5-VL\quad \ovk{\ovSbh}\hspace{3pt}Qwen3.5\quad \ovk{\ovSch}\hspace{3pt}InternVL3\quad (a mark on the divider: projector output, not included in the performance columns)} \\
\end{tabular}
\end{adjustbox}\end{table}

We found that intermediate layers of the vision encoder are effective for appearance anomalies, whereas the latter layers of the LLM are effective for video anomalies. Table~\ref{tab:overview} gives an overview of the results. The findings of each chapter and our interpretation are as follows.
\begin{itemize}
\item \textbf{Video anomaly detection (Sec.~\ref{sec:video}).}
  \begin{itemize}
  \item \textbf{Effective layers:} The most effective layers lay in the latter half of the LLM, at about 80\% of its depth, and were not the final layer. The features of the final LLM layer are trained for generating responses and are likely not a representation intended to separate normal and anomalous samples.
  \item \textbf{Differences between supervision settings:} On UCF-Crime and TAD, the choice of layer affected performance strongly in the UVAD (unsupervised video anomaly detection) setting and only slightly in the WVAD (weakly supervised video anomaly detection) setting. For the LLM image tokens, the difference between the best layer and the worst layer was 0.8 to 3.6~points in the WVAD setting and 4.3 to 12.0~points in the UVAD setting. In the UVAD setting, feature distances are used directly as anomaly scores, so the difference between layers likely appears directly in performance. In the WVAD setting, the classifier can likely extract, by weighting, the components related to anomalies even from the features of layers other than the best layer. On XD-Violence and UBnormal, the difference between the best layer and the worst layer was large even in the WVAD setting. On XD-Violence, it was 6.6 to 14.9~points in the WVAD setting and 13.3 to 20.2~points in the UVAD setting (differences in frame-level~AP), and on UBnormal, it was 4.1 to 5.6~points in the WVAD setting and 2.6 to 7.7~points in the UVAD setting. On XD-Violence and UBnormal, the best layer of the LLM image tokens outperformed the best layer of the vision encoder even in the WVAD setting (by 1.8 to 6.6~points on XD-Violence and 2.7 to 6.7~points~on~UBnormal).
  \item \textbf{Differences between models:} We compared Qwen2.5-VL, Qwen3.5, and InternVL3. In the UVAD setting, InternVL3 had the highest performance on all five datasets and outperformed the other two models by 6.6 to 9.7~points on UCF-Crime and XD-Violence. In the WVAD setting, the model with the highest performance differed between datasets. In the UVAD setting, the difference between models was within 5.3~points at the best layer of the vision encoder and up to 17.8~points (XD-Violence) at the best layer of the LLM last token.
  \item \textbf{Differences between datasets:} We compared the LLM features and the vision-encoder features by best-layer performance (for the LLM, the higher of the image tokens and the last token). The LLM performance minus the vision-encoder performance was large on XD-Violence and UBnormal and small on UCF-Crime and TAD. This ordering held in both the WVAD and UVAD settings and for every model (Sec.~\ref{sec:video_datasets}). The vision encoder processes each of the 8~frames independently, whereas the LLM processes their image tokens as a single sequence. On UCSD~Ped2 (UVAD setting), where non-pedestrian objects are treated as anomalies, the vision encoder or the LLM image tokens were the best (93.7 to 96.5). The LLM last token stayed at 85.8 to 89.0 even at its best layer. Presumably, on UCSD~Ped2, differences in object appearance appear in the mean of the image tokens, and aggregation into the last token weakens these differences.
  \end{itemize}
\item \textbf{Image anomaly detection (Sec.~\ref{sec:image}).}
  \begin{itemize}
  \item \textbf{Effective layers:} For appearance anomalies (MVTec~AD and VisA), patch-level features from intermediate layers of the vision encoder (at about 30\% to 70\% of its depth) were effective. Appearance anomalies are local differences in appearance, and intermediate layers likely preserve these differences. The features of the final layer, in contrast, are trained for alignment with language and are likely not a representation intended to separate local defects. For the logical anomalies of MVTec~LOCO~AD, with image-level features, the vision encoder and the LLM image tokens were almost equally effective (within 1.1~points for the three Qwen models and the two InternVL models, and 4.8~points higher for the LLM image tokens with LLaVA-OneVision). Logical anomalies are determined by the composition of the whole image, such as the presence and arrangement of parts, and the vision encoder and the LLM likely represent this compositional information to a similar extent.
  \item \textbf{Differences between models:} We compared six models: Qwen2.5-VL, Qwen3-VL, Qwen3.5, InternVL3, InternVL3.5, and LLaVA-OneVision. With patch-level features, the performance of the best vision-encoder layer was higher for Qwen3-VL and Qwen3.5 than for the other four models on all of MVTec~AD, VisA, and MVTec~LOCO~AD.
  \item \textbf{Differences between datasets and types of anomaly:} With patch-level features, on VisA, the best vision-encoder layer outperformed the best layer of the LLM image tokens for every model (by 0.9 to 10.8~points). On MVTec~AD, the difference between the two was within 0.5~points for five models, and the vision encoder was 3.5~points higher for Qwen2.5-VL. In VisA, 8 of the 12~categories consist of images of circuit boards with complex structures or of multiple objects~\cite{zou2022visa}. Presumably, detecting defects in such images requires fine local appearance, and the local differences between patches are diluted after the LLM layers. On MVTec~LOCO~AD, patch-level features outperformed image-level features on structural anomalies by 6.9 to 12.1~points for every model. On logical anomalies, image-level features outperformed patch-level features by 7.1 to 11.3~points for every model. Because individual patches look normal in logical anomalies, features that represent the composition of the whole image are likely required.
  \end{itemize}
\item \textbf{Multi-layer fusion (Sec.~\ref{sec:fusion}).} We fused sets of layers, using features standardized on the training data, and compared them with the best layer and the worst layer. Performance is reported as the average over the models and the feature positions. In image anomaly detection, summing the anomaly scores of all layers was on par with the best layer with patch-level features (97.1 against 97.3 on MVTec~AD) and exceeded the best layer with image-level features (87.6 against 85.1 on VisA). In both cases, it exceeded the worst layer by 11.2 to 19.5~points. This is likely because the anomaly scores of the layers carry information that differs from layer to layer and complement one another when summed. In video anomaly detection, fusion did not reach the best layer for any combination of dataset and supervision setting (even the fusion method with the highest performance scored 85.5 on UCF-Crime in the WVAD setting, against 85.7 for the best layer). Fusion exceeded the worst layer by 1.2 to 18.4~points. This is likely because, at feature positions where performance increases with depth, the shallower layers added by a layer set lower the performance of fusion.
\end{itemize}

Our contributions are the following four points.
\begin{itemize}
\item \textbf{An exhaustive evaluation over all layers of MLLMs.} For up to six MLLMs, we extract features from all layers of the vision encoder, the projector, and the LLM image tokens and last token, and evaluate them with the same procedure. We use the one-class setting on three image anomaly detection datasets and, depending on the dataset, the WVAD, UVAD, and FSVAD (fully supervised video anomaly detection) settings on six video anomaly detection datasets.
\item \textbf{Correspondence between the type of anomaly and the effective layers.} We found that intermediate layers of the vision encoder are effective for appearance anomalies, the latter layers of the LLM for video anomalies, and, with image-level~kNN, the latter layers of the vision encoder for logical anomalies.
\item \textbf{Analysis of the differences between supervision settings, models, and datasets.} We showed the following three points. (1) Supervision setting: on UCF-Crime and TAD, the difference between the best layer and the worst layer at the LLM image tokens is large in the UVAD setting and small in the WVAD setting. (2) Model: in the UVAD setting for video, InternVL3 has the highest performance, and for appearance anomalies, Qwen3-VL and Qwen3.5 have high performance. (3) Dataset: the difference in performance between the LLM features and the vision-encoder features is large on XD-Violence and UBnormal and small on UCF-Crime and TAD.
\item \textbf{Multi-layer fusion.} We evaluated multi-layer fusion, taking the best layer and the worst layer as references. We showed that, in image anomaly detection, the sum of the anomaly scores of all layers differs from the best layer by less than 1~point with patch-level features and exceeds the best layer with image-level features. We also showed that, in video anomaly detection, fusion does not reach the best layer for any combination of dataset and supervision setting.
\end{itemize}

The rest of this paper is organized as follows. Section~\ref{sec:related} reviews related work. Section~\ref{sec:method} describes the extraction of layer-wise features, the supervision settings and classifiers, the measures used to compare layers, and the datasets and models. Sections~\ref{sec:video} and~\ref{sec:image} evaluate which layers at which feature positions are effective for video and image anomaly detection, respectively. Section~\ref{sec:fusion} evaluates multi-layer fusion. Section~\ref{sec:discussion} gives the discussion and conclusion.
\space
\section{Related Work}\label{sec:related}

\subsection{Multi-layer representation analysis of MLLMs}
Intermediate-layer representations of MLLMs have been reported to carry information that differs from the final-layer representation.
Lin et al.\ analyzed which vision-encoder layers to use and how to fuse them in MLLMs and reported that combining features from shallow, middle, and deep layers is effective~\cite{lin2025multi_layer_visual_feature_fusion}.
Chen et al.\ showed that deep-layer features are effective for tasks that require alignment with language, such as OCR, whereas shallow- or middle-layer features are effective for vision-centric tasks such as counting and localization~\cite{chen2025look_shallower}.
Bolya et al.\ reported that the best embedding of a vision encoder trained with contrastive learning lies in an intermediate layer rather than the final layer~\cite{bolya2025perceptionencoder}.
Mitra et al.\ used internal representations of a generative MLLM to perform few-shot classification without relying on output tokens~\cite{mitra2025few_shot_lmm_features}.
Yu et al.\ applied linear probes to the last-token embeddings at each LLM layer and showed that early layers perform visual grounding, middle layers perform lexical integration and reasoning, and late layers prepare the output~\cite{yu2025howmllms}.
Liu et al.\ showed that the image-token values held by the attention mechanism at each LLM layer carry information usable for segmentation and correspondence~\cite{liu2025visualrepresentations}. Wu et al.\ probed the vision encoder output, the projector output, and each LLM layer with linear probes and showed that the segmentation representation degraded by the projector recovers across the LLM layers~\cite{wu2026dropoff}.
Layer-wise analyses of MLLMs thus address the selection and fusion of vision-encoder layers and the visual representations held at each LLM layer.
They target general vision-language tasks such as classification, segmentation, and correspondence.
For anomaly detection, one study selects four layers each from the vision encoder and the LLM of Qwen2.5-VL together with the projector output and compares single-layer features and multi-layer fusion on MVTec~AD, MVTec~LOCO~AD, UBnormal, and UCSD~Ped2~\cite{hashimoto2026miru}.
This study compares each vision-encoder layer, the projector output, and each LLM layer across multiple MLLMs on both image and video anomaly detection.

\subsection{Anomaly detection with MLLMs}
For video anomaly detection, prior work has proposed generating descriptions with an MLLM and scoring them with an LLM~\cite{zanella2024lavad,yang2024anomalyruler,li2025vadtree}, querying with learned or designed instructions~\cite{ye2025vera,ahn2026anyanomaly,leng2026lrpo}, composing the MLLM into an agent~\cite{yang2025panda}, and fine-tuning for anomaly understanding and reasoning~\cite{zhang2025holmesvau,huang2025vadr1}.
Recently, a growing number of methods exploit the layer representations of frozen MLLMs, rather than their output text, for anomaly detection.
HiProbe-VAD probes the hidden states of intermediate layers~\cite{cai2025hiprobevad}.
SteerVAD and HeadHunt-VAD select attention heads in the LLM that are sensitive to anomalies~\cite{cai2026steervad,cai2026headhuntvad}.
SphereVAD selects the layer with the largest separability on synthetic normal and anomalous images, and detects anomalies without training from the hidden states of the last token at that layer~\cite{huang2026spherevad}.
Each of these methods selects specific layers, attention heads, or feature positions using labels, validation data, or a separability measure.
PA-VAD uses the output of the projector as features~\cite{hashimoto2026pavad}.
Why the unselected layers perform worse has not been analyzed.

For image anomaly detection, methods based on deviation from the distribution of normal features are standard, and PatchCore is a representative example~\cite{roth2022patchcore}.
Features of vision foundation models are also used for matching against the features of normal images~\cite{jeong2023winclip,damm2025anomalydino}.
MLLMs have been used for industrial inspection with additionally trained modules~\cite{gu2024anomalygpt}, for evaluation in a question-answering format~\cite{jiang2025mmad}, and for logical anomaly detection in combination with other foundation models~\cite{zhang2025logsad}.

This study comprehensively examines the layer representations of MLLMs for anomaly detection and provides a multifaceted analysis.
We extract features at four positions: each layer of the vision encoder, the projector output, and the image tokens and the last token at each LLM layer.
For video anomaly detection, we compare the features of each layer of three or four MLLMs per dataset under the WVAD, UVAD, and FSVAD settings on six datasets: UCF-Crime, XD-Violence, TAD, UBnormal, UCSD~Ped2, and Nexar.
For image anomaly detection, we compare the features of each layer of six MLLMs (Qwen2.5-VL, Qwen3-VL, Qwen3.5, InternVL3, InternVL3.5, and LLaVA-OneVision) on the three datasets MVTec~AD, VisA, and MVTec~LOCO~AD, using PatchCore and image-level~kNN under the one-class setting.
We further compare multi-layer fusion with the best layer and the worst layer.

\space
\section{Analysis Method for Layer-wise Features}\label{sec:method}
We extract features from every layer of frozen MLLMs and evaluate anomaly-detection performance for each layer with the same procedure. This section describes the feature positions, the supervision settings and classifiers, the measures used to compare layers, and the datasets and models.

\subsection{Extracting layer-wise features}
\begin{figure}[!t]\centering\includegraphics[width=.95\linewidth]{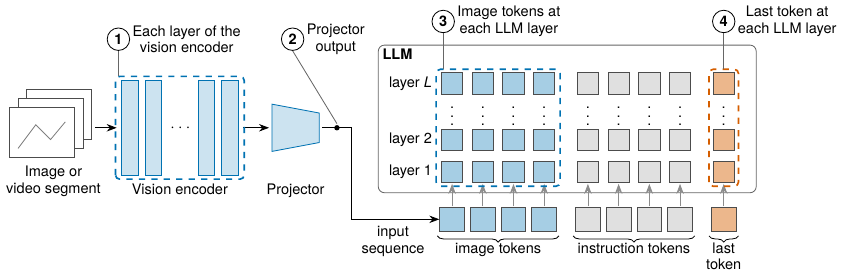}\caption{The four feature positions: (1)~each layer of the vision encoder, (2)~the projector output, (3)~the image tokens at each LLM layer, and (4)~the last token at each LLM layer.}\label{fig:positions}\end{figure}

The weights of the MLLM are frozen. The input is a video segment or a single image, together with an instruction that asks whether an anomaly is present. For videos, the 8~frames taken from a segment are fed to the Qwen models as 8~images and to the InternVL models as an 8-frame video. In every model, the vision encoder processes the 8~frames one frame at a time and independently, and the LLM processes the image tokens of the 8~frames and the instruction as a single sequence. We use the same instruction for all models and datasets (\emph{Describe the video and answer: is there any anomaly?} for videos; \emph{video} is replaced with \emph{image} for images). The instruction names neither a dataset nor an anomaly type. Fixing it keeps differences in instruction wording out of the comparisons across layers, models, and datasets. We compare four feature positions: each layer of the vision encoder, the projector output, the image tokens at each LLM layer, and the last token at each LLM layer. The projector maps the output of the vision encoder to LLM inputs. Figure~\ref{fig:positions} shows the flow from the input to the four feature positions. LLM image tokens are the features at the positions of the input sequence that correspond to the image. The LLM last token is the feature at the final position of the input sequence, immediately before the response is generated. Because of causal attention, the LLM last token is a feature computed after attending to all of the preceding image tokens and instruction tokens, and it represents the whole image as a single vector conditioned on the instruction. The LLM image tokens, in contrast, represent individual parts of the image. Because the instruction is placed after the image and video tokens, it affects only the LLM last token among the four feature positions. Note that ``last'' in ``last token'' refers to the position in the input sequence, whereas ``final'' in ``final layer'' refers to the depth in the model. Layers are numbered from 1 at the first block, separately for the vision encoder and the LLM.

To represent a segment or a whole image by one vector, we average the features over the positions of that layer. The LLM last token is used directly as one vector. To evaluate anomalies at the patch level within an image, we keep the feature at each position without averaging. Evaluating every layer independently with the same procedure allows us to compare, layer by layer, whether performance improves or degrades as the layer becomes deeper.

\subsection{Supervision settings and classifiers}
\begin{figure}[!tp]\centering
  \includegraphics[width=0.72\linewidth]{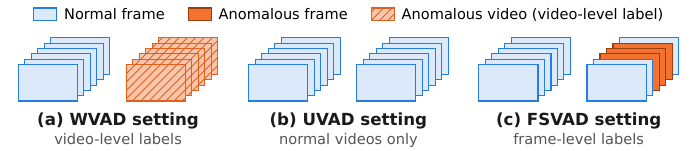}
  \caption{Training videos and labels in the three supervision settings. Each stack is one video and each rectangle is one frame. (a)~WVAD setting: video-level labels only. (b)~UVAD setting: normal videos only. (c)~FSVAD setting: frame-level labels.}\label{fig:settings}\end{figure}

For video anomaly detection, we consider the WVAD, UVAD, and FSVAD settings according to the labels available for training. We define each setting with reference to the taxonomy of learning paradigms by Zaheer et al.~\cite{zaheer2022gcl}. Their taxonomy has four paradigms: fully supervised, which uses frame-level annotations; one-class, which uses only normal training data; weakly supervised, which uses video-level annotations; and unsupervised, which uses no annotations of the training data. Figure~\ref{fig:settings} shows the training videos and labels used in each setting.

The \textbf{WVAD setting} (weakly supervised video anomaly detection) uses only video-level labels. A linear classifier computes an anomaly score for each segment and is trained with Multiple-Instance Learning (MIL)~\cite{sultani2018ucfcrime} so that the mean score of the top 20\% of segments predicts the video label. The \textbf{UVAD setting} (unsupervised video anomaly detection) uses only normal training segments. The anomaly score of an evaluation segment is its Euclidean distance to the nearest normal training segment (kNN). Because our UVAD setting uses only normal training data, it corresponds to the one-class paradigm in the taxonomy of Zaheer et al.~\cite{zaheer2022gcl}. The \textbf{FSVAD setting} (fully supervised video anomaly detection) uses frame-level labels. A logistic regression is trained with segments in which at least half of the frames are anomalous as positives. On Nexar, where a collision or near miss is predicted for a whole clip, we average the segment features into a clip feature. We then consider a clip-level FSVAD setting, in which a logistic regression is trained on clip-level labels.

\textbf{Standardization} estimates the mean and standard deviation of each feature component on the training data and normalizes both training and evaluation features with them. In video anomaly detection, the classifier or kNN is applied after the features are standardized on the training data in every supervision setting.

For image anomaly detection, we compare two methods in the one-class setting, which uses only normal training images. \textbf{Image-level kNN} standardizes one vector that represents the whole image and uses its distance to the nearest of the representative images, a 10\% subset selected from the normal training images, as the anomaly score. \textbf{PatchCore}~\cite{roth2022patchcore} averages the features of neighboring $3\times3$ positions into a patch feature and computes, at each position, the distance to the nearest representative patch selected from normal images. The anomaly score of an image is the maximum of these distances. A single large defect at one position therefore determines the anomaly score of the whole image. In this paper, PatchCore also uses features standardized with the training data (the original method~\cite{roth2022patchcore} does not standardize the features). The LLM last token is a single vector per image, so PatchCore does not apply to it, and it is used only with image-level~kNN.

\subsection{Best layer and layer-wise curve}\label{sec:best_layer}
A \textbf{layer-wise curve} plots evaluation-set performance against the layer for a fixed dataset, model, feature position, and supervision setting. Each point of a layer-wise curve is the performance obtained from the features of that single layer. We call the layer with the highest performance on a layer-wise curve the \textbf{best layer}, and the performance of the best layer minus that of the final layer the \textbf{best--final gap}. The best--final gap is an upper bound on the improvement obtained by choosing a layer. We call the layer with the lowest performance on a layer-wise curve the \textbf{worst layer}, and the performance of the best layer minus that of the worst layer the \textbf{best--worst gap}, which we use to measure how much the choice of layer affects performance. Differences in performance are reported as ranges across models (minimum to maximum). Multi-layer fusion is evaluated in Section~\ref{sec:fusion}. All layer-wise curves are shown in Section~\ref{sec:videoprofiles} for video anomaly detection and in Section~\ref{sec:imageprofiles} for image anomaly detection. The corresponding tables also include the projector, which has no layers.
\space
\subsection{Datasets and models}\label{sec:setup}
\textbf{Video anomaly detection.} We use six datasets: UCF-Crime, XD-Violence, TAD, UBnormal, UCSD~Ped2, and Nexar. On the five datasets other than Nexar, we evaluate the detection of anomalous frames~\cite{sultani2018ucfcrime,wu2020xdviolence,lv2021tad,acsintoae2022ubnormal,mahadevan2010anomaly}. We feed eight evenly spaced frames from each non-overlapping 24-frame segment and assign the anomaly score of the segment to all of its frames. The metric is frame-level~AUROC, except for XD-Violence, where we use frame-level~AP (average precision). Ties are counted as 0.5 when frame-level~AUROC is computed. On Nexar~\cite{moura2025nexar}, a collision or near miss is predicted for a whole clip, and we report clip-level~AP. As supervision settings, we evaluate the WVAD and UVAD settings on UCF-Crime, XD-Violence, and TAD; the WVAD, UVAD, and FSVAD settings on UBnormal; and the UVAD setting on UCSD~Ped2. On Nexar, we evaluate the clip-level FSVAD setting.

\textbf{Image anomaly detection.} We use three datasets: MVTec~AD (15~categories), VisA (12~categories), and MVTec~LOCO~AD (5~categories)~\cite{bergmann2019mvtec_ad,zou2022visa,bergmann2022mvtec_loco_ad}. We compute image-level~AUROC for each category and average over categories. The unit of evaluation is one image even when PatchCore is used. AUROC and AP are reported on a scale from 0 to 100.

\textbf{Models.} For image anomaly detection, we evaluate six models: Qwen2.5-VL, Qwen3-VL, Qwen3.5, InternVL3, InternVL3.5, and LLaVA-OneVision~\cite{qwen2025qwen25vl,bai2025qwen3vl,qwen2026qwen35,zhu2025internvl3,wang2025internvl35,li2025llavaonevision}. All six belong to model families that are widely used for image and video understanding and in anomaly detection research~\cite{jiang2025mmad,cai2025hiprobevad,huang2025vadr1}. For video anomaly detection, we evaluate the three models Qwen2.5-VL, Qwen3.5, and InternVL3 on all six datasets. We also evaluate a fourth model: InternVL3.5 on TAD, UBnormal, and UCSD~Ped2, and Qwen3-VL on Nexar.

\textbf{Evaluation.} Following existing layer-wise analyses of MLLMs~\cite{lin2025multi_layer_visual_feature_fusion,chen2025look_shallower,yu2025howmllms,liu2025visualrepresentations,wu2026dropoff}, we measure the performance of each layer on the evaluation set of each dataset and compare the layers. Classifier training, the normal references of kNN and PatchCore, and feature standardization use the training data only.
\space

\begin{table}[!tp]\centering
  \caption{Best feature (feature position and layer) of each model and its performance (\%) on five video datasets. V-Enc-$k$: vision encoder layer~$k$; LLM-$k$: image tokens at LLM layer~$k$; LLM-$k^{\dagger}$: last token at LLM layer~$k$.}\label{tab:video_best}\vspace{6pt}\small
  \begin{adjustbox}{max width=\linewidth}\begin{tabular}{@{}ll@{\hspace{17.49pt}}l@{\hspace{5pt}}r@{\hspace{17.49pt}}l@{\hspace{5pt}}r@{\hspace{17.49pt}}l@{\hspace{5pt}}r@{\hspace{17.49pt}}l@{\hspace{5pt}}r@{}}
\toprule
 Dataset & Supervision & \multicolumn{2}{@{}c@{\hspace{17.49pt}}}{Qwen2.5-VL} & \multicolumn{2}{@{}c@{\hspace{17.49pt}}}{Qwen3.5} & \multicolumn{2}{@{}c@{\hspace{17.49pt}}}{InternVL3} & \multicolumn{2}{@{}c@{}}{InternVL3.5} \\
\midrule
\multirow{2}{*}{UCF-Crime (AUROC)} & WVAD & \makebox[4.5em][l]{LLM-24$^{\dagger}$} & 86.0 & \makebox[4.5em][l]{LLM-24} & 86.5 & \makebox[4.5em][l]{LLM-25} & 87.4 & \multicolumn{2}{@{}c@{}}{--} \\
 & UVAD & \makebox[4.5em][l]{LLM-26$^{\dagger}$} & 72.6 & \makebox[4.5em][l]{LLM-26} & 73.5 & \makebox[4.5em][l]{LLM-26$^{\dagger}$} & 80.1 & \multicolumn{2}{@{}c@{}}{--} \\
\midrule
\multirow{2}{*}{XD-Violence (AP)} & WVAD & \makebox[4.5em][l]{LLM-25} & 83.7 & \makebox[4.5em][l]{LLM-25} & 81.2 & \makebox[4.5em][l]{LLM-25} & 82.4 & \multicolumn{2}{@{}c@{}}{--} \\
 & UVAD & \makebox[4.5em][l]{LLM-23} & 48.7 & \makebox[4.5em][l]{LLM-11} & 50.6 & \makebox[4.5em][l]{LLM-26$^{\dagger}$} & 58.4 & \multicolumn{2}{@{}c@{}}{--} \\
\midrule
\multirow{2}{*}{TAD (AUROC)} & WVAD & \makebox[4.5em][l]{LLM-23$^{\dagger}$} & 94.7 & \makebox[4.5em][l]{LLM-30$^{\dagger}$} & 94.8 & \makebox[4.5em][l]{LLM-17} & 94.1 & \makebox[4.5em][l]{LLM-24$^{\dagger}$} & 93.9 \\
 & UVAD & \makebox[4.5em][l]{LLM-26$^{\dagger}$} & 93.7 & \makebox[4.5em][l]{LLM-15} & 93.7 & \makebox[4.5em][l]{LLM-24$^{\dagger}$} & 93.8 & \makebox[4.5em][l]{LLM-23$^{\dagger}$} & 91.9 \\
\midrule
\multirow{3}{*}{UBnormal (AUROC)} & WVAD & \makebox[4.5em][l]{LLM-17} & 80.6 & \makebox[4.5em][l]{LLM-24} & 83.4 & \makebox[4.5em][l]{LLM-21$^{\dagger}$} & 79.4 & \makebox[4.5em][l]{LLM-30} & 75.5 \\
 & UVAD & \makebox[4.5em][l]{LLM-21$^{\dagger}$} & 66.2 & \makebox[4.5em][l]{LLM-24} & 67.5 & \makebox[4.5em][l]{LLM-25$^{\dagger}$} & 70.6 & \makebox[4.5em][l]{LLM-27$^{\dagger}$} & 67.4 \\
 & FSVAD & \makebox[4.5em][l]{LLM-22$^{\dagger}$} & 78.6 & \makebox[4.5em][l]{LLM-26} & 81.5 & \makebox[4.5em][l]{LLM-20$^{\dagger}$} & 76.6 & \makebox[4.5em][l]{LLM-27} & 73.9 \\
\midrule
\multirow{1}{*}{UCSD Ped2 (AUROC)} & UVAD & \makebox[4.5em][l]{V-Enc-26} & 93.7 & \makebox[4.5em][l]{V-Enc-26} & 94.2 & \makebox[4.5em][l]{LLM-11} & 96.5 & \makebox[4.5em][l]{LLM-34} & 95.0 \\
\bottomrule
\end{tabular}
\end{adjustbox}
  \par\vspace{3ex}
  \normalsize\caption{Best feature of each model and its performance (clip-level~AP,~\%) on~Nexar.}\label{tab:video_best_nexar}\vspace{6pt}\small
  \begin{adjustbox}{max width=\linewidth}\begin{tabular}{@{}ll@{\hspace{21.34pt}}l@{\hspace{5pt}}r@{\hspace{21.34pt}}l@{\hspace{5pt}}r@{\hspace{21.34pt}}l@{\hspace{5pt}}r@{\hspace{21.34pt}}l@{\hspace{5pt}}r@{}}
\toprule
 Dataset & Supervision & \multicolumn{2}{@{}c@{\hspace{21.34pt}}}{Qwen2.5-VL} & \multicolumn{2}{@{}c@{\hspace{21.34pt}}}{Qwen3-VL} & \multicolumn{2}{@{}c@{\hspace{21.34pt}}}{Qwen3.5} & \multicolumn{2}{@{}c@{}}{InternVL3} \\
\midrule
Nexar (AP) & FSVAD (clip-level) & \makebox[4.5em][l]{V-Enc-16} & 68.1 & \makebox[4.5em][l]{LLM-25$^{\dagger}$} & 66.0 & \makebox[4.5em][l]{LLM-13$^{\dagger}$} & 69.5 & \makebox[4.5em][l]{LLM-26} & 66.4 \\
\bottomrule
\end{tabular}
\end{adjustbox}\end{table}

\section{Evaluation of layer-wise features for video anomaly detection}\label{sec:video}
This section reports the performance of layer-wise features on the six video anomaly detection datasets, in the order of effective layers (Section~\ref{app:video}), differences across supervision settings (Section~\ref{sec:video_supervision}), differences across models (Section~\ref{sec:video_models}), and differences across datasets (Section~\ref{sec:video_datasets}).

\subsection{Effective layers}\label{app:video}
\textbf{Best features.} For video anomaly detection, the layers in the second half of the LLM were the most effective. Tables~\ref{tab:video_best} and~\ref{tab:video_best_nexar} list the best feature and its performance for each combination of dataset, supervision setting, and model. A dash (--) in a table marks a combination that is not evaluated. The best feature was in the second half of the LLM (a layer whose index exceeds half the number of LLM layers) in most combinations. In the WVAD and FSVAD settings, it was there in all combinations other than the clip-level FSVAD setting on Nexar. Most of the combinations whose best feature was not in the second half of the LLM were on UCSD~Ped2 and Nexar (Section~\ref{sec:video_datasets}). Apart from these, for Qwen3.5 in the UVAD setting on XD-Violence and TAD, the best feature was a middle layer of the LLM image tokens (layers 11 and 15 of 32). In the combinations where an LLM layer was best, the median relative depth of the best layer (layer index divided by the number of layers) was 0.79, and the final LLM layer was never the best.

\begin{figure}[!tp]\centering
\includegraphics[page=1,width=.98\linewidth]{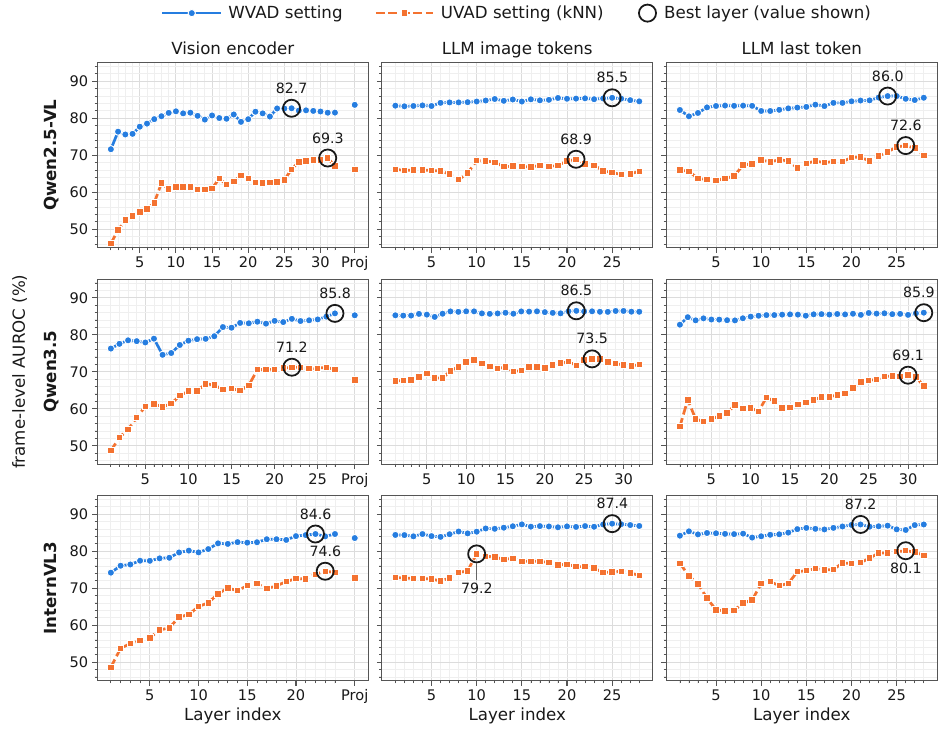}
\caption{Layer-wise curves on UCF-Crime (frame-level~AUROC,~\%). Rows are models and columns are feature positions. Solid: WVAD setting; dashed: UVAD setting (kNN). Proj is the projector output. A circle marks the best layer of each curve, with its performance.}\label{fig:profiles1}\end{figure}

\begin{figure}[!tp]\centering
\includegraphics[page=1,width=.98\linewidth]{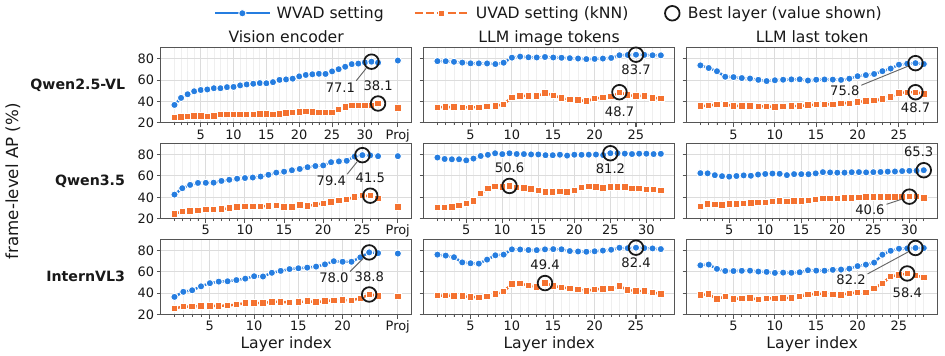}
\caption{Layer-wise curves on XD-Violence (frame-level~AP,~\%).}\label{fig:profiles2}\end{figure}

\textbf{Vision encoder and projector.}\label{sec:videoprofiles} %
In the vision encoder, performance increased with depth in the WVAD and FSVAD settings on UCF-Crime, XD-Violence, and UBnormal, but the best layer did not reach the performance of the best LLM layer. Figure~\ref{fig:profiles1} shows the layer-wise curves of all models on UCF-Crime. In the WVAD and FSVAD settings on UCF-Crime, XD-Violence, and UBnormal, the relative depth of the best vision encoder layer was at least 0.81 in all combinations. For example, in the WVAD setting on XD-Violence (Fig.~\ref{fig:profiles2}), the frame-level~AP of the vision encoder was 36.5 to 42.5 at layer 1 and 77.1 to 79.4 at the best layer. The position of the best vision encoder layer in the UVAD setting is described in Section~\ref{sec:video_datasets}. On UCF-Crime, XD-Violence, TAD, and UBnormal, the best LLM layer (the higher of the image tokens and the last token) outperformed the best vision encoder layer in all combinations, by 0.4 to 19.6~points. The projector output was within 1~point of the final vision encoder layer in more than half of the combinations and was 0.5 to 21.6~points below the best feature.

\textbf{LLM image tokens.} In the WVAD setting on UCF-Crime and XD-Violence, the performance of the LLM image tokens at LLM layer 1 was close to that of the final vision encoder layer, and it peaked in the second half of the LLM. In the WVAD setting on these two datasets, the image tokens at LLM layer 1 were within 1.9~points of the final vision encoder layer for every model. For example, in the WVAD setting on UCF-Crime (Fig.~\ref{fig:profiles1}), the frame-level~AUROC of the image tokens was 83.4 to 85.2 at layer 1 and 85.5 to 87.4 at the best layer (layer 24 or 25 for all three models). In the WVAD setting on XD-Violence, it was 75.9 to 77.7 at layer 1 and 81.2 to 83.7 at the best layer (layer 25 for all three models). In all 40 combinations, the best layer of the image tokens was earlier than the final layer. Section~\ref{sec:video_supervision} compares the drop at the final layer between supervision settings.

\begin{figure}[!tp]\centering
\includegraphics[page=2,width=.98\linewidth]{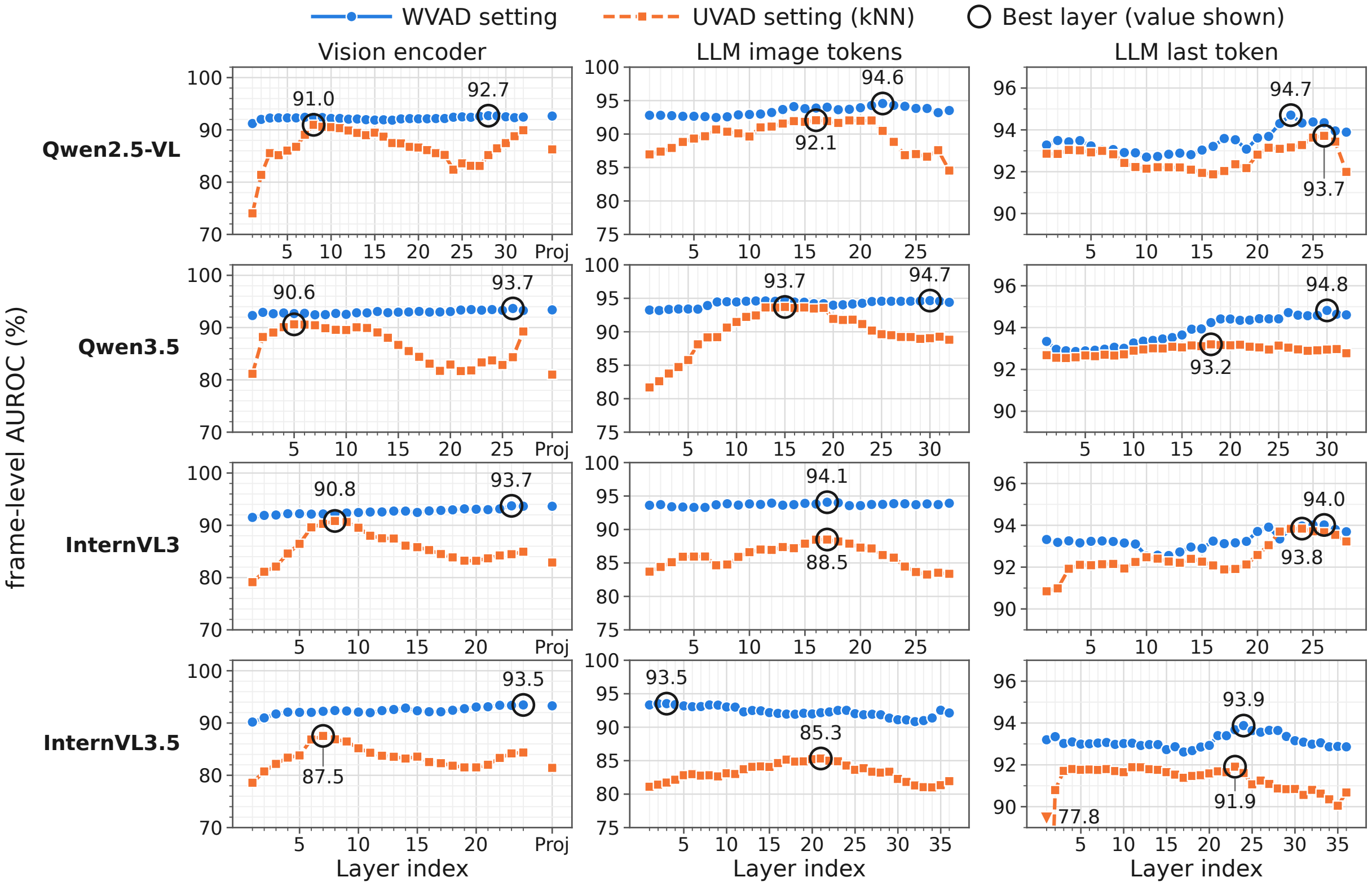}
\caption{Layer-wise curves on TAD (frame-level~AUROC,~\%). $\blacktriangledown$ marks a point below the lower edge of the panel, with its value.}\label{fig:profiles3}\end{figure}

\textbf{LLM last token.} On UCF-Crime, XD-Violence, and UBnormal, the performance averaged over the first half of the LLM layers was lower for the last token than for the image tokens in all 24 combinations (by 0.2 to 17.4~points). In the UVAD setting on TAD, for all four models, the last token outperformed the image tokens even in the average over the first half of the layers (Fig.~\ref{fig:profiles3}). On UCF-Crime and XD-Violence, the performance of the last token increased in the late layers, and the relative depth of its best layer was at least 0.75 in all 12 combinations. For example, for Qwen2.5-VL in the WVAD setting on XD-Violence (28 LLM layers), the frame-level~AP of the last token was 59.1 at layer 9, 64.6 at layer 21, and 75.8 at the best layer, layer 27. For InternVL3 in the UVAD setting on XD-Violence (28 LLM layers), it was 40.6 at layer 20 and 58.4 at the best layer, layer 26, which exceeded the 49.4 of the best layer of the image tokens. Whether the image tokens or the last token performed better at the best layer depended on the model and the dataset (Sections~\ref{sec:video_models} and~\ref{sec:video_datasets}).

\textbf{Discussion.} A possible reason why the second half of the LLM was effective is that a feature of the vision encoder and a feature of the LLM cover different ranges of frames. With our input, the vision encoder processes the 8~frames taken from a segment one frame at a time and independently. The LLM, in contrast, processes the image tokens of the 8~frames as a single sequence. This hypothesis is consistent with two of our results. First, on UCF-Crime, XD-Violence, TAD, and UBnormal, where actions and events are the anomalies, the best LLM layer outperformed the best vision encoder layer in every combination. Second, on UCSD~Ped2, where non-pedestrian objects such as bicycles and carts on a walkway are treated as anomalies, the LLM last token was not the best for any of the four models: the vision encoder was the best for two models and the LLM image tokens were the best for two models (Section~\ref{sec:video_datasets}). In addition, because the performance of the last token increased in the late layers on UCF-Crime and XD-Violence, the content of the image tokens of the eight frames is likely aggregated into the last token in the second half of the LLM. The final LLM layer was not the best, likely because its features are trained for generating the response and are not intended to separate normal from anomalous samples. If so, the performance of the final layer is expected to drop far below that of the best layer in the UVAD setting, where the distance between features is used directly as the anomaly score. On UCF-Crime, XD-Violence, and TAD, the best--final gap of the LLM image tokens was larger in the UVAD setting than in the WVAD setting (Section~\ref{sec:video_supervision}), which is consistent with this interpretation. On UBnormal, the best--final gap was at most 2.4~points in both settings.

\subsection{Differences across supervision settings}\label{sec:video_supervision}

\begin{figure}[!tp]\centering
  \includegraphics[width=1\linewidth]{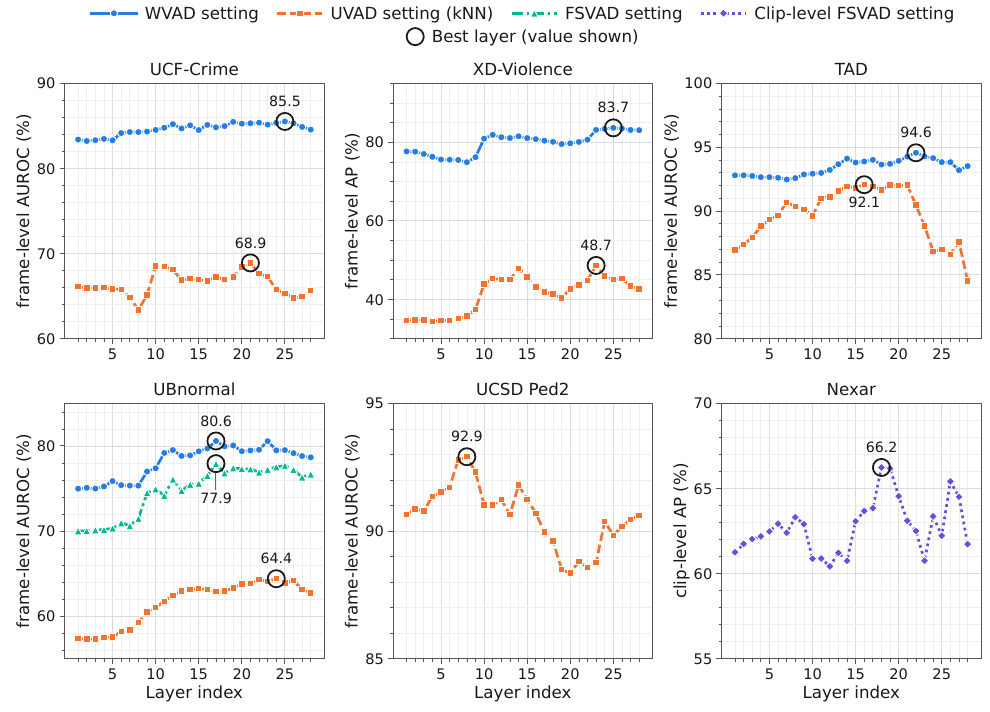}
  \caption{Layer-wise curves of the Qwen2.5-VL LLM image tokens on the six video datasets (frame-level~AP for XD-Violence, clip-level~AP for Nexar, frame-level~AUROC for the others;~\%). Solid: WVAD setting; dashed: UVAD setting (kNN); dash-dotted: FSVAD setting; dotted: clip-level FSVAD setting. A circle marks the best layer of each curve, with its performance.}\label{fig:video}\end{figure}

\textbf{Best--worst gap.} On UCF-Crime and TAD, the choice of layer affected performance strongly in the UVAD setting and only slightly in the WVAD setting. Table~\ref{tab:pairs} gives the best--worst gap (Section~\ref{sec:best_layer}) and the best--final gap of the LLM image tokens in the WVAD and UVAD settings. On UCF-Crime and TAD, the best--worst gap was larger in the UVAD setting in all combinations compared: it was 0.8 to 3.6~points in the WVAD setting and 4.3 to 12.0~points in the UVAD setting. Figure~\ref{fig:video} shows the layer-wise curves of the Qwen2.5-VL LLM image tokens on the six datasets. For example, on TAD, the frame-level~AUROC in the WVAD setting was 94.6 at the best layer (layer 22 of 28) and 92.5 at the worst layer (layer 7). In the UVAD setting, it was 92.1 at the best layer (layer 16) and 84.5 at the worst layer (layer 28). On XD-Violence, the best--worst gap (a difference in frame-level~AP) was large even in the WVAD setting, at 6.6 to 14.9~points, and it was 13.3 to 20.2~points in the UVAD setting. On UBnormal, it was 4.1 to 5.6~points in the WVAD setting and 2.6 to 7.7~points in the UVAD setting. In the WVAD setting on XD-Violence, the worst layer lay within LLM layers 5 to 8, and its performance (67.6 to 74.9) was lower than that of layer 1 (75.9 to 77.7). On UCF-Crime, XD-Violence, and TAD, the final layer in the WVAD setting was close to the best layer: the best--final gap was 0.2 to 1.4~points. In the UVAD setting, it was 1.6 to 10.2~points, larger than in the WVAD setting in all combinations on these three datasets. On UBnormal, it was 1.6 to 2.4~points in the WVAD setting and 0.5 to 2.0~points in the UVAD setting, and it was larger in the WVAD setting for three of the four models. This comparison covers UCF-Crime, XD-Violence, TAD, and UBnormal, which were evaluated in both the WVAD and UVAD settings.

\begin{table}[!tp]\centering
  \caption{Best--worst gap and best--final gap of the LLM image tokens in the WVAD and UVAD settings. Each cell is the range across models, in~points.}\label{tab:pairs}\vspace{6pt}\small
  \begin{adjustbox}{max width=\linewidth}\begin{tabular}{llcccc}
\toprule
 & & \multicolumn{2}{c}{Best--worst gap} & \multicolumn{2}{c}{Best--final gap} \\
\cmidrule(l{\tabcolsep}r{\tabcolsep}){3-4}\cmidrule(l{\tabcolsep}r{\tabcolsep}){5-6}
Dataset & Metric & WVAD setting & UVAD setting & WVAD setting & UVAD setting\\
\midrule
UCF-Crime & frame-level AUROC & 1.6--3.6 & 5.5--7.4 & 0.3--1.0 & 1.6--5.8 \\
XD-Violence & frame-level AP & 6.6--14.9 & 13.3--20.2 & 0.6--1.3 & 4.2--10.2 \\
TAD & frame-level AUROC & 0.8--2.7 & 4.3--12.0 & 0.2--1.4 & 3.4--7.5 \\
UBnormal & frame-level AUROC & 4.1--5.6 & 2.6--7.7 & 1.6--2.4 & 0.5--2.0 \\
\bottomrule
\end{tabular}
\end{adjustbox}\end{table}

\textbf{Position of the best layer.} The position of the best layer also changed with the supervision setting, but the index of the best layer did not tell how much the choice of layer changed performance. For example, for the LLM image tokens of Qwen2.5-VL on TAD (28~layers, Fig.~\ref{fig:video}), the best layer was layer 22 in the WVAD setting and layer 16 in the UVAD setting. The frame-level~AUROC of layers 16 and 22 was 93.9 and 94.6 in the WVAD setting and 92.1 and 90.5 in the UVAD setting, so the order of the two layers was reversed between the settings. For the LLM image tokens of InternVL3 on TAD (28~layers, Fig.~\ref{fig:profiles3}), in contrast, the best layer was layer 17 in both settings, but the best--worst gap was 0.8~points in the WVAD setting and 5.2~points in the UVAD setting. In the WVAD setting on TAD, the best layer of the image tokens was shallow for InternVL3.5 (layer 3 of 36) and deep for Qwen3.5 (layer 30 of 32), but the best--worst gaps were 2.7 and~1.5~points.

\textbf{Performance of the best feature.} Among UCF-Crime, TAD, and UBnormal, evaluated by frame-level~AUROC, the difference in performance between the WVAD and UVAD settings was smallest on TAD. The performance of the best feature (Table~\ref{tab:video_best}) was higher in the WVAD setting in all 14 combinations, and the difference was 7.3 to 13.4~points on UCF-Crime, 24.0 to 35.0~points on XD-Violence (a difference in frame-level~AP), 0.3 to 2.0~points on TAD, and 8.1 to 15.9~points on UBnormal. For example, InternVL3 reached 94.1 in the WVAD setting and 93.8 in the UVAD setting on TAD, and 82.4 in the WVAD setting and 58.4 in the UVAD setting on XD-Violence.

\textbf{FSVAD setting.} On UBnormal, the performance of the best feature was higher in the WVAD setting than in the FSVAD setting for all four models (by 1.6 to 2.8~points, Table~\ref{tab:video_best}). For example, Qwen2.5-VL reached 80.6 in the WVAD setting (layer 17 of the LLM image tokens) and 78.6 in the FSVAD setting (layer 22 of the LLM last token).

\textbf{Discussion.} In the UVAD setting, kNN uses the distance between features directly as the anomaly score, so the difference between the features of different layers likely appears directly in performance. In the WVAD and FSVAD settings, in contrast, the trained classifier can likely weight and extract the components that contribute to detecting anomalies even from the features of layers other than the best layer. For Qwen2.5-VL on TAD, layer 22 outperformed layer 16 in the WVAD setting and layer 16 outperformed layer 22 in the UVAD setting. This suggests that layer 22 also contains the components that contribute to detecting anomalies and that the kNN distance hardly reflects them. The best--worst gap in the WVAD setting was larger on XD-Violence (6.6 to 14.9~points in frame-level~AP) and UBnormal (4.1 to 5.6~points) than on UCF-Crime and TAD (0.8 to 3.6~points). On XD-Violence and UBnormal, the performance of the LLM features far exceeds that of the vision-encoder features (Section~\ref{sec:video_datasets}). On these two datasets, the best layer of the LLM image tokens outperformed the best layer of the vision encoder in the WVAD setting as well (by 1.8 to 6.6~points on XD-Violence and 2.7 to 6.7~points on UBnormal). TAD, where the difference in performance between the WVAD and UVAD settings was 0.3 to 2.0~points, consists of traffic videos recorded mostly by surveillance cameras mounted on roads~\cite{lv2021tad}. XD-Violence, where the difference in frame-level~AP was 24.0 to 35.0~points, consists of videos from movies, sports, games, hand-held cameras, and other sources~\cite{wu2020xdviolence}. Presumably, the more diverse the normal videos are, the more the distance to the nearest normal training segment reflects the difference in scenes rather than the presence of an anomaly. This is also consistent with the high UVAD performance of 93.7 to 96.5 on UCSD~Ped2 (Table~\ref{tab:video_best}), whose videos are captured at one location~\cite{mahadevan2010anomaly,sultani2018ucfcrime}. UBnormal is constructed so that the anomaly types in the test set do not overlap with those in the training set~\cite{acsintoae2022ubnormal}. On UBnormal, the WVAD setting outperformed the FSVAD setting for all four models.
\space
\subsection{Differences across models}\label{sec:video_models}
\textbf{Performance of the best feature.} For video anomaly detection, we compared three models: Qwen2.5-VL, Qwen3.5, and InternVL3. We compared four models on TAD, UBnormal, and UCSD~Ped2, where InternVL3.5 was added, and on Nexar, where Qwen3-VL was added. In the UVAD setting, the performance of the best feature (Table~\ref{tab:video_best}) was highest for InternVL3 on all five datasets (UCF-Crime, XD-Violence, TAD, UBnormal, and UCSD~Ped2). On UCF-Crime, InternVL3 scored 80.1, Qwen3.5 scored 73.5, and Qwen2.5-VL scored 72.6; on XD-Violence, the scores in the same order were 58.4, 50.6, and 48.7. In the WVAD setting, the model with the highest performance differed between datasets. The highest model was InternVL3 on UCF-Crime (87.4), Qwen2.5-VL on XD-Violence (83.7), and Qwen3.5 on TAD and UBnormal (94.8 and 83.4). The difference between the highest and the lowest model in the WVAD setting was 1.4~points on UCF-Crime, 2.5~points on XD-Violence, and 0.9~points on TAD, smaller than the 7.5, 9.7, and 1.9~points in the UVAD setting. On UBnormal, the performance of the best feature ranged from 75.5 (InternVL3.5) to 83.4 (Qwen3.5) in the WVAD setting and from 66.2 to 70.6 in the UVAD setting, so the difference between models was larger in the WVAD setting. Qwen3.5 was also the highest model in the FSVAD setting on UBnormal and in the clip-level FSVAD setting on Nexar (81.5 and 69.5, Table~\ref{tab:video_best_nexar}).

\textbf{Range across models at each feature position.} In the UVAD setting, the range of best-layer performance across models was larger at the LLM image tokens, the LLM last token, or both than at the vision encoder. This range is the maximum minus the minimum at each feature position, taken over the three models on UCF-Crime and XD-Violence and over the four models including InternVL3.5 on TAD and UBnormal. In the UVAD setting, this range at the vision encoder was, in the order of UCF-Crime, XD-Violence, TAD, and UBnormal, 5.3, 3.4, 3.5, and 2.1~points. In the same order, it was 10.3, 1.9, 8.4, and 3.8~points at the LLM image tokens and 11.0, 17.8, 1.9, and 5.3~points at the LLM last token. On UCF-Crime, for example, the best-layer performance of the vision encoder was 74.6 for InternVL3, 71.2 for Qwen3.5, and 69.3 for Qwen2.5-VL, and the best-layer performance of the LLM last token was 80.1 for InternVL3, 72.6 for Qwen2.5-VL, and 69.1 for Qwen3.5. The range at the LLM exceeded the range at the vision encoder at both the image tokens and the last token on UCF-Crime and UBnormal, at the last token on XD-Violence, and at the image tokens on TAD. In the WVAD setting, this range was 16.9~points at the last token on XD-Violence and 0.9 to 7.9~points at the other feature positions and datasets.

\textbf{Image tokens and last token.} Whether the LLM image tokens or the LLM last token performed better depended on the model. In the UVAD setting on UCF-Crime, XD-Violence, TAD, and UBnormal, the best-layer performance of InternVL3 was higher for the last token on all four datasets (by 0.9 to 9.0~points). That of Qwen3.5 was higher for the image tokens on all four datasets (by 0.5 to 10.0~points). For InternVL3.5, the last token was also higher on TAD and UBnormal, the two datasets on which it was evaluated (by 6.6 and~3.7~points). For Qwen2.5-VL, the difference between the last token and the image tokens was 0.0 to 3.7~points. In the WVAD setting on XD-Violence (Fig.~\ref{fig:profiles2}), the best-layer performance of the last token was below that of the image tokens by 15.9~points for Qwen3.5, 7.9~points for Qwen2.5-VL, and 0.2~points for InternVL3 (Table~\ref{tab:scene}).

\begin{table}[!tp]\centering
  \caption{LLM image tokens (averaged) and LLM last token in the WVAD setting and the UVAD setting (kNN). Each value is the best-layer performance (\%), with the layer number as subscript. Bold marks the higher of the two feature positions.}\label{tab:scene}\vspace{6pt}\small
  \begin{adjustbox}{max width=\linewidth}\setlength{\tabcolsep}{6pt}%
\begin{tabular}{llcccc}
\toprule
 & & \multicolumn{2}{c}{WVAD setting} & \multicolumn{2}{c}{UVAD setting} \\
\cmidrule(l{\tabcolsep}r{\tabcolsep}){3-4}\cmidrule(l{\tabcolsep}r{\tabcolsep}){5-6}
Dataset & Model & \begin{tabular}[b]{@{}c@{}}LLM image\\tokens\end{tabular} & \begin{tabular}[b]{@{}c@{}}LLM last\\token\end{tabular} & \begin{tabular}[b]{@{}c@{}}LLM image\\tokens\end{tabular} & \begin{tabular}[b]{@{}c@{}}LLM last\\token\end{tabular} \\
\midrule
\multirow{3}{*}{UCF-Crime (AUROC)} & Qwen2.5-VL & 85.5$_{25}$ & \textbf{86.0}$_{24}$ & 68.9$_{21}$ & \textbf{72.6}$_{26}$ \\
 & Qwen3.5 & \textbf{86.5}$_{24}$ & 85.9$_{32}$ & \textbf{73.5}$_{26}$ & 69.1$_{30}$ \\
 & InternVL3 & \textbf{87.4}$_{25}$ & 87.2$_{21}$ & 79.2$_{10}$ & \textbf{80.1}$_{26}$ \\
\midrule
\multirow{3}{*}{XD-Violence (AP)} & Qwen2.5-VL & \textbf{83.7}$_{25}$ & 75.8$_{27}$ & \textbf{48.7}$_{23}$ & 48.7$_{27}$ \\
 & Qwen3.5 & \textbf{81.2}$_{25}$ & 65.3$_{32}$ & \textbf{50.6}$_{11}$ & 40.6$_{30}$ \\
 & InternVL3 & \textbf{82.4}$_{25}$ & 82.2$_{27}$ & 49.4$_{14}$ & \textbf{58.4}$_{26}$ \\
\midrule
\multirow{4}{*}{TAD (AUROC)} & Qwen2.5-VL & 94.6$_{22}$ & \textbf{94.7}$_{23}$ & 92.1$_{16}$ & \textbf{93.7}$_{26}$ \\
 & Qwen3.5 & 94.7$_{30}$ & \textbf{94.8}$_{30}$ & \textbf{93.7}$_{15}$ & 93.2$_{18}$ \\
 & InternVL3 & \textbf{94.1}$_{17}$ & 94.0$_{26}$ & 88.5$_{17}$ & \textbf{93.8}$_{24}$ \\
 & InternVL3.5 & 93.5$_{3\phantom{0}}$ & \textbf{93.9}$_{24}$ & 85.3$_{21}$ & \textbf{91.9}$_{23}$ \\
\midrule
\multirow{4}{*}{UBnormal (AUROC)} & Qwen2.5-VL & \textbf{80.6}$_{17}$ & 79.2$_{25}$ & 64.4$_{24}$ & \textbf{66.2}$_{21}$ \\
 & Qwen3.5 & \textbf{83.4}$_{24}$ & 78.9$_{23}$ & \textbf{67.5}$_{24}$ & 65.3$_{20}$ \\
 & InternVL3 & 77.3$_{22}$ & \textbf{79.4}$_{21}$ & 64.2$_{22}$ & \textbf{70.6}$_{25}$ \\
 & InternVL3.5 & \textbf{75.5}$_{30}$ & 74.2$_{26}$ & 63.7$_{13}$ & \textbf{67.4}$_{27}$ \\
\midrule
\multirow{4}{*}{UCSD Ped2 (AUROC)} & Qwen2.5-VL & \multicolumn{2}{c}{--} & \textbf{92.9}$_{8\phantom{0}}$ & 88.3$_{4\phantom{0}}$ \\
 & Qwen3.5 & \multicolumn{2}{c}{--} & \textbf{93.4}$_{1\phantom{0}}$ & 85.8$_{10}$ \\
 & InternVL3 & \multicolumn{2}{c}{--} & \textbf{96.5}$_{11}$ & 89.0$_{11}$ \\
 & InternVL3.5 & \multicolumn{2}{c}{--} & \textbf{95.0}$_{34}$ & 86.7$_{21}$ \\
\bottomrule
\end{tabular}
\end{adjustbox}\end{table}

\begin{figure}[!tp]\centering
\includegraphics[page=3,width=.98\linewidth]{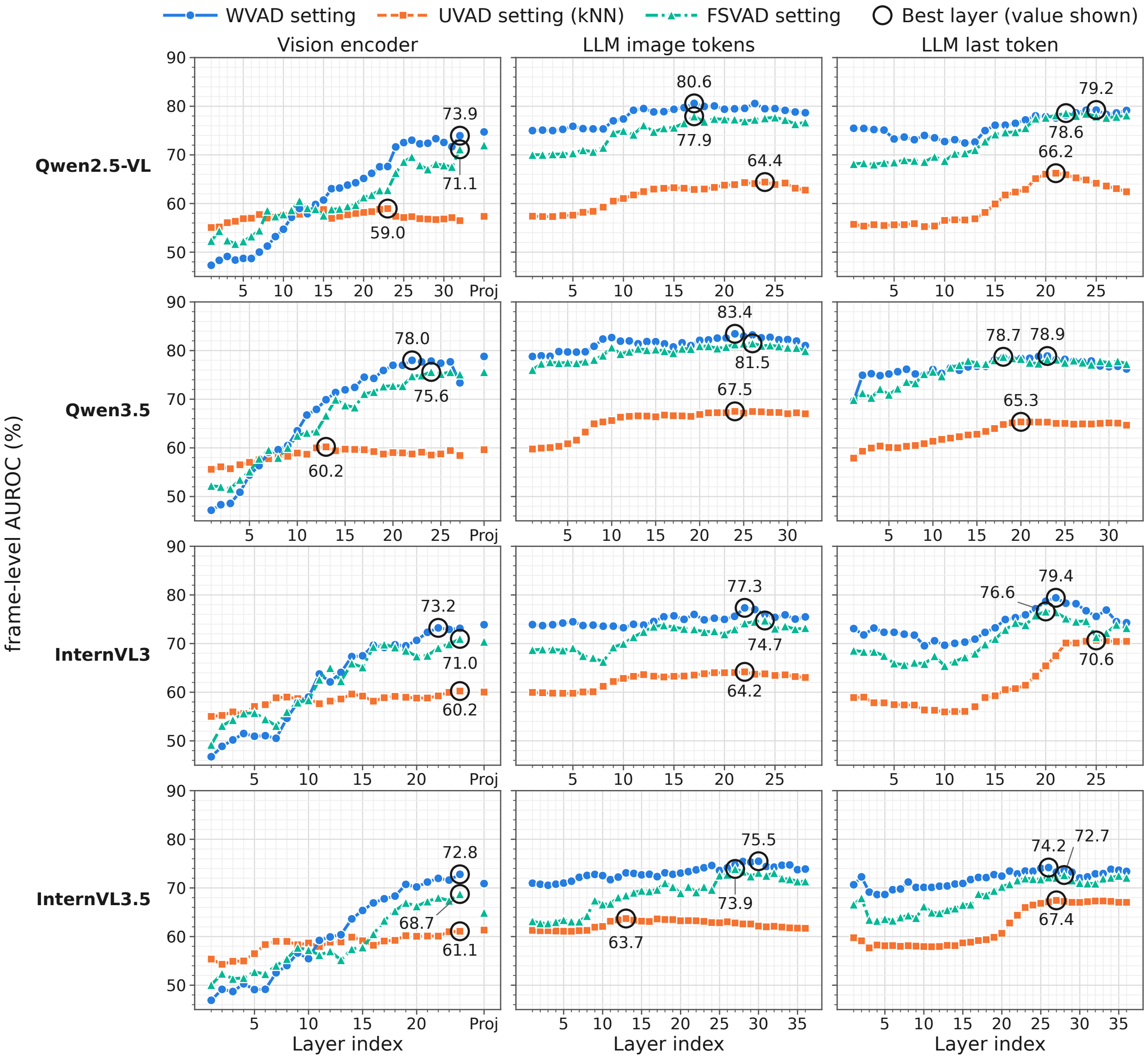}
\caption{Layer-wise curves on UBnormal (frame-level~AUROC,~\%). Dash-dotted lines denote the FSVAD setting.}\label{fig:profiles4}\end{figure}

\textbf{Vision encoder versus LLM.} In the WVAD setting, the difference in performance between the best LLM layer and the best vision encoder layer was smaller for Qwen3.5 than for Qwen2.5-VL on all four datasets. This difference on UCF-Crime, XD-Violence, TAD, and UBnormal was 3.3, 6.6, 2.0, and 6.7~points for Qwen2.5-VL and 0.7, 1.8, 1.1, and 5.4~points for Qwen3.5. In the WVAD setting, the best vision encoder layer of Qwen3.5 was 1.0 to 4.1~points higher than that of Qwen2.5-VL. For example, in the WVAD setting on UCF-Crime, the best vision encoder layer scored 82.7 for Qwen2.5-VL and 85.8 for Qwen3.5, and the best LLM layer scored 86.0 and 86.5. In the UVAD setting, this difference was smaller for Qwen3.5 on UCF-Crime and XD-Violence, larger for Qwen3.5 on TAD, and about the same on UBnormal.

\textbf{Discussion.} In the UVAD setting, the range across models of the best-layer performance was 2.1 to 5.3~points at the vision encoder, 1.9 to 10.3~points at the LLM image tokens, and 1.9 to 17.8~points at the LLM last token. Between the Qwen and InternVL models, in addition to the vision encoder and the LLM, the frame input format (eight images for the Qwen models, an eight-frame video for the InternVL models) and the input resolution (the model default for the Qwen models, 448$\times$448 for the InternVL models) differ. In the UVAD setting on UCF-Crime, XD-Violence, TAD, and UBnormal, the best feature of InternVL3 was the LLM last token in every case (Table~\ref{tab:video_best}). The best-layer performance of the last token was highest for InternVL3 on all four of these datasets, exceeding the second-highest model by 0.1 to 9.7~points. In contrast, the model with the highest best-layer performance of the vision encoder differed between datasets: InternVL3 on UCF-Crime (74.6), Qwen3.5 on XD-Violence (41.5), Qwen2.5-VL on TAD (91.0), and InternVL3.5 on UBnormal (61.1). The high performance of InternVL3 in the UVAD setting is likely due mainly to the features of the LLM last token. In the UVAD setting on UCF-Crime, XD-Violence, and UBnormal, Qwen3.5 was the model with the lowest best-layer performance of the last token. This is likely because, with the chat template of Qwen3.5, the last token is the position where the reasoning block starts.
\subsection{Differences across datasets}\label{sec:video_datasets}
\textbf{LLM layers versus vision encoder.} In both the WVAD and UVAD settings, the difference in performance between the best LLM layer and the best vision encoder layer was large on XD-Violence and UBnormal and small on UCF-Crime and TAD. In the WVAD setting, this difference was, in the order of UCF-Crime, XD-Violence, TAD, and UBnormal, 0.7 to 3.3~points, 1.8 to 6.6~points, 0.4 to 2.0~points, and 2.7 to 6.7~points. In the UVAD setting, it was, in the same order, 2.3 to 5.5~points, 9.1 to 19.6~points, 2.7 to 4.4~points, and 6.3 to 10.4~points (Figs.~\ref{fig:profiles1}, \ref{fig:profiles2}, \ref{fig:profiles3}, and~\ref{fig:profiles4}). The values for XD-Violence are differences in frame-level~AP, and the values for the other three datasets are differences in frame-level~AUROC. This ordering held for every model in both settings. On UCSD~Ped2 and Nexar, the vision encoder gave the best feature in some combinations (Tables~\ref{tab:video_best} and~\ref{tab:video_best_nexar}). Layer 26 of the vision encoder was the best for Qwen2.5-VL and Qwen3.5 on UCSD~Ped2 (93.7 and 94.2). Qwen2.5-VL also had its best feature at layer 16 of the vision encoder in the clip-level FSVAD setting on Nexar (68.1).

\begin{figure}[!tp]\centering
\includegraphics[page=5,width=.98\linewidth]{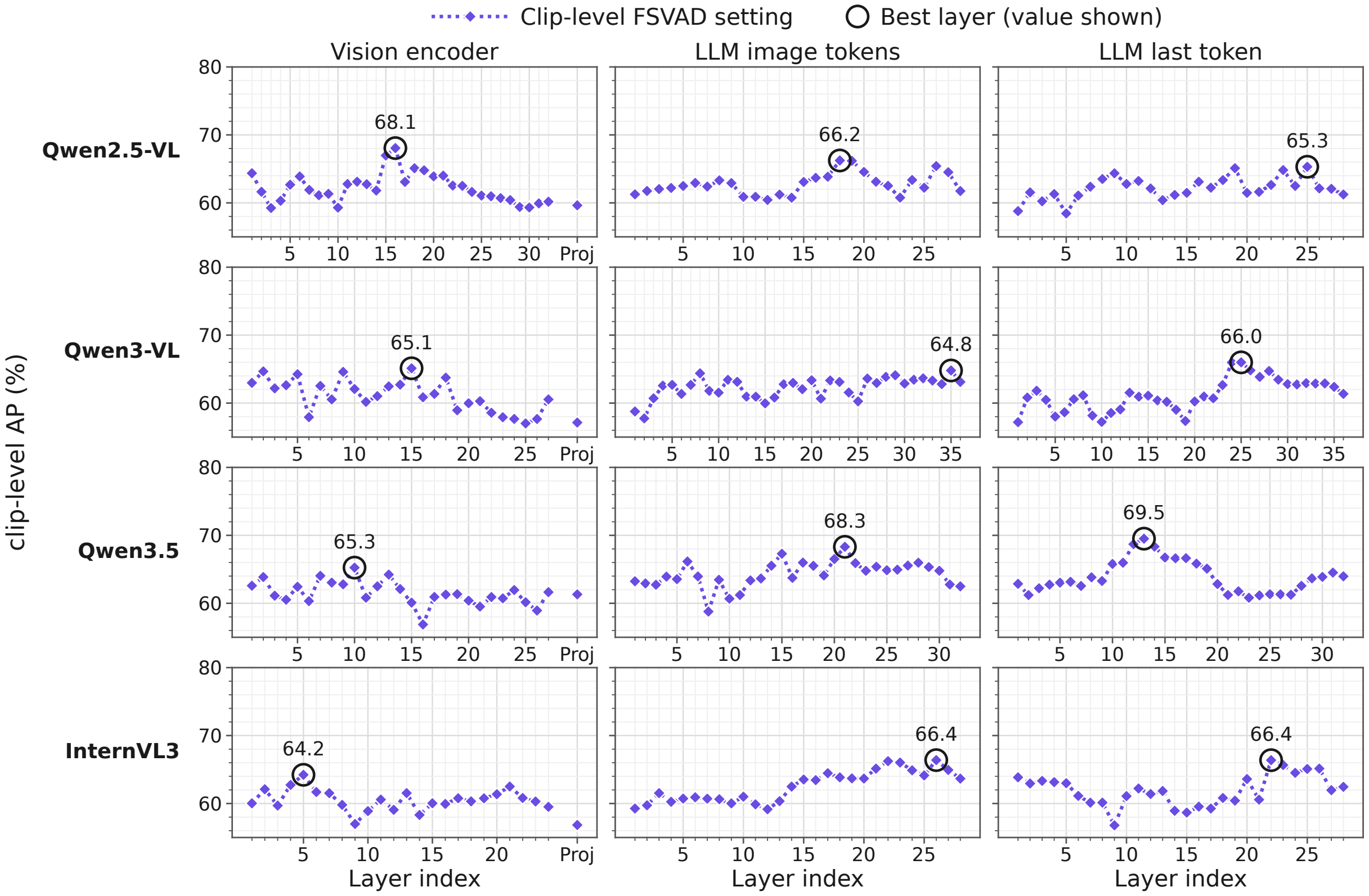}
\caption{Layer-wise curves on Nexar (clip-level~AP,~\%). Dotted lines denote the clip-level FSVAD setting.}\label{fig:profiles6}\end{figure}

\begin{figure}[!tp]\centering
\includegraphics[page=4,width=.98\linewidth]{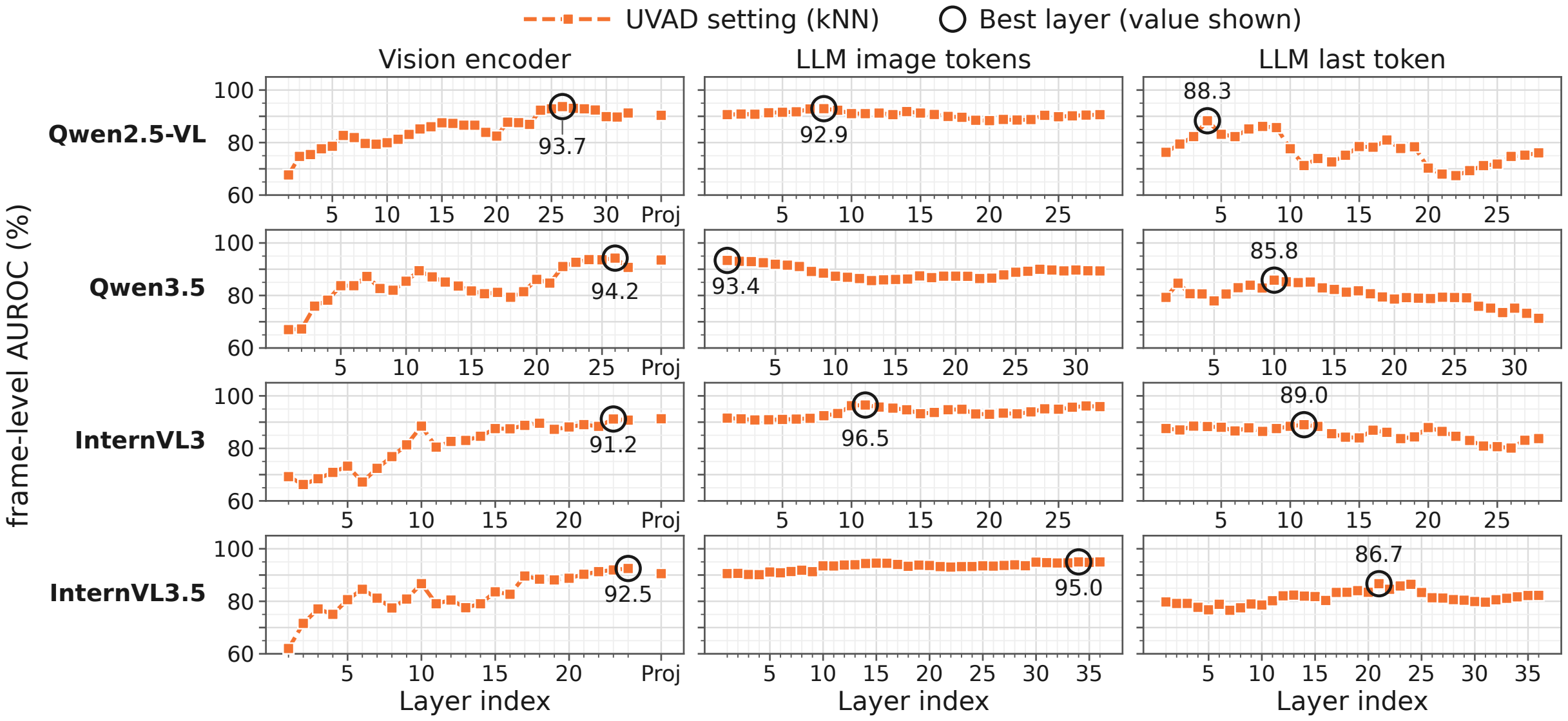}
\caption{Layer-wise curves on UCSD~Ped2 (frame-level~AUROC,~\%) in the UVAD setting (kNN).}\label{fig:profiles5}\end{figure}

\textbf{Position of the best vision encoder layer.} The best vision encoder layer was not near the final layer in the UVAD setting on TAD and in the clip-level FSVAD setting on Nexar. In the UVAD setting on TAD (Fig.~\ref{fig:profiles3}), the best layer of the four models was between layers 5 and 8 (of 24 to 32~layers), and the performance was 87.5 to 91.0 at the best layer and 84.4 to 89.9 at the final layer. In the clip-level FSVAD setting on Nexar (Fig.~\ref{fig:profiles6}), the best layer of the four models was between layers 5 and 16, and the performance was 64.2 to 68.1 at the best layer and 59.5 to 61.6 at the final layer. In the UVAD setting on UCF-Crime and XD-Violence, in contrast, the relative depth of the best vision encoder layer was at least 0.81 in all six combinations.

\begin{table}[!tp]\centering
  \caption{Class-wise frame-level~AUROC (\%) on XD-Violence in the WVAD setting. Each value is the best-layer performance of the class, with the layer number as subscript. Bold marks the highest feature position for each model and class.}\label{tab:class_xd}\vspace{6pt}\small
  \begin{adjustbox}{max width=\linewidth}\setlength{\tabcolsep}{4pt}%
\begin{tabular}{lccccccccc}
\toprule
 & \multicolumn{3}{c}{Qwen2.5-VL} & \multicolumn{3}{c}{Qwen3.5} & \multicolumn{3}{c}{InternVL3} \\
\cmidrule(l{\tabcolsep}r{\tabcolsep}){2-4}\cmidrule(l{\tabcolsep}r{\tabcolsep}){5-7}\cmidrule(l{\tabcolsep}r{\tabcolsep}){8-10}
 &  & \multicolumn{2}{c}{LLM} &  & \multicolumn{2}{c}{LLM} &  & \multicolumn{2}{c}{LLM} \\
\cmidrule(l{\tabcolsep}r{\tabcolsep}){3-4}\cmidrule(l{\tabcolsep}r{\tabcolsep}){6-7}\cmidrule(l{\tabcolsep}r{\tabcolsep}){9-10}
Class & \begin{tabular}[b]{@{}c@{}}Vision\\encoder\end{tabular} & \begin{tabular}[b]{@{}c@{}}Image\\tokens\end{tabular} & \begin{tabular}[b]{@{}c@{}}Last\\token\end{tabular} & \begin{tabular}[b]{@{}c@{}}Vision\\encoder\end{tabular} & \begin{tabular}[b]{@{}c@{}}Image\\tokens\end{tabular} & \begin{tabular}[b]{@{}c@{}}Last\\token\end{tabular} & \begin{tabular}[b]{@{}c@{}}Vision\\encoder\end{tabular} & \begin{tabular}[b]{@{}c@{}}Image\\tokens\end{tabular} & \begin{tabular}[b]{@{}c@{}}Last\\token\end{tabular} \\
\midrule
Fighting & 82.4$_{31}$ & \textbf{87.1}$_{26}$ & 86.9$_{25}$ & 84.1$_{27}$ & \textbf{89.1}$_{22}$ & 87.9$_{32}$ & 86.1$_{24}$ & \textbf{89.1}$_{17}$ & 87.8$_{28}$ \\
Shooting & 76.5$_{19}$ & \textbf{81.8}$_{18}$ & 81.6$_{13}$ & 78.4$_{16}$ & \textbf{84.0}$_{15}$ & 83.4$_{32}$ & 78.9$_{18}$ & 82.7$_{18}$ & \textbf{82.8}$_{19}$ \\
Riot & \textbf{92.0}$_{31}$ & 91.8$_{1\phantom{0}}$ & 91.7$_{24}$ & 91.9$_{26}$ & \textbf{91.9}$_{1\phantom{0}}$ & 90.9$_{8\phantom{0}}$ & \textbf{91.8}$_{23}$ & 91.8$_{1\phantom{0}}$ & 91.2$_{1\phantom{0}}$ \\
Abuse & 82.5$_{31}$ & \textbf{86.0}$_{13}$ & 84.9$_{24}$ & 85.7$_{24}$ & \textbf{87.8}$_{9\phantom{0}}$ & 85.7$_{12}$ & 86.6$_{24}$ & \textbf{89.2}$_{11}$ & 87.7$_{1\phantom{0}}$ \\
Car accident & 60.6$_{30}$ & \textbf{63.8}$_{23}$ & 63.1$_{28}$ & 67.7$_{27}$ & \textbf{72.7}$_{20}$ & 63.4$_{30}$ & 61.8$_{19}$ & 65.6$_{16}$ & \textbf{68.6}$_{27}$ \\
Explosion & 85.0$_{28}$ & \textbf{88.8}$_{26}$ & 86.4$_{27}$ & 87.2$_{26}$ & \textbf{88.9}$_{32}$ & 84.8$_{31}$ & 86.6$_{23}$ & \textbf{89.8}$_{26}$ & 88.3$_{24}$ \\
\bottomrule
\end{tabular}
\end{adjustbox}\end{table}
\begin{table}[!tp]\centering
  \caption{Class-wise frame-level~AUROC (\%) on UCF-Crime in the WVAD setting. Each value is the best-layer performance of the class, with the layer number as subscript. Bold marks the highest feature position for each model and class.}\label{tab:class_ucf}\vspace{6pt}\small
  \begin{adjustbox}{max width=\linewidth}\setlength{\tabcolsep}{4pt}%
\begin{tabular}{lccccccccc}
\toprule
 & \multicolumn{3}{c}{Qwen2.5-VL} & \multicolumn{3}{c}{Qwen3.5} & \multicolumn{3}{c}{InternVL3} \\
\cmidrule(l{\tabcolsep}r{\tabcolsep}){2-4}\cmidrule(l{\tabcolsep}r{\tabcolsep}){5-7}\cmidrule(l{\tabcolsep}r{\tabcolsep}){8-10}
 &  & \multicolumn{2}{c}{LLM} &  & \multicolumn{2}{c}{LLM} &  & \multicolumn{2}{c}{LLM} \\
\cmidrule(l{\tabcolsep}r{\tabcolsep}){3-4}\cmidrule(l{\tabcolsep}r{\tabcolsep}){6-7}\cmidrule(l{\tabcolsep}r{\tabcolsep}){9-10}
Class & \begin{tabular}[b]{@{}c@{}}Vision\\encoder\end{tabular} & \begin{tabular}[b]{@{}c@{}}Image\\tokens\end{tabular} & \begin{tabular}[b]{@{}c@{}}Last\\token\end{tabular} & \begin{tabular}[b]{@{}c@{}}Vision\\encoder\end{tabular} & \begin{tabular}[b]{@{}c@{}}Image\\tokens\end{tabular} & \begin{tabular}[b]{@{}c@{}}Last\\token\end{tabular} & \begin{tabular}[b]{@{}c@{}}Vision\\encoder\end{tabular} & \begin{tabular}[b]{@{}c@{}}Image\\tokens\end{tabular} & \begin{tabular}[b]{@{}c@{}}Last\\token\end{tabular} \\
\midrule
Abuse & \textbf{63.0}$_{12}$ & 47.9$_{5\phantom{0}}$ & 59.0$_{28}$ & \textbf{66.5}$_{10}$ & 58.5$_{23}$ & 60.9$_{25}$ & 66.3$_{5\phantom{0}}$ & 63.2$_{17}$ & \textbf{77.3}$_{22}$ \\
Arrest & 68.5$_{1\phantom{0}}$ & \textbf{74.5}$_{24}$ & 73.3$_{21}$ & 67.1$_{5\phantom{0}}$ & \textbf{71.4}$_{25}$ & 64.5$_{19}$ & 68.5$_{24}$ & \textbf{75.7}$_{14}$ & 73.6$_{22}$ \\
Arson & 67.1$_{10}$ & 66.2$_{12}$ & \textbf{67.2}$_{24}$ & 66.1$_{27}$ & \textbf{69.3}$_{11}$ & 65.8$_{9\phantom{0}}$ & 70.1$_{2\phantom{0}}$ & 70.8$_{15}$ & \textbf{71.4}$_{28}$ \\
Assault & \textbf{87.7}$_{12}$ & 84.4$_{1\phantom{0}}$ & 84.6$_{7\phantom{0}}$ & \textbf{94.0}$_{15}$ & 89.2$_{17}$ & 86.1$_{9\phantom{0}}$ & \textbf{91.4}$_{12}$ & 86.4$_{14}$ & 90.1$_{24}$ \\
Burglary & \textbf{66.1}$_{27}$ & 64.7$_{19}$ & 65.4$_{14}$ & 71.8$_{24}$ & 78.4$_{14}$ & \textbf{79.4}$_{8\phantom{0}}$ & 71.4$_{24}$ & \textbf{78.8}$_{21}$ & 75.9$_{20}$ \\
Explosion & 53.9$_{2\phantom{0}}$ & 53.8$_{17}$ & \textbf{64.2}$_{24}$ & \textbf{66.7}$_{1\phantom{0}}$ & 55.0$_{21}$ & 59.5$_{30}$ & 46.9$_{24}$ & 51.9$_{17}$ & \textbf{54.7}$_{28}$ \\
Fighting & \textbf{71.0}$_{22}$ & 62.1$_{1\phantom{0}}$ & 61.9$_{20}$ & 66.6$_{20}$ & \textbf{67.6}$_{16}$ & 66.9$_{20}$ & 69.0$_{23}$ & 71.2$_{24}$ & \textbf{74.0}$_{27}$ \\
RoadAccidents & 58.3$_{21}$ & 63.2$_{23}$ & \textbf{67.5}$_{24}$ & 63.9$_{18}$ & 66.7$_{22}$ & \textbf{69.4}$_{19}$ & 66.9$_{17}$ & 63.8$_{24}$ & \textbf{66.9}$_{25}$ \\
Robbery & 69.6$_{29}$ & 76.2$_{25}$ & \textbf{77.1}$_{28}$ & 78.5$_{26}$ & \textbf{82.5}$_{1\phantom{0}}$ & 76.9$_{27}$ & 63.5$_{24}$ & 77.3$_{26}$ & \textbf{78.0}$_{25}$ \\
Shooting & 67.6$_{26}$ & \textbf{70.2}$_{12}$ & 69.0$_{25}$ & 68.6$_{21}$ & \textbf{70.4}$_{9\phantom{0}}$ & 65.6$_{15}$ & 75.4$_{22}$ & 77.6$_{18}$ & \textbf{78.2}$_{1\phantom{0}}$ \\
Shoplifting & 66.0$_{15}$ & \textbf{73.9}$_{12}$ & 67.1$_{24}$ & 70.7$_{20}$ & \textbf{71.5}$_{24}$ & 69.9$_{14}$ & \textbf{70.9}$_{12}$ & 66.0$_{8\phantom{0}}$ & 70.4$_{8\phantom{0}}$ \\
Stealing & 86.6$_{26}$ & \textbf{87.5}$_{3\phantom{0}}$ & 85.7$_{6\phantom{0}}$ & \textbf{88.7}$_{24}$ & 86.5$_{32}$ & 88.0$_{27}$ & \textbf{90.1}$_{19}$ & 86.8$_{11}$ & 86.8$_{2\phantom{0}}$ \\
Vandalism & 79.1$_{21}$ & 74.7$_{7\phantom{0}}$ & \textbf{83.1}$_{2\phantom{0}}$ & 76.4$_{7\phantom{0}}$ & \textbf{84.6}$_{25}$ & 83.0$_{25}$ & 84.0$_{23}$ & \textbf{86.4}$_{22}$ & 86.0$_{28}$ \\
\bottomrule
\end{tabular}
\end{adjustbox}\end{table}

\textbf{Image tokens and last token.} In the UVAD setting, UCSD~Ped2 was the only dataset on which the LLM image tokens outperformed the last token for all four models. Table~\ref{tab:scene} lists the performance of the LLM image tokens and the LLM last token at their best layers on the five datasets other than Nexar. In Tables~\ref{tab:scene}--\ref{tab:class_ucf} and~\ref{tab:catl_mvtec}--\ref{tab:fuse_video_summary}, bold is judged on unrounded values, so a bold value can equal another value after rounding. On UCSD~Ped2, the best-layer performance was 92.9 to 96.5 for the image tokens and 85.8 to 89.0 for the last token, and the last token was a further 4.5 to 14.5~points lower at the final layer (Fig.~\ref{fig:profiles5}). On the other four datasets in the UVAD setting, which of the two was higher depended on the model (Section~\ref{sec:video_models}). On the four datasets in the WVAD setting, the image tokens were higher in most combinations, and on XD-Violence they were higher for all three models, by 0.2 to 15.9~points.

\textbf{Differences across anomaly classes.} On XD-Violence, the best feature position differed between anomaly classes. Tables~\ref{tab:class_xd} and~\ref{tab:class_ucf} list the frame-level~AUROC computed only on the anomalous videos of each class, for the best layer of each class in the WVAD setting. On XD-Violence, the LLM image tokens or the LLM last token were the best in most combinations of six classes and three models. For example, for Car accident, the best was the image tokens for Qwen2.5-VL (63.8), the image tokens for Qwen3.5 (72.7), and the last token for InternVL3 (68.6). The other two combinations were Qwen2.5-VL and InternVL3 on Riot, where the vision encoder scored 92.0 and 91.8 and the two LLM feature positions 91.2 to 91.8. On UCF-Crime as well, the LLM image tokens or the LLM last token were the best in most combinations of 13~classes and three models. Among the combinations where an LLM feature position was the best, the image tokens were the best more often than the last token on XD-Violence, whereas the two were the best equally often on UCF-Crime.

\textbf{Discussion.} The difference in performance between the best LLM layer and the best vision encoder layer is likely large on datasets where anomalies are hard to detect from the appearance of a single frame. This interpretation is consistent with the hypothesis in Section~\ref{app:video}. In UBnormal, both normal and anomalous videos are generated for each scene, and objects such as people and cars perform both normal and anomalous actions~\cite{acsintoae2022ubnormal}. The best vision encoder layer in the UVAD setting scored 59.0 to 61.1 on UBnormal (Figure~\ref{fig:profiles4}), which suggests that, with features of the appearance of a single frame, the difference between normal and anomalous segments hardly appears in the distance to the normal training segments. XD-Violence consists of videos from movies, sports, games, hand-held cameras, car cameras, and other sources~\cite{wu2020xdviolence}. UCF-Crime is limited to videos captured by surveillance cameras~\cite{sultani2018ucfcrime}, and TAD is recorded mostly by surveillance cameras mounted on roads~\cite{lv2021tad}. We therefore consider that the appearance of a single frame varies with the filming method and the scene, rather than with the presence of an anomaly, more in XD-Violence than in these two datasets. The relation that the difference from the LLM is larger when the performance of the vision encoder is lower also appeared between the two classes of XD-Violence on which the vision encoder scored the highest and the lowest of the six classes. For Riot, on which it scored the highest (91.8 to 92.0), the difference between the vision encoder and the best LLM layer was within 0.2~points (the vision encoder was the best for Qwen2.5-VL and InternVL3). For Car accident, on which it scored the lowest (60.6 to 67.7), the LLM exceeded the vision encoder by 3.1 to 6.9~points (Table~\ref{tab:class_xd}). On Riot, the best layer of the LLM image tokens was layer 1, the layer closest to the vision encoder, for all three models, and Riot was the only class on XD-Violence where the best layer of the image tokens was layer 1. UCSD~Ped2 consists of videos from a static camera overlooking a pedestrian walkway, and non-pedestrian objects such as bicycles and carts are treated as anomalies~\cite{mahadevan2010anomaly}. We therefore consider that differences in object appearance appear in the mean of the image tokens, whereas aggregation into the last token weakens these differences (Table~\ref{tab:scene}).
\FloatBarrier
\space
\space
\section{Evaluation of layer-wise features for image anomaly detection}\label{sec:image}
This section reports the performance of layer-wise features on three image anomaly detection datasets (MVTec~AD, VisA, and MVTec~LOCO~AD) in the following order: effective layers (Sec.~\ref{sec:image_layers}), differences across models (Sec.~\ref{sec:image_models}), differences across datasets and anomaly types (Sec.~\ref{sec:image_datasets}), and differences across categories (Sec.~\ref{sec:image_categories}). Performance differences are computed from unrounded values.

\subsection{Effective layers}\label{sec:image_layers}
\begin{figure}[!tp]\centering
\includegraphics[width=.96\linewidth]{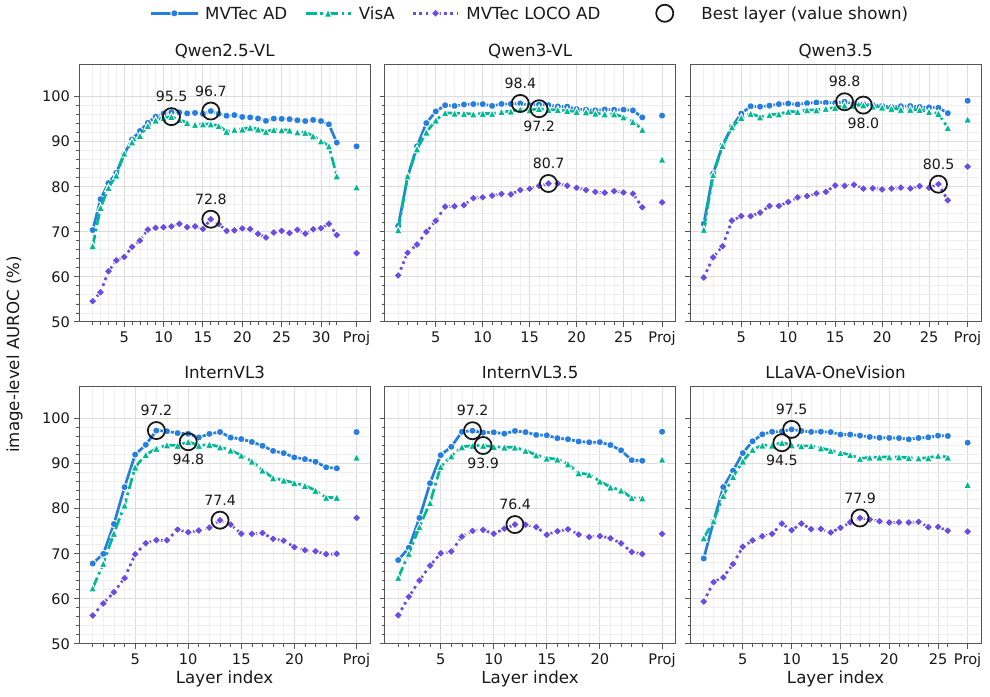}
\caption{Layer-wise curves of PatchCore with standardized vision-encoder features for six models (image-level~AUROC,~\%, category average). Solid blue: MVTec~AD; dash-dotted green: VisA; dotted violet: MVTec~LOCO~AD. Proj is the projector output. A circle marks the best layer of each curve, and the number is its performance.}\label{fig:models}\end{figure}

\textbf{Vision encoder.} With PatchCore, the middle layers were the most effective within the vision encoder. Figure~\ref{fig:models} shows the layer-wise curves of PatchCore on the vision encoders of the six models. In every pair of the six models and three datasets, the best layer lay before the final layer, and the best--final gap ranged from 1.5 to 13.1~points (median 5.1). In the 12 pairs on MVTec~AD and VisA, the relative depth of the best layer (the layer number divided by the number of layers) ranged from 0.29 to 0.67. For example, for Qwen2.5-VL on MVTec~AD (32 vision-encoder layers), the image-level~AUROC was 96.7 at the best layer (layer 16) and 89.7 at the final layer. Sec.~\ref{sec:image_categories} describes the best layers of individual categories.

\begin{figure}[!tp]\centering
\includegraphics[page=7,width=.98\linewidth]{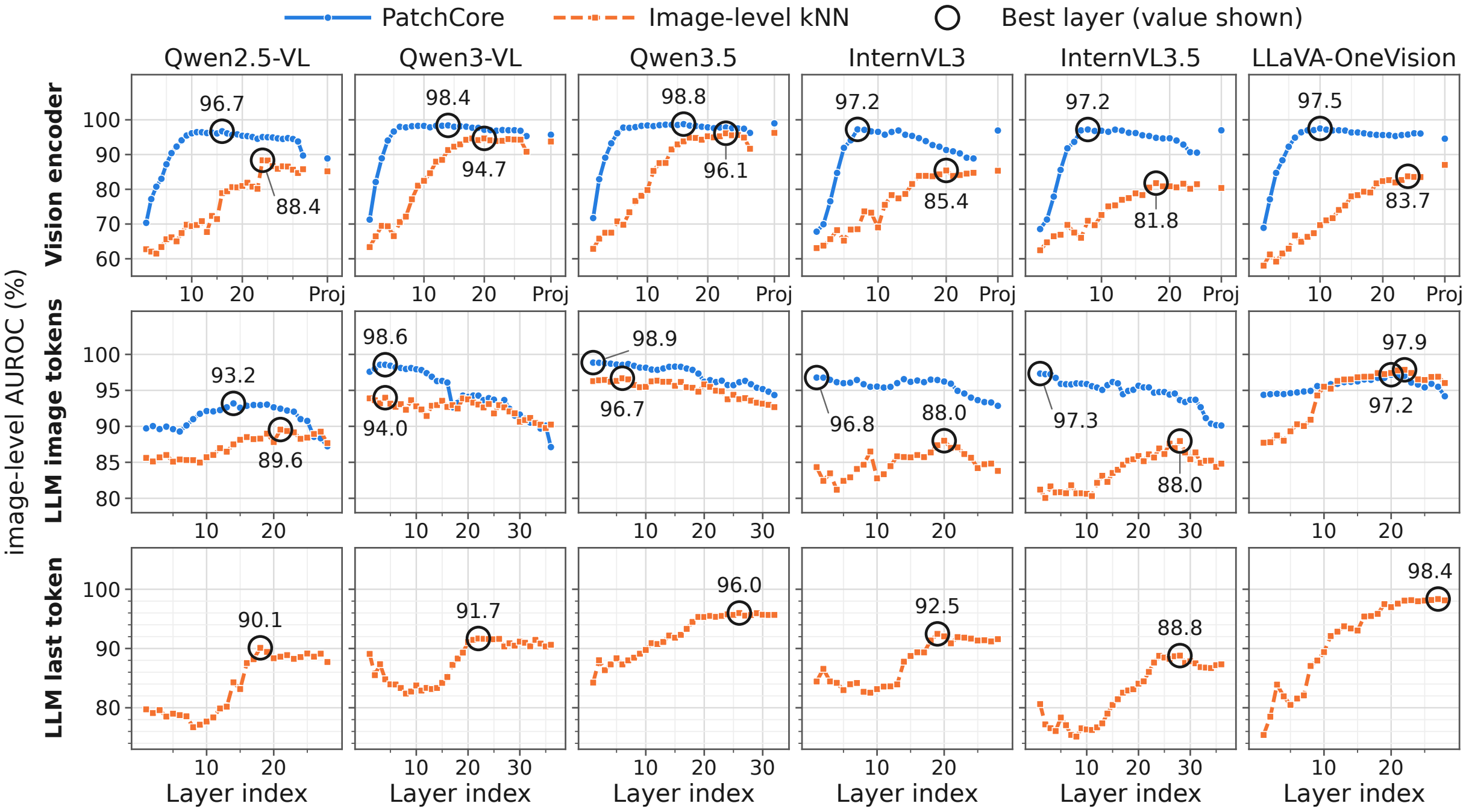}
\caption{Layer-wise curves on MVTec~AD (six models, average over 15~categories, image-level~AUROC,~\%). Rows are feature positions and columns are models. Solid blue: PatchCore with standardized features; dashed orange: image-level~kNN. Proj is the projector output. A circle marks the best layer of each curve, with its performance.}\label{fig:profiles7}\end{figure}

\begin{figure}[!tp]\centering
\includegraphics[page=8,width=.98\linewidth]{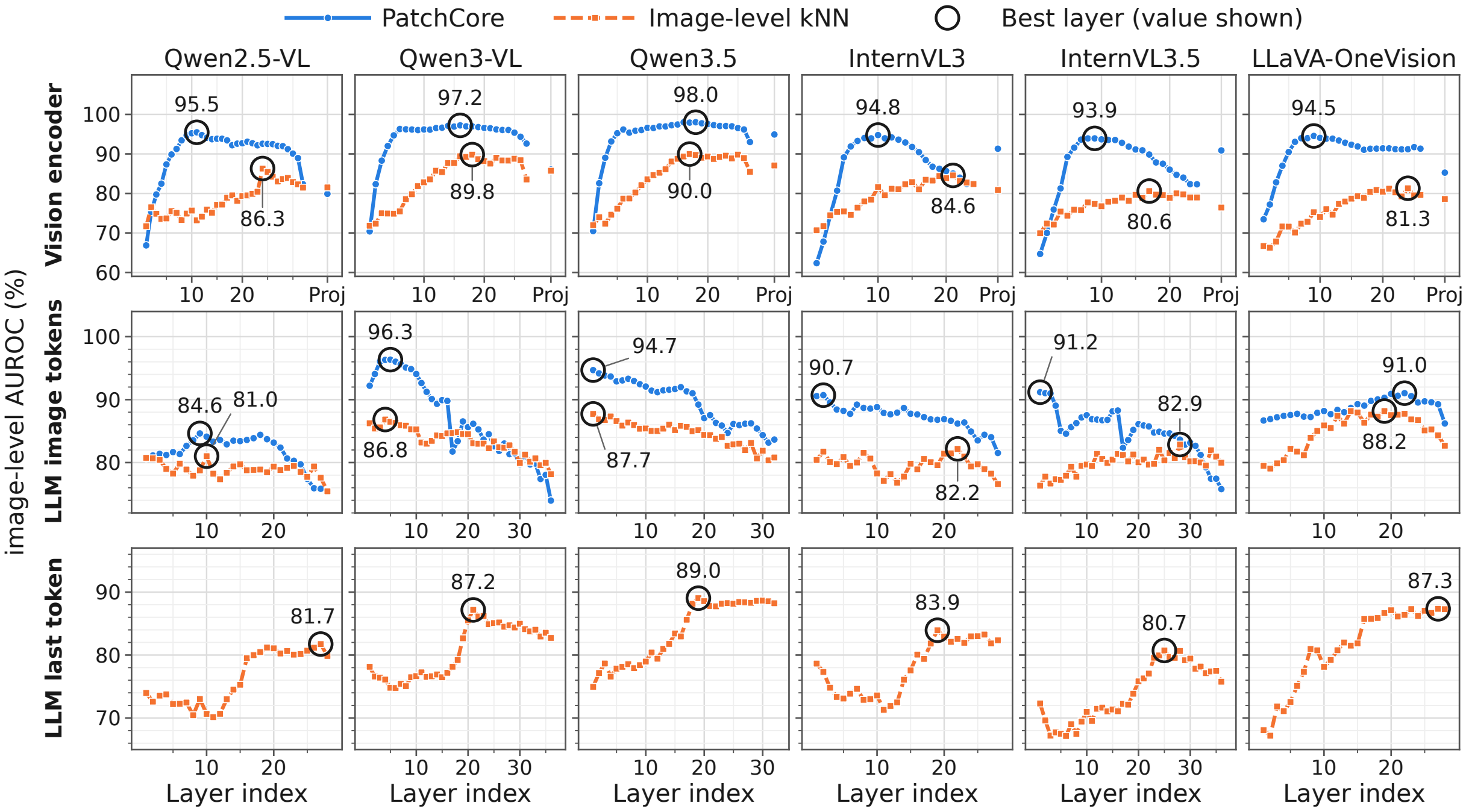}
\caption{Layer-wise curves on VisA (six models, average over 12~categories, image-level~AUROC,~\%).}\label{fig:profiles8}\end{figure}

\textbf{LLM image tokens.}\label{sec:imageprofiles}
On MVTec~AD and VisA, for four of the six models, the performance of PatchCore on the LLM image tokens was highest in the early LLM layers and decreased with depth. Figures~\ref{fig:profiles7} and~\ref{fig:profiles8} show the layer-wise curves of all models on MVTec~AD and VisA. On MVTec~AD and VisA, the best layer of the image tokens lay within LLM layers 1 to 5 for four models (Qwen3-VL, Qwen3.5, InternVL3, and InternVL3.5). The best layers of Qwen2.5-VL were layer 14 on MVTec~AD and layer 9 on VisA, and those of LLaVA-OneVision were layer 20 on MVTec~AD and layer 22 on VisA (both LLMs have 28~layers). For example, for InternVL3.5 on MVTec~AD (36 LLM layers), the image-level~AUROC of the image tokens was 97.3 at layer 1 and 90.1 at the final layer. The best--final gap of the image tokens ranged from 3.0 to 22.4~points over the 18 pairs. The best layer of the LLM image tokens exceeded the best layer of the vision encoder by 1~point or more only on MVTec~LOCO~AD (Sec.~\ref{sec:image_datasets}).

\textbf{Image-level kNN.} With image-level~kNN, the best layer of the vision encoder lay deeper than with PatchCore for most models. In the 12 pairs on MVTec~AD and VisA, the relative depth of the best vision-encoder layer ranged from 0.29 to 0.67 with PatchCore and from 0.63 to 0.92 with image-level~kNN (Figs.~\ref{fig:profiles7} and \ref{fig:profiles8}). At the best vision-encoder layers, PatchCore exceeded image-level~kNN by 2.6 to 15.4~points in all 12 pairs. In the best performance over all feature positions, PatchCore was also higher in most pairs, by 2.3 to 11.1~points. The remaining pair was LLaVA-OneVision on MVTec~AD, where image-level~kNN on the LLM last token reached 98.4 and PatchCore reached 97.5. Section~\ref{sec:image_datasets} compares the two methods on MVTec~LOCO~AD by anomaly type.

\textbf{Discussion.} The middle layers of the vision encoder were presumably effective with PatchCore because patch-level nearest-neighbor distances require features that retain the local appearance of each patch. The original PatchCore paper points out that the last-level features of ImageNet-pretrained networks lose localized nominal information and are biased towards the task of natural image classification. It therefore uses mid-level features~\cite{roth2022patchcore}. Our results show that, for the vision encoders of MLLMs as well, intermediate layers are more effective than the final layer for patch-level matching. This interpretation is consistent with two results of this paper. First, with image-level~kNN, which represents the whole image by one vector, the best vision-encoder layer lay at a relative depth of 0.63 or deeper. The content of the whole image is presumably represented in the features of the deep layers. Second, the performance of the LLM image tokens with PatchCore on MVTec~AD and VisA was highest in the early LLM layers and decreased with depth for four of the six models. In video anomaly detection, the later LLM layers were presumably effective because the LLM integrates information across frames (Sec.~\ref{app:video}). PatchCore on MVTec~AD and VisA matches patches within a single image, so passing through the LLM layers presumably adds no information beyond that of the best vision-encoder layer.

\subsection{Differences across models}\label{sec:image_models}
\begin{figure}[!tp]\centering
\includegraphics[page=9,width=.98\linewidth]{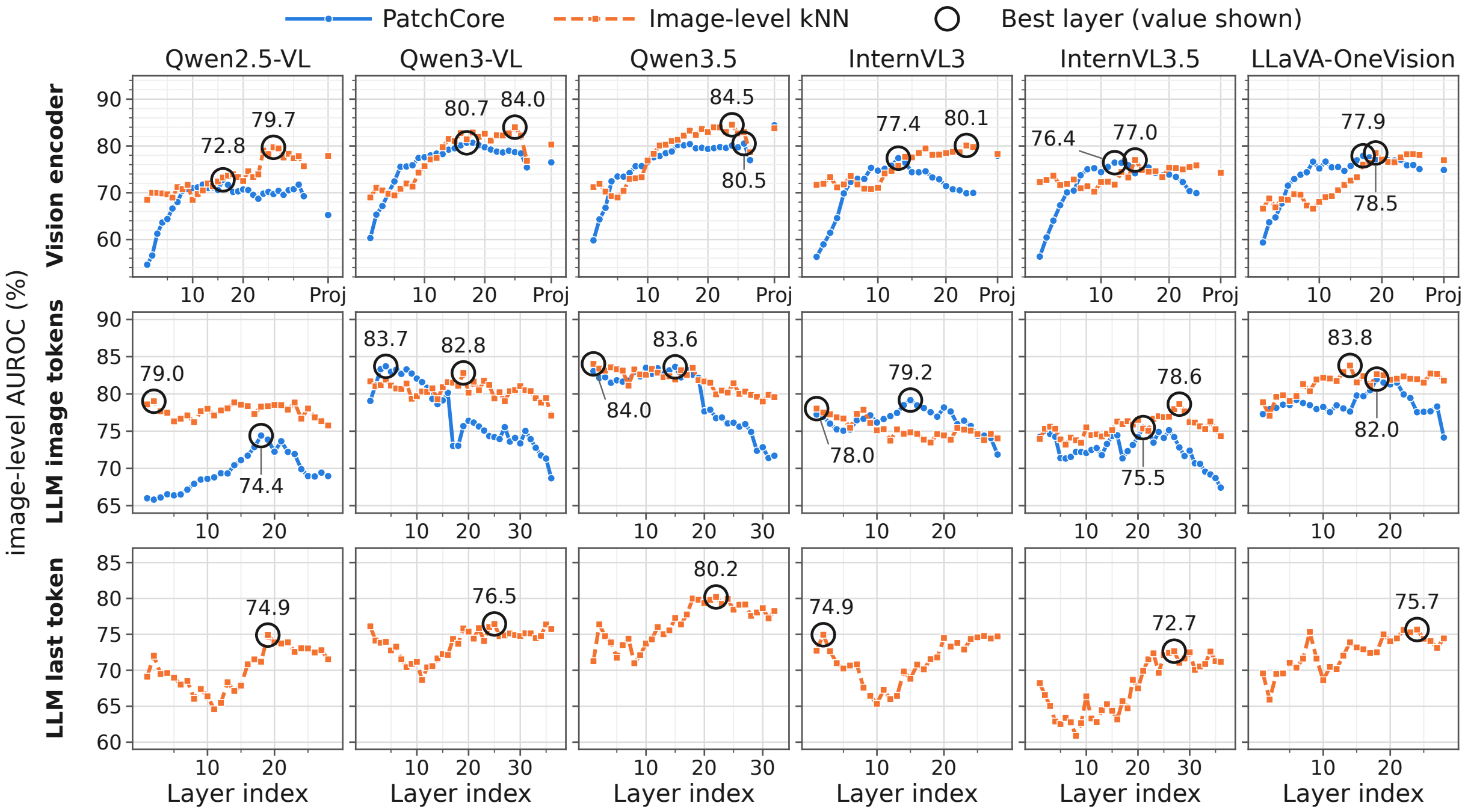}
\caption{Layer-wise curves on MVTec~LOCO~AD (six models, average over five categories, image-level~AUROC,~\%). Structural and logical anomalies are evaluated together.}\label{fig:profiles9}\end{figure}

\textbf{Performance at the best layer.} For image anomaly detection, we compared six models: Qwen2.5-VL, Qwen3-VL, Qwen3.5, InternVL3, InternVL3.5, and LLaVA-OneVision. The PatchCore performance at the best vision-encoder layer was higher for Qwen3-VL and Qwen3.5 than for the other four models on all three datasets (Fig.~\ref{fig:models}). On VisA, Qwen3-VL scored 97.2 and Qwen3.5 scored 98.0, whereas the other four models scored 93.9 to 95.5. On MVTec~LOCO~AD, the two models scored 80.7 and 80.5 against 72.8 to 77.9, and on MVTec~AD, 98.4 and 98.8 against 96.7 to 97.5. At the best layer of the LLM image tokens, Qwen3-VL and Qwen3.5 were also the highest of the six models on all three datasets (Figs.~\ref{fig:profiles7}--\ref{fig:profiles9}).

\textbf{Best--final gap.} The best--final gap of the vision encoder with PatchCore was large for InternVL3 and InternVL3.5 and small for LLaVA-OneVision. Over the three datasets, the best--final gap ranged from 6.5 to 12.3~points for InternVL3 and InternVL3.5, from 2.5 to 5.3~points for Qwen3-VL and Qwen3.5, and from 1.5 to 3.2~points for LLaVA-OneVision. For example, on VisA, the image-level~AUROC of InternVL3.5 (24 vision-encoder layers) was 93.9 at layer 9 and 82.3 at the final layer, whereas that of LLaVA-OneVision (26~layers) was 94.5 at layer 9 and 91.3 at the final layer. The best--final gap of Qwen2.5-VL varied widely across datasets: 3.5~points on MVTec~LOCO~AD, 7.0~points on MVTec~AD, and 13.1~points on VisA.

\begin{table}[!tp]\centering
  \caption{Image-level AUROC (\%) on MVTec~LOCO~AD by anomaly type and method, averaged over the five categories. Each value is the highest among the feature positions and layers. Bold marks the higher of the two methods. LLaVA-OV: LLaVA-OneVision.}\label{tab:scope}\vspace{6pt}\small
  \begin{adjustbox}{max width=\linewidth}\begin{tabular}{lcccc}
\toprule
 & \multicolumn{2}{c}{Structural anomalies} & \multicolumn{2}{c}{Logical anomalies} \\ \cmidrule(lr){2-3}\cmidrule(lr){4-5}Model & PatchCore & Image-level kNN & PatchCore & Image-level kNN \\
\midrule
Qwen2.5-VL & \textbf{85.4} & 78.5 & 70.0 & \textbf{81.4} \\
Qwen3-VL & \textbf{96.6} & 84.6 & 73.7 & \textbf{84.1} \\
Qwen3.5 & \textbf{96.6} & 85.8 & 77.2 & \textbf{84.3} \\
InternVL3 & \textbf{87.2} & 78.9 & 74.7 & \textbf{82.2} \\
InternVL3.5 & \textbf{86.0} & 76.8 & 70.6 & \textbf{81.3} \\
LLaVA-OV & \textbf{91.4} & 82.3 & 74.9 & \textbf{86.1} \\
\bottomrule
\end{tabular}
\end{adjustbox}\end{table}

\textbf{Discussion.} The differences in PatchCore performance between models presumably arise in the vision encoder rather than in the LLM. Qwen3-VL and Qwen3.5 share the number of layers and the dimension of the vision encoder (27~layers, 1152 dimensions), whereas their LLMs have 36 and 32~layers. InternVL3 and InternVL3.5 likewise share a vision encoder of 24~layers and 1024 dimensions, whereas their LLMs have 28 and 36~layers. Within each of these two pairs of models, the performance at the best vision-encoder layer differed by at most 1.0~point on all three datasets, and the best--final gap differed by at most 1.7~points. The high performance of Qwen3-VL and Qwen3.5 at the best layer of the LLM image tokens also suggests that the differences arising in the vision encoder carry over to the LLM layers. In the UVAD setting of video anomaly detection, best-layer performance differed more across models at the LLM image tokens, the LLM last token, or both than at the vision encoder (Sec.~\ref{sec:video_models}).

\subsection{Differences across datasets and anomaly types}\label{sec:image_datasets}
\textbf{Vision encoder versus LLM.} With PatchCore, whether the vision encoder or the LLM image tokens scored higher depended on the dataset. On VisA, the best vision-encoder layer exceeded the best layer of the LLM image tokens for all six models, by 0.9 to 10.8~points (Fig.~\ref{fig:profiles8}). On MVTec~AD, the two differed by at most 0.5~points for five of the six models, and the vision encoder was higher by 3.5~points for Qwen2.5-VL (Fig.~\ref{fig:profiles7}). On MVTec~LOCO~AD, the LLM image tokens were higher for five of the six models, by 1.7 to 4.1~points (Fig.~\ref{fig:profiles9}). For the remaining model, InternVL3.5, the vision encoder was higher. The position of the best vision-encoder layer also depended on the dataset: for all six models, the best layer on MVTec~LOCO~AD (relative depth 0.50 to 0.96) was the same as or deeper than the best layers on MVTec~AD and VisA (Fig.~\ref{fig:models}).

\textbf{Structural and logical anomalies.} On MVTec~LOCO~AD, PatchCore performed better on structural anomalies and image-level~kNN performed better on logical anomalies for all six models (Table~\ref{tab:scope}). MVTec~LOCO~AD distinguishes structural anomalies from logical anomalies~\cite{bergmann2022mvtec_loco_ad}. Structural anomalies are defects in the appearance of a product, such as scratches, dents, and contaminations. Logical anomalies violate underlying constraints, such as a permissible object in an invalid location or a required object that is missing. On structural anomalies, PatchCore exceeded image-level~kNN by 6.9 to 12.1~points, and on logical anomalies, image-level~kNN exceeded PatchCore by 7.1 to 11.3~points. For logical anomalies with image-level~kNN, the difference between the best layers of the vision encoder and the LLM image tokens was small: within 1.1~points for the three Qwen models and the two InternVL models. The best layer of the vision encoder was in the latter half for all six models (the final layer for InternVL3 and LLaVA-OneVision). For LLaVA-OneVision, the LLM image tokens were higher by 4.8~points. For example, for Qwen3-VL, the image-level~AUROC on structural anomalies was 96.6 with PatchCore and 84.6 with image-level~kNN, whereas on logical anomalies it was 73.7 with PatchCore and 84.1 with image-level~kNN.

\space
\begin{figure}[!tp]\centering
  \includegraphics[width=1\linewidth]{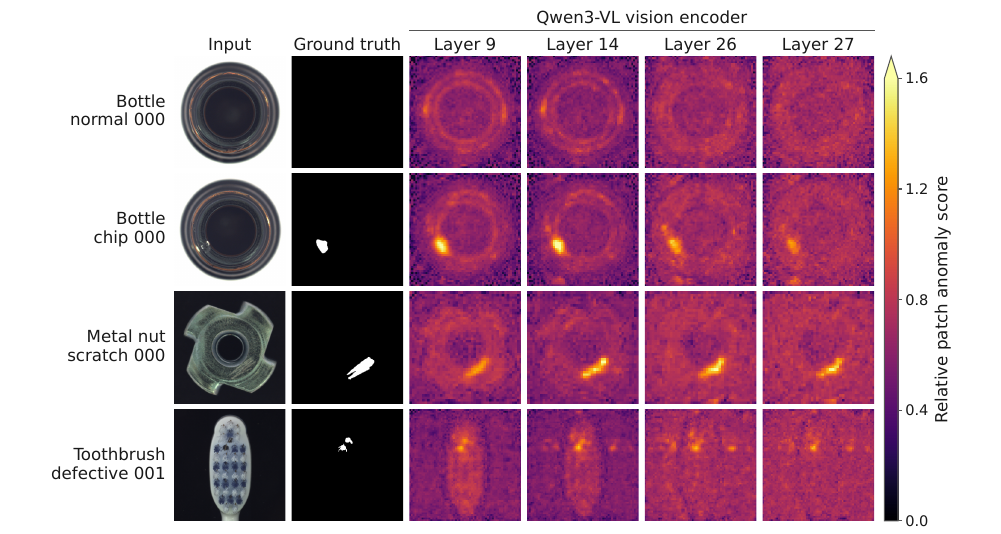}
  \caption{Patch-level anomaly scores of the Qwen3-VL vision encoder (MVTec~AD, PatchCore, standardized features). Rows: a normal bottle, a chipped bottle, a scratched nut, and a defective toothbrush. Columns: input image, ground-truth defect region (white), and layers 9, 14, 26, and~27 (the final layer). Color is the patch anomaly score, scaled for display.}\label{fig:patch}\end{figure}

\textbf{Patch-level anomaly scores.}
The patch-level anomaly scores of PatchCore were higher at the defect than in its surroundings, and this response remained at the final layer of the vision encoder. Figure~\ref{fig:patch} shows the patch-level anomaly scores of the Qwen3-VL vision encoder (27~layers) for four MVTec~AD images at layers 9, 14, 26, and 27. For display, a value of 1 is the median of the maximum anomaly scores of the normal evaluation-set images of the same category, layer, and preprocessing, and values of 1.6 or more share one color; image-level~AUROC is computed from the anomaly scores before this display transformation. For the chipped bottle, the anomaly score at the chip was highest at layers 9 and 14 and decreased at layer 26 and further at layer 27, but it remained higher than in the surroundings at layer 27. For the scratched metal nut, the anomaly score at the scratch stayed high from layer 14 to layer 27. In all four images, the anomaly scores outside the defect were higher at layers 26 and 27 than at layer 9. The image-level~AUROC over all evaluation-set images of each category at layers 9 and 27 was 100.0 and 99.4 for bottle and 100.0 and 99.6 for metal nut, and for toothbrush it was 95.3 and 96.4, higher at layer 27.

\textbf{Discussion.} A likely reason why PatchCore was effective for structural anomalies and image-level~kNN for logical anomalies is the difference in the extent over which an anomaly appears. Structural anomalies, such as scratches, dents, and contaminations, affect the appearance of a part of the product~\cite{bergmann2022mvtec_loco_ad}. The patches at the defect are therefore far from every patch of the normal images. PatchCore takes the maximum of the per-position nearest-neighbor distances as the anomaly score of the image and can therefore detect them. In the MVTec~AD examples (Fig.~\ref{fig:patch}), the anomaly scores were higher at the defect than in its surroundings, which is consistent with this interpretation. Logical anomalies, in contrast, are violations of constraints, such as a permissible object in an invalid location or a required object that is missing~\cite{bergmann2022mvtec_loco_ad}. Because the appearance of each patch also occurs in normal images, such anomalies are presumably hard to capture with patch-level nearest-neighbor distances. They presumably require a feature that represents the whole image as one vector. On MVTec~LOCO~AD, the best vision-encoder layer was the same as or deeper than those on MVTec~AD and VisA, and the LLM image tokens exceeded the vision encoder for five of the six models. These two results suggest that information about the placement and presence of objects is represented in deeper layers than local appearance. On VisA, the vision encoder exceeded the LLM image tokens for all models. A likely reason is that eight of the 12 VisA categories consist of printed circuit boards with complex structures or of images with multiple instances~\cite{zou2022visa}. Detecting defects in such images requires fine local appearance. With PatchCore, the performance of the LLM image tokens decreased with LLM depth for four of the six models (Sec.~\ref{sec:image_layers}). Local differences between patches therefore presumably fade through the LLM layers.
\space
\space
\begin{table}[p]\centering
  \caption{Per-category best layers on MVTec~AD (PatchCore, vision encoder, standardized features, image-level~AUROC,~\%). Each value is the best-layer performance of the category, with the layer index as subscript. Bold marks the highest among the six models. The dashed line separates texture categories (above) from object categories (below). LLaVA-OV: LLaVA-OneVision.}\label{tab:catl_mvtec}\vspace{6pt}\small
  \begin{adjustbox}{max width=\linewidth}\setlength{\tabcolsep}{4pt}%
\begin{tabular}{lccccccc}
\toprule
 & \multicolumn{6}{c}{Vision encoder} &  \\
\cmidrule(l{\tabcolsep}r{\tabcolsep}){2-7}
Category & Qwen2.5-VL & Qwen3-VL & Qwen3.5 & InternVL3 & InternVL3.5 & LLaVA-OV & \begin{tabular}[b]{@{}c@{}}Layers\\within 1pt\end{tabular} \\
\midrule
carpet & 96.1$_{25}$ & 99.4$_{14}$ & 100.0$_{25}$ & \textbf{100.0}$_{14}$ & 99.9$_{13}$ & \textbf{100.0}$_{10}$ & 0.64 \\
grid & 99.9$_{10}$ & 99.7$_{10}$ & 99.9$_{6\phantom{0}}$ & 99.8$_{10}$ & \textbf{100.0}$_{15}$ & \textbf{100.0}$_{13}$ & 0.63 \\
leather & \textbf{100.0}$_{16}$ & \textbf{100.0}$_{6\phantom{0}}$ & \textbf{100.0}$_{6\phantom{0}}$ & \textbf{100.0}$_{7\phantom{0}}$ & \textbf{100.0}$_{7\phantom{0}}$ & \textbf{100.0}$_{8\phantom{0}}$ & 0.81 \\
tile & 99.4$_{28}$ & \textbf{100.0}$_{4\phantom{0}}$ & \textbf{100.0}$_{5\phantom{0}}$ & \textbf{100.0}$_{5\phantom{0}}$ & \textbf{100.0}$_{5\phantom{0}}$ & \textbf{100.0}$_{4\phantom{0}}$ & 0.82 \\
wood & 99.6$_{30}$ & 99.7$_{16}$ & \textbf{100.0}$_{26}$ & 99.2$_{15}$ & 99.6$_{17}$ & 99.9$_{17}$ & 0.59 \\
\hdashline
bottle & \textbf{100.0}$_{13}$ & \textbf{100.0}$_{5\phantom{0}}$ & \textbf{100.0}$_{5\phantom{0}}$ & \textbf{100.0}$_{7\phantom{0}}$ & \textbf{100.0}$_{6\phantom{0}}$ & \textbf{100.0}$_{7\phantom{0}}$ & 0.81 \\
cable & 93.4$_{14}$ & 97.3$_{13}$ & \textbf{98.2}$_{13}$ & 93.6$_{13}$ & 95.3$_{12}$ & 92.9$_{11}$ & 0.11 \\
capsule & 99.4$_{10}$ & 99.4$_{8\phantom{0}}$ & 99.3$_{17}$ & \textbf{99.8}$_{7\phantom{0}}$ & 98.8$_{8\phantom{0}}$ & 98.8$_{7\phantom{0}}$ & 0.23 \\
hazelnut & 99.9$_{19}$ & \textbf{100.0}$_{9\phantom{0}}$ & \textbf{100.0}$_{9\phantom{0}}$ & \textbf{100.0}$_{19}$ & 99.6$_{8\phantom{0}}$ & 99.9$_{6\phantom{0}}$ & 0.57 \\
metal\_nut & \textbf{100.0}$_{8\phantom{0}}$ & \textbf{100.0}$_{6\phantom{0}}$ & \textbf{100.0}$_{5\phantom{0}}$ & \textbf{100.0}$_{6\phantom{0}}$ & \textbf{100.0}$_{6\phantom{0}}$ & \textbf{100.0}$_{8\phantom{0}}$ & 0.73 \\
pill & 98.8$_{24}$ & \textbf{98.9}$_{15}$ & 98.9$_{17}$ & 98.1$_{15}$ & 96.9$_{10}$ & 94.9$_{26}$ & 0.28 \\
screw & 97.9$_{21}$ & 96.8$_{18}$ & \textbf{98.2}$_{16}$ & 94.1$_{13}$ & 93.6$_{17}$ & 96.9$_{13}$ & 0.15 \\
toothbrush & 93.9$_{11}$ & \textbf{100.0}$_{6\phantom{0}}$ & 96.1$_{3\phantom{0}}$ & 97.2$_{9\phantom{0}}$ & 98.1$_{9\phantom{0}}$ & 99.4$_{6\phantom{0}}$ & 0.09 \\
transistor & 95.4$_{17}$ & \textbf{99.8}$_{9\phantom{0}}$ & \textbf{99.8}$_{15}$ & 95.7$_{8\phantom{0}}$ & 96.5$_{7\phantom{0}}$ & 95.5$_{10}$ & 0.13 \\
zipper & \textbf{98.9}$_{12}$ & 97.3$_{4\phantom{0}}$ & 98.3$_{10}$ & 97.7$_{6\phantom{0}}$ & 97.9$_{13}$ & 98.7$_{26}$ & 0.12 \\
\midrule
 Per-category best & 98.2$_{\phantom{00}}$ & 99.2$_{\phantom{00}}$ & \textbf{99.2}$_{\phantom{00}}$ & 98.4$_{\phantom{00}}$ & 98.4$_{\phantom{00}}$ & 98.5$_{\phantom{00}}$ &  \\
Dataset-level best & 96.7$_{16}$ & 98.4$_{14}$ & \textbf{98.8}$_{16}$ & 97.2$_{7\phantom{0}}$ & 97.2$_{8\phantom{0}}$ & 97.5$_{10}$ &  \\
Final layer & 89.7$_{32}$ & 95.3$_{27}$ & \textbf{96.2}$_{27}$ & 88.9$_{24}$ & 90.5$_{24}$ & 96.1$_{26}$ &  \\
\bottomrule
\end{tabular}
\end{adjustbox}\end{table}
\begin{table}[p]\centering
  \caption{Per-category best layers on VisA (PatchCore, vision encoder, standardized features, image-level~AUROC,~\%). Dashed lines separate complex structure, multiple instances, and single instance, from top to bottom.}\label{tab:catl_visa}\vspace{6pt}\small
  \begin{adjustbox}{max width=\linewidth}\setlength{\tabcolsep}{4pt}%
\begin{tabular}{lccccccc}
\toprule
 & \multicolumn{6}{c}{Vision encoder} &  \\
\cmidrule(l{\tabcolsep}r{\tabcolsep}){2-7}
Category & Qwen2.5-VL & Qwen3-VL & Qwen3.5 & InternVL3 & InternVL3.5 & LLaVA-OV & \begin{tabular}[b]{@{}c@{}}Layers\\within 1pt\end{tabular} \\
\midrule
pcb1 & 95.7$_{16}$ & 96.7$_{20}$ & \textbf{97.3}$_{16}$ & 92.3$_{9\phantom{0}}$ & 93.1$_{10}$ & 91.6$_{9\phantom{0}}$ & 0.25 \\
pcb2 & 95.2$_{8\phantom{0}}$ & 97.2$_{4\phantom{0}}$ & \textbf{97.8}$_{17}$ & 92.5$_{7\phantom{0}}$ & 93.2$_{7\phantom{0}}$ & 95.9$_{5\phantom{0}}$ & 0.08 \\
pcb3 & 97.3$_{11}$ & 99.0$_{16}$ & \textbf{99.1}$_{17}$ & 97.5$_{7\phantom{0}}$ & 97.5$_{7\phantom{0}}$ & 94.7$_{9\phantom{0}}$ & 0.19 \\
pcb4 & \textbf{98.9}$_{11}$ & 98.5$_{6\phantom{0}}$ & 98.2$_{4\phantom{0}}$ & 97.0$_{7\phantom{0}}$ & 98.0$_{8\phantom{0}}$ & 97.2$_{7\phantom{0}}$ & 0.22 \\
\hdashline
candle & 97.1$_{12}$ & 98.8$_{16}$ & \textbf{99.3}$_{18}$ & 98.7$_{12}$ & 98.8$_{12}$ & 96.9$_{13}$ & 0.30 \\
capsules & 97.0$_{24}$ & 98.9$_{17}$ & \textbf{99.6}$_{18}$ & 98.1$_{14}$ & 95.9$_{16}$ & 97.4$_{16}$ & 0.25 \\
macaroni1 & 92.9$_{10}$ & 95.4$_{6\phantom{0}}$ & \textbf{95.7}$_{18}$ & 90.3$_{10}$ & 91.8$_{9\phantom{0}}$ & 91.8$_{4\phantom{0}}$ & 0.15 \\
macaroni2 & 91.6$_{11}$ & 92.5$_{8\phantom{0}}$ & \textbf{93.6}$_{10}$ & 91.1$_{10}$ & 85.2$_{11}$ & 89.2$_{9\phantom{0}}$ & 0.14 \\
\hdashline
cashew & 98.0$_{11}$ & \textbf{99.8}$_{10}$ & 99.4$_{10}$ & 99.0$_{12}$ & 97.9$_{2\phantom{0}}$ & 97.0$_{10}$ & 0.25 \\
chewinggum & 98.9$_{13}$ & 99.8$_{18}$ & \textbf{99.8}$_{11}$ & 98.7$_{10}$ & 98.8$_{11}$ & 98.8$_{6\phantom{0}}$ & 0.56 \\
fryum & 96.1$_{9\phantom{0}}$ & \textbf{99.7}$_{14}$ & \textbf{99.7}$_{18}$ & 98.8$_{10}$ & 98.4$_{11}$ & 97.9$_{7\phantom{0}}$ & 0.32 \\
pipe\_fryum & 99.5$_{25}$ & \textbf{100.0}$_{14}$ & \textbf{100.0}$_{14}$ & 99.7$_{8\phantom{0}}$ & 99.4$_{9\phantom{0}}$ & 99.8$_{13}$ & 0.61 \\
\midrule
 Per-category best & 96.5$_{\phantom{00}}$ & 98.0$_{\phantom{00}}$ & \textbf{98.3}$_{\phantom{00}}$ & 96.1$_{\phantom{00}}$ & 95.7$_{\phantom{00}}$ & 95.7$_{\phantom{00}}$ &  \\
Dataset-level best & 95.5$_{11}$ & 97.2$_{16}$ & \textbf{98.0}$_{18}$ & 94.8$_{10}$ & 93.9$_{9\phantom{0}}$ & 94.5$_{9\phantom{0}}$ &  \\
Final layer & 82.3$_{32}$ & 92.6$_{27}$ & \textbf{93.0}$_{27}$ & 82.4$_{24}$ & 82.3$_{24}$ & 91.3$_{26}$ &  \\
\bottomrule
\end{tabular}
\end{adjustbox}\end{table}

\subsection{Differences across categories}\label{sec:image_categories}
\textbf{Position of the best layer.} The best vision-encoder layer of PatchCore differed widely across categories, yet on MVTec~AD and VisA a single layer for all categories cost little performance. Tables~\ref{tab:catl_mvtec}--\ref{tab:catl_loco} list, for each dataset, the best layer of each category with its image-level~AUROC, together with category averages. When several layers tie, the subscript is the shallowest of them. In all 18 pairs, the best layer differed across categories, and the relative depth of the per-category best layer ranged from 0.11 to 1.00 on MVTec~AD, from 0.08 to 0.78 on VisA, and from 0.19 to 1.00 on MVTec~LOCO~AD. We call the best layer when one layer is used for all categories the dataset-level best layer. The bottom three rows of the tables give the category averages with the per-category best layers, the dataset-level best layer, and the final layer; the subscript of the final layer is the number of layers. With the dataset-level best layer, the category-averaged image-level~AUROC was 0.5 to 1.5~points lower on MVTec~AD and 0.3 to 1.7~points lower on VisA than with the per-category best layers. This drop is smaller than the drop with the final layer (2.4 to 9.5~points on MVTec~AD and 4.4 to 14.2~points on VisA).

\begin{table}[!tp]\centering
  \caption{Per-category best layers on MVTec~LOCO~AD (PatchCore, vision encoder, standardized features, image-level~AUROC,~\%). Each category contains structural and logical anomalies.}\label{tab:catl_loco}\vspace{6pt}\small
  \begin{adjustbox}{max width=\linewidth}\setlength{\tabcolsep}{4pt}%
\begin{tabular}{lccccccc}
\toprule
 & \multicolumn{6}{c}{Vision encoder} &  \\
\cmidrule(l{\tabcolsep}r{\tabcolsep}){2-7}
Category & Qwen2.5-VL & Qwen3-VL & Qwen3.5 & InternVL3 & InternVL3.5 & LLaVA-OV & \begin{tabular}[b]{@{}c@{}}Layers\\within 1pt\end{tabular} \\
\midrule
breakfast\_box & 81.0$_{32}$ & \textbf{88.4}$_{17}$ & 87.4$_{26}$ & 82.1$_{17}$ & 80.2$_{21}$ & 80.4$_{9\phantom{0}}$ & 0.12 \\
juice\_bottle & 87.7$_{31}$ & 91.2$_{25}$ & \textbf{93.2}$_{26}$ & 91.6$_{8\phantom{0}}$ & 91.4$_{19}$ & 87.9$_{7\phantom{0}}$ & 0.16 \\
pushpins & 67.7$_{31}$ & 74.4$_{18}$ & 75.0$_{16}$ & 76.2$_{17}$ & 71.1$_{8\phantom{0}}$ & \textbf{85.4}$_{25}$ & 0.12 \\
screw\_bag & 70.8$_{11}$ & \textbf{74.1}$_{9\phantom{0}}$ & 71.9$_{5\phantom{0}}$ & 68.7$_{24}$ & 68.2$_{16}$ & 69.0$_{22}$ & 0.09 \\
splicing\_connectors & 79.8$_{16}$ & \textbf{86.3}$_{17}$ & 86.1$_{16}$ & 81.2$_{13}$ & 83.4$_{13}$ & 85.2$_{17}$ & 0.08 \\
\midrule
 Per-category best & 77.4$_{\phantom{00}}$ & \textbf{82.9}$_{\phantom{00}}$ & 82.7$_{\phantom{00}}$ & 80.0$_{\phantom{00}}$ & 78.9$_{\phantom{00}}$ & 81.6$_{\phantom{00}}$ &  \\
Dataset-level best & 72.8$_{16}$ & \textbf{80.7}$_{17}$ & 80.5$_{26}$ & 77.4$_{13}$ & 76.4$_{12}$ & 77.9$_{17}$ &  \\
Final layer & 69.3$_{32}$ & 75.4$_{27}$ & \textbf{77.0}$_{27}$ & 69.9$_{24}$ & 69.9$_{24}$ & 75.1$_{26}$ &  \\
\bottomrule
\end{tabular}
\end{adjustbox}\end{table}

\textbf{Differences across datasets.} On MVTec~LOCO~AD, the category dependence of the best layer mattered more: the dataset-level best layer lowered performance by 2.2 to 4.6~points across the six models (Table~\ref{tab:catl_loco}). For example, for Qwen2.5-VL (32 vision-encoder layers) on pushpins, the image-level~AUROC was 67.7 at layer 31, the best layer of this category, and 56.6 at layer 16, the dataset-level best layer. On MVTec~LOCO~AD, the best layer of a category was also inconsistent across models; for screw\_bag, its relative depth ranged from 0.19 (layer 5) for Qwen3.5 to 1.00 (layer 24) for InternVL3. In contrast, on MVTec~AD the best layer of a category was close across models; for cable, its relative depth ranged from 0.42 to 0.54 over the six models. For each category, we computed the spread (maximum minus minimum) of the relative depth of its best layer over the six models. The median spread was 0.36 on MVTec~AD, 0.40 on VisA, and 0.65 on MVTec~LOCO~AD.

\textbf{Textures and objects.} On MVTec~AD, texture categories performed close to their best layer over many layers, whereas object categories had only a few high-performing layers. The original paper divides the 15~categories of MVTec~AD into five categories of regular or random textures (carpet, grid, leather, tile, and wood) and ten object categories~\cite{bergmann2019mvtec_ad}. For each category, we computed the share of layers within 1~point of its best layer and averaged the share over the six models (rightmost column of Table~\ref{tab:catl_mvtec}). This share ranged from 0.59 to 0.82 for textures and from 0.09 to 0.81 for objects, with medians of 0.64 for textures and 0.19 for objects. On VisA, objects are roughly aligned in the four single-instance categories (cashew, chewinggum, fryum, and pipe\_fryum)~\cite{zou2022visa}. These categories had a median share of 0.44, higher than those of the four complex-structure categories (pcb1 to pcb4) and the four multiple-instance categories (0.20 each; Table~\ref{tab:catl_visa}).

\textbf{Discussion.} The best layer presumably depends on the category because the feature hierarchy needed to separate defective patches from normal ones changes with the variation of normal images and with the kind of anomaly. In texture categories, normal images consist of the same kind of pattern. In categories with aligned objects, normal images share a similar layout. We therefore expect normal patches to find close neighbors in many layers, from shallow to deep, so that the nearest-neighbor distance of PatchCore remains large for defective patches. Logical anomalies in MVTec~LOCO~AD are violations of constraints, such as a permissible object in an invalid location or a required object missing~\cite{bergmann2022mvtec_loco_ad}. Detecting them likely requires the relations among several objects in an image. On logical anomalies, the image-level~kNN outperformed PatchCore (Sec.~\ref{sec:image_datasets}), which suggests that context from the whole image contributes to this detection. The required range of context depends on the objects and constraints of each category. This is likely why the per-category best layers on MVTec~LOCO~AD were inconsistent even across models and why one layer for all categories lost more performance. Therefore, using one layer for all categories nearly preserves performance on MVTec~AD and VisA and lowers it on MVTec~LOCO~AD, which contains logical anomalies.
\space
\let\keptFloatBarrier\FloatBarrier\let\FloatBarrier\relax
\section{Multi-layer fusion}\label{sec:fusion}
\let\FloatBarrier\keptFloatBarrier\suppressfloats[t]
This section evaluates multi-layer fusion methods used in prior work under the same conditions as single layers and compares them with the best layer and the worst layer (Section~\ref{sec:best_layer}). The methods are the sum of layer-wise anomaly scores~\cite{chen2023aprilgan,zhou2024anomalyclip,hou2026visualad} and the concatenation of features from multiple layers~\cite{yao2024denseconnector,lin2025multi_layer_visual_feature_fusion,chen2025look_shallower}; none of them is a proposal of this paper. The layer sets to be fused follow the layer choices of prior work. We describe the fusion methods (Section~\ref{sec:fusion_methods}), the results for image anomaly detection (Section~\ref{sec:fusion_image}), and the results for video anomaly detection (Section~\ref{sec:fusion_video}) in this order.

\subsection{Fusion methods}\label{sec:fusion_methods}
\begin{figure}[!tp]\centering
  \includegraphics[width=1\linewidth]{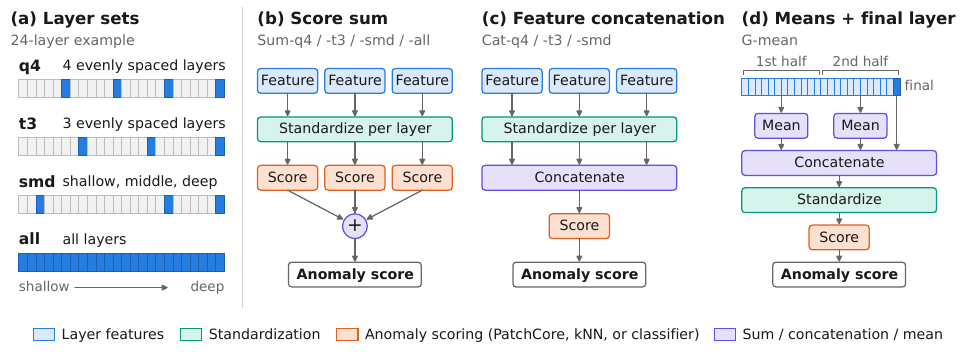}
  \caption{Multi-layer fusion methods. (a)~Layer sets q4, t3, smd, and all (24-layer example). (b)~Score sum (Sum): the anomaly scores of the layers are added. (c)~Feature concatenation (Cat): the features of the layers are concatenated, and one anomaly score is computed. (d)~G-mean: the mean of the first half of the layers, the mean of the second half, and the final-layer feature are concatenated.}\label{fig:fusion_methods}\end{figure}

\textbf{Layer sets.} The layers to be fused are four sets that are determined by layer depth alone (Fig.~\ref{fig:fusion_methods}(a)). Let $N$ be the number of layers, with the first layer numbered 1. The set q4 consists of the four layers that divide the depth into quarters (layers $\lceil jN/4\rceil$, $j=1,\dots,4$). The set t3 consists of the three layers that divide the depth into thirds (layers $\lceil jN/3\rceil$, $j=1,2,3$). The set smd consists of the three layers at one eighth of the depth, at three quarters of the depth, and at the final layer (layers $\lceil N/8\rceil$, $\lceil 3N/4\rceil$, and $N$). The set all consists of every layer. For a 24-layer model, q4 is layers 6, 12, 18, and 24, t3 is layers 8, 16, and 24, and smd is layers 3, 18, and 24. These sets follow the layer choices of prior work. The set q4 coincides with the choice of APRIL-GAN, which divides a 24-layer vision encoder into four stages of six layers and uses the output of each stage~\cite{chen2023aprilgan}, and with that of VisualAD, which uses layers 6, 12, 18, and 24~\cite{hou2026visualad}. The set t3 follows the layer set that Dense Connector uses in a 24-layer vision encoder (layers 8, 16, and 24 in the notation of that paper)~\cite{yao2024denseconnector}. Lin et al.\ and Chen et al.\ select layers 3, 18, and 23, one each from the shallow, middle, and deep layers of a 24-layer vision encoder~\cite{lin2025multi_layer_visual_feature_fusion,chen2025look_shallower}. The set smd replaces layer 23 with the final layer. Fusion that uses all layers is evaluated by Dense Connector and by Lin et al.~\cite{yao2024denseconnector,lin2025multi_layer_visual_feature_fusion}. These studies address the layers of the vision encoder, and this paper applies the sets defined by the same depth ratios to models with other numbers of layers and to the LLM layers. The layer sets are defined separately for each feature position, and layers from different feature positions are not combined.

\textbf{Score sum and feature concatenation.} The fusion methods fall into two families, the sum of anomaly scores and the concatenation of features. The score sum (Sum) computes an anomaly score from the standardized features of each layer and adds the scores without weights (Fig.~\ref{fig:fusion_methods}(b)). APRIL-GAN, AnomalyCLIP, and VisualAD add the anomaly maps obtained from each of several layers of the vision encoder in this way~\cite{chen2023aprilgan,zhou2024anomalyclip,hou2026visualad}. The feature concatenation (Cat) concatenates the standardized features of the layers and computes one anomaly score from the concatenated feature (Fig.~\ref{fig:fusion_methods}(c)). Dense Connector, Lin et al., and Chen et al.\ use this concatenation to feed the features of several vision-encoder layers into the LLM~\cite{yao2024denseconnector,lin2025multi_layer_visual_feature_fusion,chen2025look_shallower}. For PatchCore, the features of the layers are concatenated for each patch. The original PatchCore also aggregates the features of two adjacent hierarchy levels for each patch~\cite{roth2022patchcore}. The sum obtains the anomaly score of each layer independently, whereas the concatenation handles the features of all layers with a single distance or classifier. G-mean is a variant of concatenation that concatenates the mean of the first half of the layers, the mean of the second half, and the final-layer feature, and then standardizes the result (Fig.~\ref{fig:fusion_methods}(d)). This method follows the Dense Channel Integration of Dense Connector~\cite{yao2024denseconnector}. Dense Channel Integration divides all layers of a 24-layer vision encoder into two groups, layers 1--12 and 13--24, averages each group, and concatenates the two averages with the final-layer feature. Each method is denoted by its family and its layer set. For example, Sum-q4 denotes the sum of the anomaly scores of the four layers in q4, and Cat-t3 denotes the concatenation of the features of the three layers in t3. Four methods correspond directly to methods of prior work: Sum-q4 (the sum in APRIL-GAN and VisualAD), Cat-t3 (the Sparse Channel Integration of Dense Connector), Cat-smd (the three-layer concatenation of Lin et al.\ and Chen et al.), and G-mean. The remaining Sum-t3, Sum-smd, Sum-all, and Cat-q4 are added to the comparison as combinations of the same two families and layer sets. Of these, Cat-q4 is close to the configuration of prior work~\cite{hashimoto2026miru} in that it concatenates the features of the four layers that divide the depth of the vision encoder into quarters. In prior work, the anomaly maps are obtained from the similarity between vision-encoder features and text embeddings, learned tokens, or features of reference images. The concatenated features are fed into the LLM through the projector. In this paper, the features extracted from a frozen MLLM are standardized, and the anomaly score is computed with PatchCore, kNN, or a classifier. Standardization uses the mean and standard deviation of each component estimated on the training data (Section~\ref{sec:method}). All results in this section, including those of single layers, use standardized features.

\textbf{Evaluation conditions.} For image anomaly detection, we evaluated seven fusion methods (Sum-q4, Sum-t3, Sum-smd, Sum-all, Cat-q4, Cat-t3, and Cat-smd) with PatchCore and the four sum methods with image-level~kNN, on six models and three datasets. For video anomaly detection, we evaluated four methods, Sum-q4, Cat-t3, Cat-smd, and G-mean, on UCF-Crime, XD-Violence, TAD, UBnormal, and UCSD~Ped2. The anomaly score is computed with a classifier in the WVAD setting and with kNN in the UVAD setting. The tables in the main text show the performance of each fusion method minus that of the worst layer, averaged over models and feature positions. The average covers the vision encoder and the LLM image tokens for PatchCore, these two and the LLM last token for image-level~kNN, and all three feature positions for video anomaly detection; it covers three models on UCF-Crime and XD-Violence and four models on TAD, UBnormal, and UCSD~Ped2. The references for comparison are the single-layer performance of the best layer and of the worst layer at each feature position (Section~\ref{sec:best_layer}). Both are taken from the layer-wise curves of the same standardized features as the fusion. Performance differences were computed from unrounded values.

\subsection{Image anomaly detection}\label{sec:fusion_image}
\textbf{Comparison with the best and worst layers.} In image anomaly detection, the performance of the sum of the anomaly scores of all layers (Sum-all) with PatchCore was 97.1 on MVTec~AD, 93.2 on VisA, and 79.0 on MVTec~LOCO~AD (average over the six models and the feature positions), on par with the best layer (97.3, 93.5, and 78.7). With image-level~kNN, it was 91.3, 87.6, and 81.6 and exceeded the best layer (91.2, 85.1, and 79.2) on all three datasets. Table~\ref{tab:fuse_iad_summary} shows the performance of each fusion method and of the best layer, each as a difference from the worst layer. With PatchCore, Sum-all exceeded the worst layer by 15.2 to 19.5~points, and its difference from the best layer was $-$0.4 to $+$0.3~points. With image-level~kNN, Sum-all exceeded the worst layer by 11.2 to 15.5~points and exceeded the best layer by 0.1 to 2.5~points on all three datasets. The difference between the fusion methods other than Sum-all and the best layer was $-$3.5 to $-$0.6~points with PatchCore and $-$0.5 to $+$1.1~points with image-level~kNN. Every fusion method we evaluated exceeded the worst layer, by 12.3 to 19.5~points with PatchCore and by 9.0 to 15.5~points with image-level~kNN.

\begin{table}[!tp]\centering
  \caption{Multi-layer fusion minus the worst layer in image anomaly detection (image-level~AUROC, points), averaged over six models and feature positions. The bottom row is the best layer minus the worst layer. Bold marks the highest fusion method in each column.}\label{tab:fuse_iad_summary}\vspace{6pt}\small
  \begin{adjustbox}{max width=\linewidth}\setlength{\tabcolsep}{4pt}%
\begin{tabular}{@{}lcccccc@{}}
\toprule
 & \multicolumn{3}{c}{PatchCore} & \multicolumn{3}{c@{}}{Image-level kNN} \\
\cmidrule(l{\tabcolsep}r{\tabcolsep}){2-4}\cmidrule(l{\tabcolsep}){5-7}
Fusion method & MVTec AD & VisA & \shortstack{MVTec\\LOCO AD} & MVTec AD & VisA & \shortstack{MVTec\\LOCO AD} \\
\midrule
Sum-q4 & $+$16.3 & $+$18.4 & $+$14.1 & $+$15.2 & $+$13.0 & $+$9.9 \\
Sum-t3 & $+$16.0 & $+$17.8 & $+$13.6 & $+$15.0 & $+$12.6 & $+$9.0 \\
Sum-smd & $+$15.7 & $+$17.4 & $+$13.5 & $+$15.0 & $+$12.6 & $+$9.7 \\
Sum-all & \textbf{$+$16.8} & \textbf{$+$19.5} & \textbf{$+$15.2} & \textbf{$+$15.5} & \textbf{$+$14.6} & \textbf{$+$11.2} \\
\addlinespace[2pt]
Cat-q4 & $+$15.6 & $+$17.1 & $+$12.5 & -- & -- & -- \\
Cat-t3 & $+$15.3 & $+$16.4 & $+$12.3 & -- & -- & -- \\
Cat-smd & $+$15.1 & $+$16.5 & $+$12.3 & -- & -- & -- \\
\midrule
 Best layer (single layer) & $+$16.9 & $+$19.9 & $+$14.8 & $+$15.4 & $+$12.1 & $+$8.8 \\
\bottomrule
\end{tabular}
\end{adjustbox}\end{table}

\textbf{Differences across fusion methods.} With the same layer set, the score sum outperformed the feature concatenation, and Sum-all was the highest fusion method in all six columns (Table~\ref{tab:fuse_iad_summary}). With PatchCore, Sum-q4, Sum-t3, and Sum-smd exceeded Cat-q4, Cat-t3, and Cat-smd with the same layer set by 0.7 to 1.6~points on all three datasets, and the sum also exceeded the concatenation at each feature position.

\textbf{Discussion.} In image anomaly detection, Sum-all came within 0.4~points of the best layer with PatchCore and, on average over the feature positions, exceeded the best layer with image-level~kNN. A likely reason is that the anomaly scores of the layers carry information that differs from layer to layer and complement one another when summed. Sum-all adds the anomaly scores of all layers, including the worst layer, and with image-level~kNN it reached a level of performance that selecting a single layer cannot reach. On MVTec~AD and VisA, the best layer of the vision encoder is a middle layer for PatchCore and a deep layer for image-level~kNN (Section~\ref{sec:image_layers}). That is, local appearance and the content of the whole image are represented at different depths. This result is consistent with the interpretation above. The sum searches for the nearest normal patch separately in each layer, whereas the concatenation merges the distances of all layers into one and matches a patch against the same normal patch in every layer. This difference is a likely reason why the sum outperformed the concatenation.

\subsection{Video anomaly detection}\label{sec:fusion_video}
\textbf{Comparison with the best and worst layers.} In video anomaly detection, the performance of multi-layer fusion did not reach that of the best layer in any of the nine combinations of dataset and supervision setting. On UCF-Crime, the highest performance among the four fusion methods was 85.5 in the WVAD setting (best layer: 85.7) and 70.5 in the UVAD setting (best layer: 73.2), averaged over the models and the three feature positions. Table~\ref{tab:fuse_video_summary} shows the performance of each fusion method and of the best layer, each as a difference from the worst layer. The four fusion methods fell below the best layer by 0.2 to 6.6~points and exceeded the worst layer by 1.2 to 18.4~points. On XD-Violence, the four methods fell below the best layer by 3.2 to 6.6~points. In the WVAD setting on UCF-Crime and TAD, the four methods fell below the best layer by 0.2 to 0.6~points. Per feature position, fusion exceeded the best layer in two cases: Cat-smd at the vision encoder in the WVAD setting on UCF-Crime, and Cat-smd and G-mean at the LLM last token in the UVAD setting on TAD. The margin was at most 0.2~points.

\begin{table}[!tp]\centering
  \caption{Multi-layer fusion minus the worst layer in video anomaly detection (frame-level~AUROC, points; frame-level~AP for XD-Violence), averaged over models and feature positions. The bottom row is the best layer minus the worst layer. Bold marks the highest fusion method in each column.}\label{tab:fuse_video_summary}\vspace{6pt}\small
  \begin{adjustbox}{max width=\linewidth}\setlength{\tabcolsep}{4pt}%
\begin{tabular}{@{}lccccccccc@{}}
\toprule
 & \multicolumn{2}{c}{UCF-Crime} & \multicolumn{2}{c}{XD-Violence} & \multicolumn{2}{c}{TAD} & \multicolumn{2}{c}{UBnormal} & \multicolumn{1}{c@{}}{UCSD Ped2} \\
\cmidrule(l{\tabcolsep}r{\tabcolsep}){2-3}\cmidrule(l{\tabcolsep}r{\tabcolsep}){4-5}\cmidrule(l{\tabcolsep}r{\tabcolsep}){6-7}\cmidrule(l{\tabcolsep}r{\tabcolsep}){8-9}\cmidrule(l{\tabcolsep}){10-10}
Fusion method & WVAD & UVAD & WVAD & UVAD & WVAD & UVAD & WVAD & UVAD & UVAD \\
\midrule
Sum-q4 & \textbf{$+$5.6} & $+$11.7 & $+$16.1 & $+$8.7 & $+$1.4 & $+$6.6 & $+$11.3 & $+$5.4 & \textbf{$+$12.3} \\
\addlinespace[2pt]
Cat-t3 & $+$5.3 & \textbf{$+$11.8} & $+$16.7 & $+$9.7 & $+$1.2 & \textbf{$+$6.7} & $+$12.1 & $+$5.6 & $+$11.8 \\
Cat-smd & $+$5.5 & $+$9.4 & $+$17.1 & $+$9.2 & $+$1.3 & $+$5.9 & \textbf{$+$12.5} & $+$5.6 & $+$11.6 \\
G-mean & $+$5.4 & $+$11.1 & \textbf{$+$18.4} & \textbf{$+$10.7} & \textbf{$+$1.4} & $+$6.0 & $+$12.2 & \textbf{$+$5.7} & $+$11.8 \\
\midrule
 Best layer (single layer) & $+$5.8 & $+$14.4 & $+$21.7 & $+$15.3 & $+$1.8 & $+$8.0 & $+$13.4 & $+$7.1 & $+$15.5 \\
\bottomrule
\end{tabular}
\end{adjustbox}\end{table}

\textbf{Differences across fusion methods.} No consistent ordering held among the four fusion methods, and the highest method differed across datasets and supervision settings (Table~\ref{tab:fuse_video_summary}). The score sum showed no tendency to outperform the feature concatenation.

\textbf{Discussion.} For the vision encoder, fusion did not reach the best layer except in the WVAD setting on UCF-Crime. A likely reason is that the shallower layers added by a layer set lower the performance of fusion. In the vision encoder, performance increases with depth on UCF-Crime and XD-Violence and in the WVAD setting on UBnormal, and the performance of the LLM last token rises in the late layers on UCF-Crime and XD-Violence (Section~\ref{app:video}). A layer set that divides the depth evenly contains these low-performing shallow layers. In the WVAD setting on XD-Violence, where the best--worst gap of the vision encoder is 39.6~points, fusion fell below the best layer of the vision encoder by 4.3 to 6.9~points (frame-level~AP). In the WVAD setting on TAD, where the best--worst gap of the vision encoder is 2.1~points, fusion fell below its best layer by 0.3 to 0.5~points (frame-level~AUROC). These results are consistent with this interpretation.
\FloatBarrier

\space
\section{Discussion and Conclusion}\label{sec:discussion}
In this paper, we analyzed which layers of an MLLM provide useful features for anomaly detection, through layer-wise comparisons across datasets, supervision settings, classifiers, and models. We found that intermediate layers of the vision encoder are effective for appearance anomalies, whereas LLM layers are effective for video anomalies. In video anomaly detection, an LLM layer rather than a vision-encoder layer was the best in most conditions, and most of these layers lay in the latter half of the LLM. On UCF-Crime and TAD, the difference between the best layer and the worst layer at the LLM image tokens was large in the UVAD setting and small in the WVAD setting. On XD-Violence and UBnormal, the difference between the best layer and the worst layer was large even in the WVAD setting. Among Qwen2.5-VL, Qwen3.5, and InternVL3, the models compared for video anomaly detection, InternVL3 performed best on all five datasets evaluated in the UVAD setting, whereas the best model differed between datasets in the WVAD setting. In the UVAD setting, best-layer performance differed more across these models at the LLM image tokens, the LLM last token, or both than at the vision encoder. The performance difference between the LLM features and the vision-encoder features was large on XD-Violence and UBnormal and small on UCF-Crime and TAD, in both the WVAD and UVAD settings. In image anomaly detection with PatchCore, the best layer of the vision encoder preceded its final layer in every model--dataset pair. For appearance anomalies, Qwen3-VL and Qwen3.5 already outperformed the other four of the six compared models at the best vision-encoder layer. With PatchCore on VisA, the vision encoder outperformed the LLM image tokens for all models. On MVTec~LOCO~AD, PatchCore performed better for structural anomalies and image-level~kNN performed better for logical anomalies for all six models, and features that represent the whole image were effective for the logical anomalies.
\space
\section*{LLM Usage Statement}
The author used an LLM-based assistant, Claude (Anthropic), through its coding agent, in the following parts of this work.
\textbf{Code.} It generated and debugged the code for the experiments, the evaluation, and the figures; the author reviewed and edited it.
\textbf{Experiments.} It assisted the author in running and tabulating the experiments the author designed and in analyzing the results.
\textbf{Research ideas.} It assisted in refining the author's ideas and hypotheses; the method, the claims, and the conclusions are the author's.
\textbf{Related work.} It assisted in searching the literature and in checking the author's descriptions against the cited papers.
\textbf{Writing.} The text, tables, and captions of this paper were drafted, edited, shortened, and proofread by the LLM under the author's direction. The author reviewed them and directed revisions.
\textbf{Figures.} It generated the plots and the qualitative examples with code and assisted with the diagrams; the author reviewed and edited them.
\textbf{Data.} No LLM was used to create, synthesize, or annotate data.
The MLLMs evaluated in the paper are the subject of the study.
\space

\FloatBarrier
\bibliographystyle{plain}
\bibliography{refs}

\begin{thebibliography}{10}

\bibitem{acsintoae2022ubnormal}
Andra Acsintoae, Andrei Florescu, Mariana-Iuliana Georgescu, Tudor Mare, Paul
  Sumedrea, Radu~Tudor Ionescu, Fahad~Shahbaz Khan, and Mubarak Shah.
\newblock {UBnormal}: New benchmark for supervised open-set video anomaly
  detection.
\newblock In {\em Proceedings of the IEEE/CVF Conference on Computer Vision and
  Pattern Recognition}, 2022.

\bibitem{ahn2026anyanomaly}
Sunghyun Ahn, Youngwan Jo, Kijung Lee, Sein Kwon, Inpyo Hong, and Sanghyun
  Park.
\newblock {AnyAnomaly}: Zero-shot customizable video anomaly detection with
  {LVLM}.
\newblock In {\em Proceedings of the IEEE/CVF Winter Conference on Applications
  of Computer Vision}, pages 3026--3035, 2026.

\bibitem{bai2025qwen3vl}
Shuai Bai, Yuxuan Cai, Ruizhe Chen, Keqin Chen, Xionghui Chen, Zesen Cheng,
  Lianghao Deng, Wei Ding, Chang Gao, Chunjiang Ge, Wenbin Ge, Zhifang Guo,
  Qidong Huang, Jie Huang, Fei Huang, Binyuan Hui, Shutong Jiang, Zhaohai Li,
  Mingsheng Li, Mei Li, Kaixin Li, Zicheng Lin, Junyang Lin, Xuejing Liu,
  Jiawei Liu, Chenglong Liu, Yang Liu, Dayiheng Liu, Shixuan Liu, Dunjie Lu,
  Ruilin Luo, Chenxu Lv, Rui Men, Lingchen Meng, Xuancheng Ren, Xingzhang Ren,
  Sibo Song, Yuchong Sun, Jun Tang, Jianhong Tu, Jianqiang Wan, Peng Wang,
  Pengfei Wang, Qiuyue Wang, Yuxuan Wang, Tianbao Xie, Yiheng Xu, Haiyang Xu,
  Jin Xu, Zhibo Yang, Mingkun Yang, Jianxin Yang, An~Yang, Bowen Yu, Fei Zhang,
  Hang Zhang, Xi~Zhang, Bo~Zheng, Humen Zhong, Jingren Zhou, Fan Zhou, Jing
  Zhou, Yuanzhi Zhu, and Ke~Zhu.
\newblock {Qwen3-VL} technical report.
\newblock {\em arXiv preprint arXiv:2511.21631}, 2025.

\bibitem{qwen2025qwen25vl}
Shuai Bai, Keqin Chen, Xuejing Liu, Jialin Wang, Wenbin Ge, Sibo Song, Kai
  Dang, Peng Wang, Shijie Wang, Jun Tang, Humen Zhong, Yuanzhi Zhu, Mingkun
  Yang, Zhaohai Li, Jianqiang Wan, Pengfei Wang, Wei Ding, Zheren Fu, Yiheng
  Xu, Jiabo Ye, Xi~Zhang, Tianbao Xie, Zesen Cheng, Hang Zhang, Zhibo Yang,
  Haiyang Xu, and Junyang Lin.
\newblock {Qwen2.5-VL} technical report.
\newblock {\em arXiv preprint arXiv:2502.13923}, 2025.

\bibitem{bergmann2022mvtec_loco_ad}
Paul Bergmann, Kilian Batzner, Michael Fauser, David Sattlegger, and Carsten
  Steger.
\newblock Beyond dents and scratches: Logical constraints in unsupervised
  anomaly detection and localization.
\newblock {\em International Journal of Computer Vision}, 130:947--969, 2022.

\bibitem{bergmann2019mvtec_ad}
Paul Bergmann, Michael Fauser, David Sattlegger, and Carsten Steger.
\newblock {MVTec AD} -- a comprehensive real-world dataset for unsupervised
  anomaly detection.
\newblock In {\em Proceedings of the IEEE/CVF Conference on Computer Vision and
  Pattern Recognition}, pages 9592--9600, 2019.

\bibitem{bolya2025perceptionencoder}
Daniel Bolya, Po-Yao Huang, Peize Sun, Jang~Hyun Cho, Andrea Madotto, Chen Wei,
  Tengyu Ma, Jiale Zhi, Jathushan Rajasegaran, Hanoona Rasheed, Junke Wang,
  Marco Monteiro, Hu~Xu, Shiyu Dong, Nikhila Ravi, Daniel Li, Piotr Doll{\'a}r,
  and Christoph Feichtenhofer.
\newblock {Perception Encoder}: The best visual embeddings are not at the
  output of the network.
\newblock In {\em Advances in Neural Information Processing Systems},
  volume~38, pages 60884--60937, 2025.

\bibitem{cai2026steervad}
Zhaolin Cai, Fan Li, Huiyu Duan, Lijun He, and Guangtao Zhai.
\newblock Steering and rectifying latent representation manifolds in frozen
  multi-modal {LLMs} for video anomaly detection.
\newblock In {\em International Conference on Learning Representations}, 2026.

\bibitem{cai2026headhuntvad}
Zhaolin Cai, Fan Li, Ziwei Zheng, Haixia Bi, and Lijun He.
\newblock {HeadHunt-VAD}: Hunting robust anomaly-sensitive heads in {MLLM} for
  tuning-free video anomaly detection.
\newblock In {\em Proceedings of the AAAI Conference on Artificial
  Intelligence}, volume~40, pages 19835--19843, 2026.

\bibitem{cai2025hiprobevad}
Zhaolin Cai, Fan Li, Ziwei Zheng, and Yanjun Qin.
\newblock {HiProbe-VAD}: Video anomaly detection via hidden states probing in
  tuning-free multimodal {LLMs}.
\newblock In {\em Proceedings of the 33rd ACM International Conference on
  Multimedia}, pages 592--601, 2025.

\bibitem{chen2025look_shallower}
Haoran Chen, Junyan Lin, Xinghao Chen, Yue Fan, Jianfeng Dong, Xin Jin, Hui Su,
  Jinlan Fu, and Xiaoyu Shen.
\newblock Multimodal language models see better when they look shallower.
\newblock In {\em Proceedings of the Conference on Empirical Methods in Natural
  Language Processing}, pages 6677--6695, 2025.

\bibitem{chen2023aprilgan}
Xuhai Chen, Yue Han, and Jiangning Zhang.
\newblock {APRIL-GAN}: A zero-/few-shot anomaly classification and segmentation
  method for {CVPR} 2023 {VAND} workshop challenge tracks 1\&2: 1st place on
  zero-shot {AD} and 4th place on few-shot {AD}.
\newblock {\em arXiv preprint arXiv:2305.17382}, 2023.

\bibitem{damm2025anomalydino}
Simon Damm, Mike Laszkiewicz, Johannes Lederer, and Asja Fischer.
\newblock {AnomalyDINO}: Boosting patch-based few-shot anomaly detection with
  {DINOv2}.
\newblock In {\em Proceedings of the IEEE/CVF Winter Conference on Applications
  of Computer Vision}, pages 1319--1329, 2025.

\bibitem{gu2024anomalygpt}
Zhaopeng Gu, Bingke Zhu, Guibo Zhu, Yingying Chen, Ming Tang, and Jinqiao Wang.
\newblock {AnomalyGPT}: Detecting industrial anomalies using large
  vision-language models.
\newblock In {\em Proceedings of the AAAI Conference on Artificial
  Intelligence}, volume~38, pages 1932--1940, 2024.

\bibitem{hashimoto2026miru}
Satoshi Hashimoto, Hitoshi Nishimura, and Mori Kurokawa.
\newblock Analyzing multi-layer visual representations of large vision-language
  models for anomaly detection.
\newblock {\em arXiv preprint arXiv:2611.27128}, 2026.

\bibitem{hashimoto2026pavad}
Satoshi Hashimoto, Yanan Wang, Hitoshi Nishimura, and Mori Kurokawa.
\newblock {PA-VAD}: Diffusion-based pseudo-only video anomaly detection via
  domain-aligned memory updates.
\newblock In {\em Proceedings of the European Conference on Computer Vision},
  2026.

\bibitem{hou2026visualad}
Yanning Hou, Peiyuan Li, Zirui Liu, Yitong Wang, Yanran Ruan, Jianfeng Qiu, and
  Ke~Xu.
\newblock {VisualAD}: Language-free zero-shot anomaly detection via vision
  transformer.
\newblock In {\em Proceedings of the IEEE/CVF Conference on Computer Vision and
  Pattern Recognition}, 2026.

\bibitem{huang2025vadr1}
Chao Huang, Benfeng Wang, Wei Wang, Jie Wen, Chengliang Liu, Li~Shen, and
  Xiaochun Cao.
\newblock {Vad-R1}: Towards video anomaly reasoning via perception-to-cognition
  chain-of-thought.
\newblock In {\em Advances in Neural Information Processing Systems},
  volume~38, pages 118486--118518, 2025.

\bibitem{huang2026spherevad}
Chao Huang, Pengfei Wei, Wei Wang, Jie Wen, Zhihua Wang, Li~Shen, Wenqi Ren,
  and Xiaochun Cao.
\newblock {SphereVAD}: Training-free video anomaly detection via geodesic
  inference on the unit hypersphere.
\newblock {\em arXiv preprint arXiv:2605.08003}, 2026.

\bibitem{jeong2023winclip}
Jongheon Jeong, Yang Zou, Taewan Kim, Dongqing Zhang, Avinash Ravichandran, and
  Onkar Dabeer.
\newblock {WinCLIP}: Zero-/few-shot anomaly classification and segmentation.
\newblock In {\em Proceedings of the IEEE/CVF Conference on Computer Vision and
  Pattern Recognition}, pages 19606--19616, 2023.

\bibitem{jiang2025mmad}
Xi~Jiang, Jian Li, Hanqiu Deng, Yong Liu, Bin-Bin Gao, Yifeng Zhou, Jialin Li,
  Chengjie Wang, and Feng Zheng.
\newblock {MMAD}: A comprehensive benchmark for multimodal large language
  models in industrial anomaly detection.
\newblock In {\em International Conference on Learning Representations}, 2025.

\bibitem{leng2026lrpo}
Jiaxu Leng, Jiankang Zheng, Mengjingcheng Mo, Zhanjie Wu, Haosheng Chen,
  Ji~Gan, and Xinbo Gao.
\newblock Linguistic relative policy optimization for video anomaly reasoning.
\newblock In {\em International Conference on Machine Learning}, 2026.

\bibitem{li2025llavaonevision}
Bo~Li, Yuanhan Zhang, Dong Guo, Renrui Zhang, Feng Li, Hao Zhang, Kaichen
  Zhang, Peiyuan Zhang, Yanwei Li, Ziwei Liu, and Chunyuan Li.
\newblock {LLaVA-OneVision}: Easy visual task transfer.
\newblock {\em Transactions on Machine Learning Research}, 2025.

\bibitem{li2025vadtree}
Wenlong Li, Yifei Xu, Yuan Rao, Zhenhua Wang, and Shuiguang Deng.
\newblock {VADTree}: Explainable training-free video anomaly detection via
  hierarchical granularity-aware tree.
\newblock In {\em Advances in Neural Information Processing Systems},
  volume~38, pages 148372--148404, 2025.

\bibitem{lin2025multi_layer_visual_feature_fusion}
Junyan Lin, Haoran Chen, Yue Fan, Yingqi Fan, Xin Jin, Hui Su, Jinlan Fu, and
  Xiaoyu Shen.
\newblock Multi-layer visual feature fusion in multimodal {LLMs}: Methods,
  analysis, and best practices.
\newblock In {\em Proceedings of the IEEE/CVF Conference on Computer Vision and
  Pattern Recognition}, pages 4156--4166, 2025.

\bibitem{liu2025visualrepresentations}
Benlin Liu, Amita Kamath, Madeleine Grunde-McLaughlin, Winson Han, and Ranjay
  Krishna.
\newblock Visual representations inside the language model.
\newblock In {\em Conference on Language Modeling}, 2025.

\bibitem{lv2021tad}
Hui Lv, Chuanwei Zhou, Zhen Cui, Chunyan Xu, Yong Li, and Jian Yang.
\newblock Localizing anomalies from weakly-labeled videos.
\newblock {\em IEEE Transactions on Image Processing}, 30:4505--4515, 2021.

\bibitem{mahadevan2010anomaly}
Vijay Mahadevan, Weixin Li, Viral Bhalodia, and Nuno Vasconcelos.
\newblock Anomaly detection in crowded scenes.
\newblock In {\em Proceedings of the IEEE Conference on Computer Vision and
  Pattern Recognition}, pages 1975--1981, 2010.

\bibitem{mitra2025few_shot_lmm_features}
Chancharik Mitra, Brandon Huang, Tianning Chai, Zhiqiu Lin, Assaf Arbelle,
  Rogerio Feris, Leonid Karlinsky, Trevor Darrell, Deva Ramanan, and Roei
  Herzig.
\newblock Enhancing few-shot vision-language classification with large
  multimodal model features.
\newblock In {\em Proceedings of the IEEE/CVF International Conference on
  Computer Vision}, pages 2760--2772, 2025.

\bibitem{moura2025nexar}
Daniel~C. Moura, Shizhan Zhu, and Orly Zvitia.
\newblock {Nexar} dashcam collision prediction dataset and challenge.
\newblock In {\em Proceedings of the IEEE/CVF Conference on Computer Vision and
  Pattern Recognition Workshops}, pages 2574--2582, 2025.

\bibitem{qwen2026qwen35}
{Qwen Team}.
\newblock {Qwen3.5}: Towards native multimodal agents.
\newblock \url{https://qwen.ai/blog?id=qwen3.5}, February 2026.
\newblock Model card: \url{https://huggingface.co/Qwen/Qwen3.5-9B}.

\bibitem{roth2022patchcore}
Karsten Roth, Latha Pemula, Joaquin Zepeda, Bernhard Sch{\"o}lkopf, Thomas
  Brox, and Peter Gehler.
\newblock Towards total recall in industrial anomaly detection.
\newblock In {\em Proceedings of the IEEE/CVF Conference on Computer Vision and
  Pattern Recognition}, pages 14318--14328, 2022.

\bibitem{sultani2018ucfcrime}
Waqas Sultani, Chen Chen, and Mubarak Shah.
\newblock Real-world anomaly detection in surveillance videos.
\newblock In {\em Proceedings of the IEEE Conference on Computer Vision and
  Pattern Recognition}, pages 6479--6488, 2018.

\bibitem{wang2025internvl35}
Weiyun Wang, Zhangwei Gao, Lixin Gu, Hengjun Pu, Long Cui, Xingguang Wei,
  Zhaoyang Liu, Linglin Jing, Shenglong Ye, Jie Shao, Zhaokai Wang, Zhe Chen,
  Hongjie Zhang, Ganlin Yang, Haomin Wang, Qi~Wei, Jinhui Yin, Wenhao Li, Erfei
  Cui, Guanzhou Chen, Zichen Ding, Changyao Tian, Zhenyu Wu, Jingjing Xie,
  Zehao Li, Bowen Yang, Yuchen Duan, Xuehui Wang, Zhi Hou, Haoran Hao, Tianyi
  Zhang, Songze Li, Xiangyu Zhao, Haodong Duan, Nianchen Deng, Bin Fu, Yinan
  He, Yi~Wang, Conghui He, Botian Shi, Junjun He, Yingtong Xiong, Han Lv, Lijun
  Wu, Wenqi Shao, Kaipeng Zhang, Huipeng Deng, Biqing Qi, Jiaye Ge, Qipeng Guo,
  Wenwei Zhang, Songyang Zhang, Maosong Cao, Junyao Lin, Kexian Tang, Jianfei
  Gao, Haian Huang, Yuzhe Gu, Chengqi Lyu, Huanze Tang, Rui Wang, Haijun Lv,
  Wanli Ouyang, Limin Wang, Min Dou, Xizhou Zhu, Tong Lu, Dahua Lin, Jifeng
  Dai, Weijie Su, Bowen Zhou, Kai Chen, Yu~Qiao, Wenhai Wang, and Gen Luo.
\newblock {InternVL3.5}: Advancing open-source multimodal models in
  versatility, reasoning, and efficiency.
\newblock {\em arXiv preprint arXiv:2508.18265}, 2025.

\bibitem{wu2026dropoff}
Boyong Wu, Sanghwan Kim, and Zeynep Akata.
\newblock From drop-off to recovery: A mechanistic analysis of segmentation in
  {MLLMs}.
\newblock In {\em Proceedings of the European Conference on Computer Vision},
  2026.
\newblock arXiv:2603.17228.

\bibitem{wu2020xdviolence}
Peng Wu, Jing Liu, Yujia Shi, Yujia Sun, Fangtao Shao, Zhaoyang Wu, and Zhiwei
  Yang.
\newblock Not only look, but also listen: Learning multimodal violence
  detection under weak supervision.
\newblock In {\em Proceedings of the European Conference on Computer Vision},
  pages 322--339, 2020.

\bibitem{yang2024anomalyruler}
Yuchen Yang, Kwonjoon Lee, Behzad Dariush, Yinzhi Cao, and Shao-Yuan Lo.
\newblock Follow the rules: Reasoning for video anomaly detection with large
  language models.
\newblock In {\em Proceedings of the European Conference on Computer Vision},
  pages 304--322, 2024.

\bibitem{yang2025panda}
Zhiwei Yang, Chen Gao, and Mike~Zheng Shou.
\newblock {PANDA}: Towards generalist video anomaly detection via agentic {AI}
  engineer.
\newblock In {\em Advances in Neural Information Processing Systems},
  volume~38, pages 83182--83211, 2025.

\bibitem{yao2024denseconnector}
Huanjin Yao, Wenhao Wu, Taojiannan Yang, YuXin Song, Mengxi Zhang, Haocheng
  Feng, Yifan Sun, Zhiheng Li, Wanli Ouyang, and Jingdong Wang.
\newblock Dense connector for {MLLMs}.
\newblock In {\em Advances in Neural Information Processing Systems}, 2024.

\bibitem{ye2025vera}
Muchao Ye, Weiyang Liu, and Pan He.
\newblock {VERA}: Explainable video anomaly detection via verbalized learning
  of vision-language models.
\newblock In {\em Proceedings of the IEEE/CVF Conference on Computer Vision and
  Pattern Recognition}, pages 8679--8688, 2025.

\bibitem{yu2025howmllms}
Zhuoran Yu and Yong~Jae Lee.
\newblock How multimodal {LLMs} solve image tasks: A lens on visual grounding,
  task reasoning, and answer decoding.
\newblock In {\em Conference on Language Modeling}, 2025.

\bibitem{zaheer2022gcl}
Muhammad~Zaigham Zaheer, Arif Mahmood, Muhammad~Haris Khan, Mattia Segu, Fisher
  Yu, and Seung-Ik Lee.
\newblock Generative cooperative learning for unsupervised video anomaly
  detection.
\newblock In {\em Proceedings of the IEEE/CVF Conference on Computer Vision and
  Pattern Recognition}, 2022.

\bibitem{zanella2024lavad}
Luca Zanella, Willi Menapace, Massimiliano Mancini, Yiming Wang, and Elisa
  Ricci.
\newblock Harnessing large language models for training-free video anomaly
  detection.
\newblock In {\em Proceedings of the IEEE/CVF Conference on Computer Vision and
  Pattern Recognition}, pages 18527--18536, 2024.

\bibitem{zhang2025holmesvau}
Huaxin Zhang, Xiaohao Xu, Xiang Wang, Jialong Zuo, Xiaonan Huang, Changxin Gao,
  Shanjun Zhang, Li~Yu, and Nong Sang.
\newblock {Holmes-VAU}: Towards long-term video anomaly understanding at any
  granularity.
\newblock In {\em Proceedings of the IEEE/CVF Conference on Computer Vision and
  Pattern Recognition}, pages 13843--13853, 2025.

\bibitem{zhang2025logsad}
Jinjin Zhang, Guodong Wang, Yizhou Jin, and Di~Huang.
\newblock Towards training-free anomaly detection with vision and language
  foundation models.
\newblock In {\em Proceedings of the IEEE/CVF Conference on Computer Vision and
  Pattern Recognition}, 2025.

\bibitem{zhou2024anomalyclip}
Qihang Zhou, Guansong Pang, Yu~Tian, Shibo He, and Jiming Chen.
\newblock {AnomalyCLIP}: Object-agnostic prompt learning for zero-shot anomaly
  detection.
\newblock In {\em International Conference on Learning Representations}, 2024.

\bibitem{zhu2025internvl3}
Jinguo Zhu, Weiyun Wang, Zhe Chen, Zhaoyang Liu, Shenglong Ye, Lixin Gu, Hao
  Tian, Yuchen Duan, Weijie Su, Jie Shao, Zhangwei Gao, Erfei Cui, Xuehui Wang,
  Yue Cao, Yangzhou Liu, Xingguang Wei, Hongjie Zhang, Haomin Wang, Weiye Xu,
  Hao Li, Jiahao Wang, Nianchen Deng, Songze Li, Yinan He, Tan Jiang, Jiapeng
  Luo, Yi~Wang, Conghui He, Botian Shi, Xingcheng Zhang, Wenqi Shao, Junjun He,
  Yingtong Xiong, Wenwen Qu, Peng Sun, Penglong Jiao, Han Lv, Lijun Wu, Kaipeng
  Zhang, Huipeng Deng, Jiaye Ge, Kai Chen, Limin Wang, Min Dou, Lewei Lu,
  Xizhou Zhu, Tong Lu, Dahua Lin, Yu~Qiao, Jifeng Dai, and Wenhai Wang.
\newblock {InternVL3}: Exploring advanced training and test-time recipes for
  open-source multimodal models.
\newblock {\em arXiv preprint arXiv:2504.10479}, 2025.

\bibitem{zou2022visa}
Yang Zou, Jongheon Jeong, Latha Pemula, Dongqing Zhang, and Onkar Dabeer.
\newblock {SPot-the-Difference} self-supervised pre-training for anomaly
  detection and segmentation.
\newblock In {\em Proceedings of the European Conference on Computer Vision},
  pages 392--408, 2022.

\end{thebibliography}

\end{document}